\documentclass[draft]{agujournal2019}
\usepackage{url} 
\usepackage{lineno}
\usepackage[inline]{trackchanges} 
\usepackage{graphicx}%
\usepackage{natbib}
\usepackage{amsmath,amssymb,amsfonts}%
\usepackage{amsthm}%
\usepackage{mathrsfs}%
\usepackage[title]{appendix}%
\usepackage{xcolor}%
\usepackage{textcomp}%
\usepackage{manyfoot}%
\usepackage{wrapfig}
\usepackage{booktabs}
\usepackage{tikz}
\usetikzlibrary{arrows.meta}
\usetikzlibrary{positioning, arrows.meta, shapes.geometric,
                decorations.pathreplacing, calc, fit}
\usetikzlibrary{decorations.pathreplacing}
\usepackage{algorithm}%
\usepackage{algorithmicx}%
\usepackage{algpseudocode}%
\usepackage{listings}%
\usepackage{multirow}
\usepackage{bbm}
\usepackage{hyperref}
\usepackage{pdfpages}
\usepackage{array}
\usepackage{caption}
\usepackage{subcaption}

\usepackage{soul}

\theoremstyle{thmstyleone}%

\theoremstyle{thmstyletwo}%

\theoremstyle{thmstylethree}%
\definecolor{eguBlue}{HTML}{1F4E79}
\definecolor{eguOrange}{HTML}{E97132}
\definecolor{eguTeal}{HTML}{2E8B8B}
\definecolor{eguRed}{HTML}{C0392B}
\definecolor{eguGreen}{HTML}{2CA02C}
\definecolor{eguGrey}{HTML}{5A5A5A}

\newcommand{\skill}{S}
\newcommand{\dskt}{\Delta\!\mathrm{skt}}

\draftfalse

\journalname{JGR: Machine Learning and Computation}

\begin{document}

\begin{center}\small\color{eguGrey}
Preprint. This manuscript has been submitted to \emph{JGR: Machine Learning and Computation} and is currently under review.
\end{center}

%
%


\title{Can we intervene in a Deep Learning Weather Prediction Model? --- Opportunities and Perspectives}

%
%



\authors{P. L. Bommer\affil{1,2}, M. Kretschmer\affil{3}, A. Hedstr\"om\affil{4,5}, E. Kasteleyn\affil{6}, A. Lucic\affil{6}, Fiona Spuler\affil{3}, Fanny Lehmann\affil{4,6}, M.~M.-C. H\"ohne\affil{7,8}}

\affiliation{1}{School of Geosciences, University of Edinburgh, Edinburgh, UK}
\affiliation{2}{Faculty IV, Technical University of Berlin, Berlin, Germany}
\affiliation{3}{Leipzig Institute for Meteorology, University of Leipzig, Leipzig, Germany}
\affiliation{4}{ETH AI Center, ETH Zurich, Zurich, Switzerland}
\affiliation{5}{Solaris Research, Zurich, Switzerland}
\affiliation{6}{University of Amsterdam, Amsterdam, The Netherlands}
\affiliation{7}{Data Science for Bioeconomy, ATB Potsdam, Potsdam, Germany}
\affiliation{8}{Department of Informatics, University of Potsdam, Potsdam, Germany}






\correspondingauthor{Philine Lou Bommer}{philine.bommer@ed.ac.uk}



\begin{keypoints}
\item	Studying ENSO, we show that linear probing and mechanistic interventions can help validate learned physics in AI weather models.
\item	Probing and mechanistic interventions have potential for internal, physically consistent bias correction, but require further adaptation.
\item The effectiveness of linear probing and mechanistic interventions depends on both the target concept and the model architecture.
\end{keypoints}
%
%

%
%

\begin{abstract}
    Deep learning weather prediction (DLWP) models achieve competitive global skill compared to numerical weather prediction, yet their opacity limits verification of underlying physical dynamics. Explainable AI techniques, such as Integrated Gradients, approximate input--output sensitivities or partial gradients without revealing internal concepts or enabling internal model adaptation. In contrast, mechanistic interpretability research on large language models uses linear probes to read out internal concepts and mechanistic interventions to steer predictions directly. In DLWP, such methods could validate whether the model learned physical dynamics and enable targeted forecast corrections without retraining or post-processing, but their application remains largely unexplored. Here, we apply linear probing to the DLWP model Aurora, followed by four mechanistic interventions: single-block additive (vanilla), multi-layer additive, and contribution-gated (MERA) activation changes, alongside probe-initialized low-rank adaptation (Probe-LoRA). We study two cases: (A) assessing the dynamical response to interventions in the El~Ni\~no--Southern Oscillation (ENSO) activations, and (B) correcting forecast biases in tropical cyclone (TC) maximum sustained winds. For ENSO, vanilla additive steering both intensifies and reverses predicted El~Ni\~no and La~Ni\~na phases across all studied events, eliciting canonical teleconnection patterns that validate Aurora's learned dynamics. For TC maximum sustained winds, Probe-LoRA reduces mean wind speed error by $24\%$ pooled and up to $35\%$ in individual basins. Statistical post-processing yields lower scalar wind errors, but unlike mechanistic interventions, it does not maintain physical consistency across forecast variables. To support broader use and further research, we release all methods in the open-source Mechanistic Interpretability and Steering Toolkit for Intelligent Climate (\textbf{MISTIC}).
\end{abstract}

\section*{Plain Language Summary}
Artificial intelligence (AI) weather models recently started to outperform traditional physics-based forecasts in global accuracy, yet the reasoning behind the model's predictions remains opaque. Scientists therefore struggle to verify whether predictions follow atmospheric physics or to fix specific errors from the model's predictions alone. To overcome this, we apply mechanistic interpretability methods from Large Language Model research to the AI weather model Aurora. We use linear probes to locate where weather features are encoded in Aurora's internal signals, then apply mechanistic interventions to adjust those signals during the forecast. We evaluate two cases. First, we show that the El~Ni\~no--Southern Oscillation (ENSO), a influential global climate pattern, is learned across several parts of the model. Additive changes to these signals strengthen or reverse predicted ENSO events and produce established global weather responses, confirming the model captures related physical dynamics. Second, for tropical cyclones which are often biased, the internal signal is harder to identify. Only trained activation changes reduce peak wind speed errors while keeping winds and air pressure physically consistent. We release these tools in the open-source Mechanistic Interpretability and Steering Toolkit for Intelligent Climate (MISTIC) to help scientists verify and improve AI weather predictions.

%
%
\section{Introduction}

Accurate and skillful weather prediction is essential for various sectors. Forecasts provide the foundation for disaster preparedness, agricultural planning, and infrastructure protection against increasingly severe climate extremes~\citep{allan2023intergovernmental, lee2023ipcc}. In recent years, weather forecasting has experienced a transformation through the development of deep learning weather prediction (DLWP) models, including GraphCast~\citep{lam2023graphcast}, Pangu-Weather~\citep{bi2023pangu}, Aurora~\citep{bodnar2024aurora}, and ECMWF's AIFS~\citep{lang2024aifs}. These data-driven architectures are not only computationally faster and cheaper to run but also frequently exceed the deterministic and probabilistic skill of traditional numerical weather prediction (NWP) systems, leading to their integration into operational forecasting environments~\citep{lang2024aifs,lang2026aifs, wessel2026probabilistic}. However, critical scientific and operational challenges remain. 

First, DLWP models might inherit the biases present in their training distributions. An example is the systematic underestimation of extreme convective dynamics and tropical cyclone intensities which DLWP models have been shown to inherit from ERA5~\citep{Gomez2025, Sahu2025}. Traditionally, systematic operational forecast errors are mitigated using statistical post-processing methods, such as Model Output Statistics (MOS) or Quantile Mapping~\citep{gudmundsson2012downscaling,cannon2015bias,tye2014weibull}. While effective at scalar bias correction~\citep{allen2026aifs,niu2026enhancing}, these classical methods treat predictions as decoupled outputs, inherently breaking the underlying multivariate physical relationships of the forecast, e.g., between wind and pressure. In DLWP models, forecast errors and limitations are often tackled by fine-tuning, weight adaptations or even loss function adaptations. However, these corrections require accurate training data and can lead to increased computational costs~\citep{mcgovern2024identifying, landsberg2026forecasting, zhang2026physics, camps2026bridging}.

The second challenge is the opacity of the networks predictive process impeding scientific trust and understanding. Prediction skill assessments provide only limited insights into whether predictions follow faithful physical relationships or statistical correlations~\citep{kasteleyn2026physmetrics}. In addition, in a changing, non-stationary climate, with an increase in unprecedented extreme events, we cannot assess predictive performance due to missing observations of future climate. Thus, validating the learned predictive processes against physics is essential to build trust and ensure reliability of future predictions. 
Recent efforts have established architectures with understandable internal latent spaces, e.g. causal graphs of climate divers that can be manipulated ~\citep{bommer2025deep,spuler2025learning,spuler2026disentangling, polito2026teleconnections}. However, such understandable models require dedicated construction, such as integrating a fixed causal graph or network units (e.g. dedicated LSTMs) that represent weather or climate regimes, and are therefore limited regarding the concepts (physical knowledge) which can be assessed and specialised in their application. 
To overcome the inherent opacity of state-of-the-art deep learning models, explainable AI (XAI) techniques, such as feature attribution that highlight relevant input features, are increasingly used in climate science~\citep{mamalakis2022investigating, bommer2024finding}.
However, attribution maps are mostly based on input-output-relationships, often assess individual samples, neglect network parameters, are difficult to validate~\citep{hedstromevaluating} and fail to reveal direct internal causal mechanisms~\cite{mamalakis2022investigating, bommer2024finding, widm2026review}. 

In contrast to XAI, mechanistic interpretability (MI) methods, a group of interpretation methods originating in natural language processing research, aim to understand the latent space and computations driving model predictions. Recent findings showed that MI enables both causal verification and targeted control by directly auditing and intervening in the representations of concepts in the latent space ~\citep{bereska2024mechanistic, zou2023representation, geiger2025causal}. The representations are combinations of activation patterns learned by the neural network to construct the solution to a prediction task. The linear representation hypothesis~\citep{park2023linear} theorizes that high-level concepts, e.g. a specific dog race or a climate phenomenon, are encoded linearly within the latent space. Based on this theory, practitioners train linear probes on the activations in a specific layer collected over many samples, by fitting a linear regression or linear classifier targeting the concept of interest, such as the presence of toxic language~\citep{alain2017probes, burns2023discovering}. The fitted weights of the probe indicate which activation entries can be mapped linearly to the target concept.
\citet{turner2023steering, zou2023representation, chen2025persona} showed that these activations can be used to enable change the represented concept by adding the probe weight to the activations this network layer during inference to control the model prediction, e.g. change toxic language to a non-toxic response. Methods range from vanilla additive steering~\citep{turner2023activation} to dynamic Low-Rank Adaptation (LoRA)~\citep{hu2022lora,xue2025lora}. 

Applying mechanistic representation analysis and mechanistic interventions to weather models enables the direct lever of "intervening inside" a deep learning forecast. Rather than finetuning or retraining a massive foundation model from scratch, developing independent post-prediction deep learning methods~\citep{Lockwood2024} or applying disjointed post-processing as used in bias correction~\citep{vannitsem2021postprocessing, trotta2025statistical}, mechanistic interventions function as a targeted post-hoc internal correction mechanism within the network's prediction process~\citep{Fear2025, mathai2026mechanistic}. Recent studies using MI in deep learning climate and weather models confirm its importance. By using probing and sparse autoencoders to assess whether intermediate activations encode physical variables and dynamics, these studies are able to confirm that DLWP models capture established atmospheric processes~\citep{King2025, macmillan2025towards, cheon2026beyond, porta2026sae, mathai2026mechanistic}. However, while \citet{Fear2025} showed that these techniques enable not only targeted improvement of specific high-impact or rare phenomena but also to improve scientific understanding and scientific discovery in physics, probing and mechanistic interventions for DLWP models remain underexplored.

\begin{figure}[t]
    \centering
    \includegraphics[width=\linewidth]{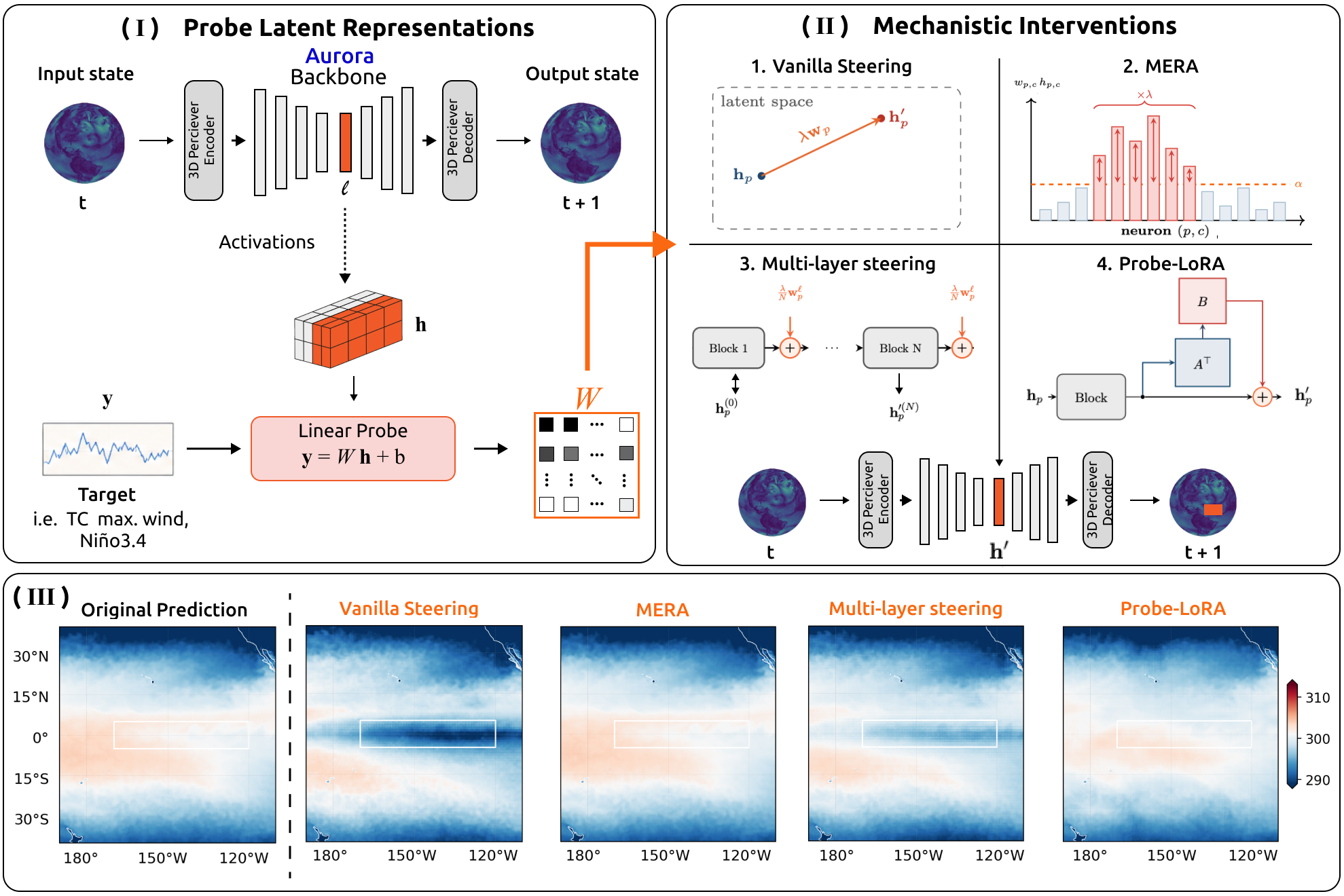}
    \caption{\textbf{Overview of linear probing and mechanistic interventions in DLWP models.}
    \textbf{(I) Latent probing:} Intermediate activations $\mathbf{h}$ extracted from backbone blocks $\ell$ of Aurora's backbone during forecast rollout ($t\to t+1$) are mapped to targets $\mathbf{y}$ describing physical concepts (e.g., Ni\~no~3.4 index or TC maximum sustained wind) via linear probes.
    \textbf{(II) Representation interventions:} The probed direction $W$ guides the direction of each of four intervention methods that adapt the activations ($\mathbf{h} \to \mathbf{h}'$) in each prediction: \textit{Vanilla steering} injects a static additive change ($\lambda W$), \textit{MERA} gates perturbations across spatial tokens $p$ exceeding contribution threshold $\alpha$, \textit{Multi-layer steering} distributes the additive activation change with strength $\lambda$ across $N$ sequential blocks (e.g. $\lambda/N$) and \textit{Probe-LoRA} learns a state-dependent low-rank activation update ($BA^\top$) initialized at the probe direction.
    \textbf{(III) Examples:} Tropical Pacific skin-temperature fields (K) at $T+120$\,h showing the original prediction of Aurora compared to the prediction after applying the different interventions. The white rectangle shows the Ni\~no~3.4 box (index used to characterize the El Ni\~no-Southern Oscillation).}
    \label{fig:overview}
\end{figure}

Here, we present a systematic assessment of linear probing and mechanistic representation interventions for DLWP models. We evaluate the Microsoft Aurora~\citep{bodnar2024aurora,weyn2026aurora} foundation model forecasting from ERA5 reanalysis fields~\citep{hersbach2020era5}.  Using linear probes, we map Aurora's activations to a given target (see Figure~\ref{fig:overview} (I)), identifying neurons via the probe weights $W$ that contribute to the target in Aurora's predictive process. The identified activations are adapted with four mechanistic intervention methods. Our methods, depicted in Figure~\ref{fig:overview} (II), include 1) a training-free additive change of the activations (vanilla additive steering)~\citep{chen2025persona}, 2) an activation change, gated by a trainable threshold to allow for more targeted intervention on strongly activated neurons (Mechanistic Error Reduction with Abstention (MERA))~\citep{hedstrom2025tmera}, 3) multi-layer additive steering distributing the interventions across network depth~\citep{turner2023activation}, and 4) Probe-LoRA learning adaptive scaling from data for a single block~\citep{hu2022lora}. Figure~\ref{fig:overview} shows the exemplary intervened predictions across all methods compared to the original DLWP model prediction in the tropical pacific ocean. Our experimental design allows us to assess whether the probed direction provides a causal lever to change predictions, assess potential improvements in controlling predictions using activation-strength-thresholding or multi-layer activation changes, and compare how targeted parametric fine-tuning differ. To demonstrate challenges and opportunities arising from internal representation probing and interventions, we assess two complementary application cases  (see Section~\ref{sec:methods} for data and model details) which are broadly relevant in the weather and climate communities:
\begin{enumerate}
\item \emph{Case A -- El Ni\~no-Southern Oscillation (ENSO):} By targeting the Ni\~no~3.4 index (a globally coherent, low-frequency mode), we showcase MI as a tool for scientific validation and scientific discovery. This intervention allows us to assess whether Aurora learns ENSO as a physically coupled phenomenon, evaluating if steered ENSO phases yield expected downstream dynamical responses, such as a weakened Walker circulation~\citep{bjerknes1969atmospheric,alexander2002atmospheric}.
\item \emph{Case B -- Tropical cyclone (TC) maximum sustained wind bias correction:} By targeting a localized, non-stationary, moving extremum, we provide a perspective on the use of MI for forecast bias correction to improve cyclone maximum sustained wind forecasts towards the global observed tracking records~\citep{knapp2010ibtracs}. 
\end{enumerate}

In Section~\ref{sec:data-model} we provide a detailed description of the DLWP model Aurora, the data used for model (see Section~\ref{sec:version-data}) and the data used for both case studies and all experiments (see Section~\ref{sec:exp-data}). The experiments and results across both case studies are presented in Section~\ref{sec:exp-and-res}. Lastly, we discuss our findings, limitations and future work in Section~\ref{sec:discussion}. All code is available via the open-source \textbf{MISTIC} toolkit (see \href{https://github.com/philine-bommer/mistic}{Github}).


\section{Model and Data}\label{sec:data-model}
While linear probing and the mechanistic interventions can be applied independent of the specific architecture, we focus on a specific DLWP model in two different versions, described in Section~\ref{sec:architecture}. The choice of model also determines the dataset used for model predictions (see Section~\ref{sec:version-data}). Beyond the data used for the model we also use observational data for each case study, discussed in Section~\ref{sec:exp-data}. 

\subsection{Model architecture}\label{sec:architecture}
We use the Microsoft Aurora~\citep{bodnar2024aurora,weyn2026aurora} model, a state-of-the-art DLWP model. The 1.3-billion-parameter 3D Swin Transformer foundation model is trained at $0.25^\circ$ resolution on 6-hourly ERA5 reanalysis data~\citep{hersbach2020era5}. At each autoregressive integration step ($\Delta t = 6\,\mathrm{h}$), the model's input are two consecutive states ($\mathbf{x}_t, \mathbf{x}_{t-1}$) concatenated with fixed physical surface forcings (e.g., surface geopotential, land-sea mask), and its output is the state at $t + 6$\,h, which is fed back as input for the next step. A forecast of $T + 120$\,h is therefore a rollout of $K = 20$ steps.
Aurora is an encoder-backbone-decoder network (Figure~\ref{fig:overview}I). The encoder is a 3D Perceiver that turns the gridded latitude-longitude-input into a set of tokens. These tokes correspond to patches of $4 \times 4$ grid cells (one patch per $1^\circ \times 1^\circ$ cell), the surface variables of a patch become one token and the 13 pressure levels of the atmospheric variables are compressed into three learned latent levels, so that every $1^\circ$ cell is represented by four tokens (one surface level and three atmospheric levels), each a vector of $d = 512$ numbers (channels). Aurora's backbone (also called the processor~\citep{bodnar2024aurora, weyn2026aurora}) is a 3D Swin Transformer U-Net~\citep{liu2021swin} operating on a $4 \times 180 \times 360$ latent grid (four vertical levels on a $1^\circ$ latitude-longitude mesh). The backbone consists of 48 transformer blocks grouped into three encoder and three decoder stages connected by skip connections. Moving through the encoder, the grid point information coarsens ($180 \times 360$ to $90 \times 180$ to $45\times 90$), while doubling the tokens dimension ($1^\circ$/512 $\rightarrow$ $2^\circ$/1\,024 $\rightarrow$ $4^\circ$/2\,048) and constant $4$ vertical levels. The decoder stages reverses this coarsening back to $1^\circ$ before a final Perceiver (the decoder) projects the latent representation (activation, i.e. output of the block) onto the $0.25^\circ$ output grid. Because every block preserves the geographic layout of the grid, each intermediate activation represents a spatial field on the latitude-longitude grid, spanning $1^\circ$ cells in the outer stages to $4^\circ$ cells at the middle bottleneck (Table~\ref{tab:token-layout}). We refer to the individual blocks using stage $s$ and block $b$ indices starting from zero, with enc.$s$.$b$ for encoder stages and dec.$s$.$b$ for decoder stages.


\subsection{Model data}\label{sec:version-data}
For the ENSO analysis (\textbf{Case Study A}), we deploy \textbf{Aurora v1.5}~\citep{weyn2026aurora}. Aurora v1.5 predicts 26 surface-variable fields, including surface skin temperature (skt). Compared to 2-m air temperature and temperature at $1000$hPa, skt is measured at the water surface, providing a more reliable proxy for sea surface temperature~\citep{Castro2020skt}, allowing us to  calculate the ENSO index directly from the model predictions. As input state, Aurora~v1.5 uses 18 surface-level ERA5 fields (2\,m temperature and dew point, 10\,m and 100\,m $u/v$ wind, mean sea-level and surface pressure, total column water vapour, total, low, medium and high cloud cover, skin temperature, soil temperature and volumetric soil water of the top backbone blocks, sea-ice cover and snow depth) as well as top-of-atmosphere insolation, and five atmospheric variables (geopotential, temperature, $u$ and $v$ wind and specific humidity) on 13 pressure levels from 50 to 1000\,hPa. While v1.5 can generate hourly and probabilistic forecasts, we focus on deterministic 6-hourly steps, minimizing computational cost and keeping v1.0 comparability. 

For the tropical cyclone analysis (\textbf{Case Study B}), we evaluate \textbf{Aurora v1.0}~\citep{bodnar2024aurora}. We use this initial version of Aurora, since this architecture has been the focus of previous studies of the specific cyclone intensity biases in recent literature~\citep{Sahu2025,weng2026climatological,lee2026evaluation}. Aurora v1.0 predicts (input and predictions are the same) four surface fields ($2\,\mathrm{m}$ temperature, $10\,\mathrm{m}$ $u/v$ wind components, and mean sea level pressure) and five atmospheric variables (geopotential, u, v, temperature and specific humidity) across 13 pressure levels. The rollouts are initialized at the observed 06:00 and 12:00 UTC starting slices of day, with subsequent integration steps at $12\,\mathrm{UTC} + 6(k+1)\,\mathrm{h}$.

\subsection{Experiment data}\label{sec:exp-data}

\begin{figure}[t]
\centering
\includegraphics[width=\textwidth]{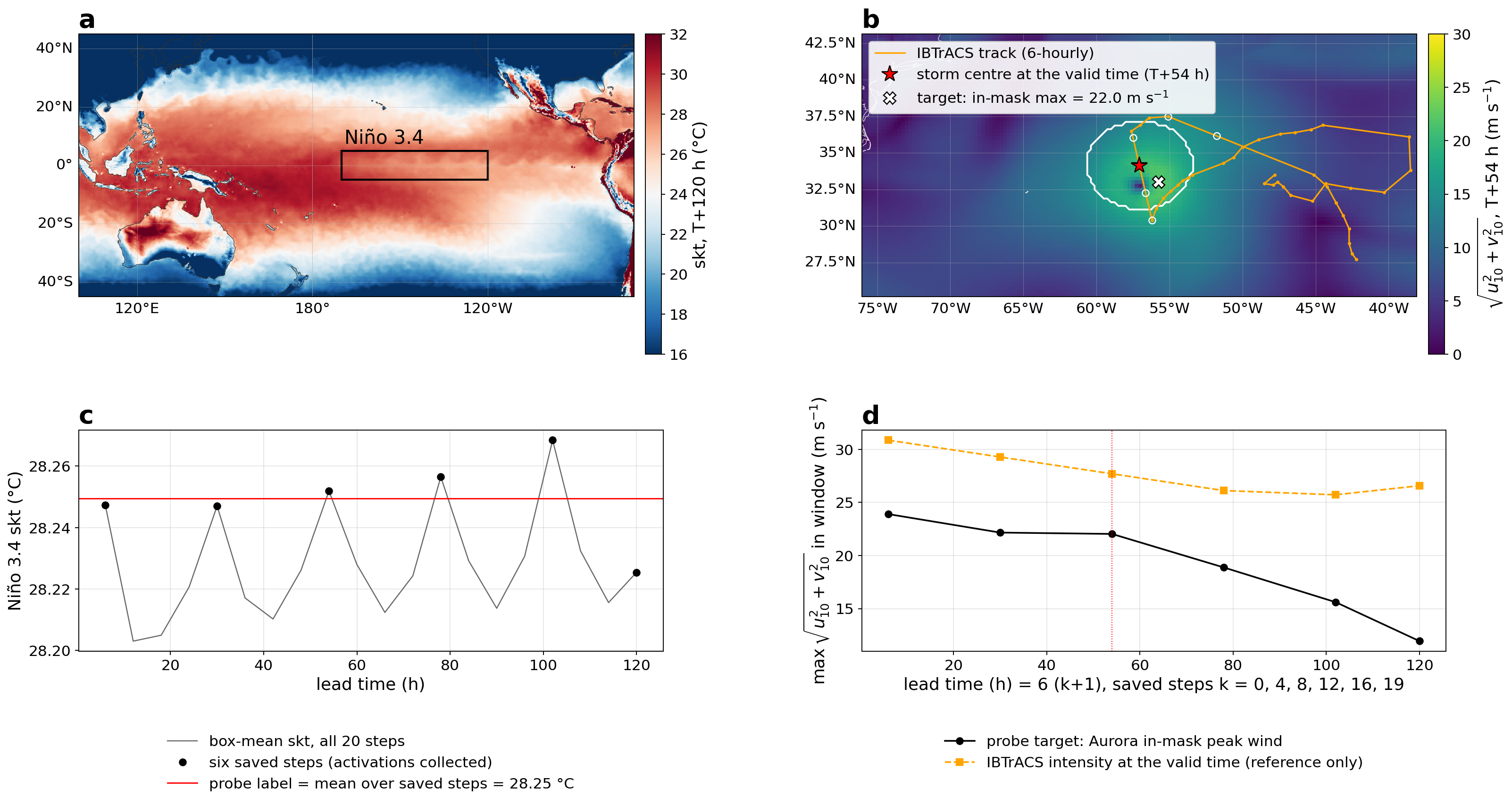}
\caption{\textbf{Calculation of the linear-probing targets of the two case studies.} \textbf{a} Case~A (ENSO): Aurora~v1.5 forecast of skt at $T+120$\,h for a held-out El Ni\~no event with the Ni\~no~3.4 box ($5^\circ$S--$5^\circ$N, $170^\circ$W--$120^\circ$W). \textbf{c} Box-mean skt of the same forecast over the 20 rollout steps (grey). We save the activations for six steps (black), and the mean (red) is the probe label. \textbf{b} Case~B (TC maximum sustained wind): 10\,m wind speed at $T+54$\,h calculated from Aurora~v1.0 u- and v-wind forecast for a North Atlantic storm, with the IBTrACS track of the strongest storm of that date (orange). The star marks the storm position and center of the $3^\circ$ radius (white), used to calculate the in-window maximum that is the probe target (cross). The smaller circles mark the window centers moving with each time step. \textbf{d} The resulting target at the six saved steps (black) next to the IBTrACS intensity at the same valid times as reference (orange).}
\label{fig:target-definitions}
\end{figure}

For \textbf{Case~A} (ENSO / Ni\~no~3.4 skt), we build the Aurora~v1.5 input from the two 6-hourly time steps preceding the 552 dates (days) drawn from the NOAA CPC Oceanic Ni\~no Index table~\citep{trenberth1997definition}. The 552 events dates (initialisation dates within 14 El Ni\~no and 16 La Ni\~na years) are separate into 184 El Ni\~no, 184 La Ni\~na, and 184 neutral events based on the standard ONI $\pm 0.5\,\mathrm{K}$ classification threshold. To ensure temporal independence, the dates are split such that a given ENSO phase block (time block of a phase event) is only part of a single dataset resulting in 331/109/112 events (train/validation/test), such that a single ENSO phase event contributes to only one partition (see Appendix~\ref{app:data}). The probing target is the Ni\~no~3.4 index computed on skin temperature (proxy for sea surface temperature) from the model's prediction. As shown in Figure~\ref{fig:target-definitions}a and c, Aurora~v1.5 is rolled out deterministically for 20 six-hourly steps from each event date, and at every step the forecast skin temperature is averaged over the grid points of the Ni\~no~3.4 box ($5^\circ$S--$5^\circ$N, $170^\circ$W--$120^\circ$W). The probe target of an event (initialisation date) is the mean of this box over six saved rollout steps ($T+6\mathrm{h}, T+30\mathrm{h}, T+54\mathrm{h}, T+78\mathrm{h}, T+102\mathrm{h}, T+120\mathrm{h}$)), and the activations used in the probe are the activations averaged over the same steps. The average probe target and activations of each event form one probe sample. The ONI classification of the initialisation date is used to balance the events (equal number of event per phase) and to define the direction of an intervention.
For \textbf{Case~B} (TC maximum sustained wind), we choose tropical cyclone events from the IBTrACS storm catalogue~\citep{knapp2010ibtracs}, separating the data into six primary global basins (East Pacific - EP, North Atlantic - NA, North Indian - NI, South Indian - SI, South Pacific - SP, West Pacific - WP). We apply a storm-grouped dataset split, such that each storm and corresponding dates are only part of either training, validation or testing data. This dataset construction yields $150$, $60$, and $90$ dates per basin for train, validation, and test data, respectively. For each initialisation date we select the strongest IBTrACS storm reported on that date (highest maximum sustained wind) and track it along the record. For each rollout step $k$ we consider $12\,\mathrm{UTC} + 6(k+1)\,\mathrm{h}$ as valid time. The probe target is the maximum 10\,m wind speed $\sqrt{u_{10}^2 + v_{10}^2}$ of Aurora's forecast inside the cyclone window. This cyclone window follows the storm through the forecast (see Figure~\ref{fig:target-definitions}b,d). Specifically, for each forecast step we locate the storm center at the step's valid time by linear interpolation in time between the 6-hourly IBTrACS positions. Around this center we take all grid points within $3^\circ$ of arc ($\approx 330$\,km), using the small-distance approximation $\sqrt{\Delta\phi^2 + (\Delta\lambda\cos\phi)^2} \le 3^\circ$ with $\Delta\phi$ and $\Delta\lambda$ the latitude and longitude offsets from the center~\citep{Sahu2025}. Targets and corresponding activations are stored at the same six rollout steps as in Case~A, and every (date, step) pair forms one probe sample (e.g.\ 870/348/516 samples for EP). To assess the bias correction skill we evaluate the predicted maximum sustained wind after the interventions against IBTrACS (knots converted to $\mathrm{m\,s^{-1}}$). We additionally cross-validate using 127 independent, high-resolution Synthetic Aperture Radar (SAR) surface wind observations from the CylcObs database~\citep{avenas2025global, mouche2026fostering} and parallel ERA5 analysis fields.

\section{Methods}\label{sec:methods}

Both linear probing and mechanistic interventions are central methods in mechanistic interpretability and are used to understand learned concepts, align LLMs with moral values or correct faulty or biased predictions~\citep{alain2017probes, turner2023steering}. 

\subsection{Linear Probing} \label{sec:LP}
The aim of linear probes is to identify the network activations that are representing a given target or concept (vector pointing towards the target). To this end, linear probes use (linear) classifiers or regression to map activations in a specific backbone block (or network backbone block) to a defined concept. Given a converged probe, the weight values indicate the activations that represent the given concept.
Specifically, for a linear probe we collect the activation tensor $H^{(\ell)} \in \mathbb{R}^{N_\ell \times d_\ell}$ at backbone block $\ell$, with $N_\ell$ spatial tokens and $d_\ell$ channels. We study nine different blocks (enc$.0.0$, enc$.0.5$, enc$.1.0$, enc$.1.9$, enc$.2.0$, enc$.2.7$, dec$.0.0$, dec$.1.0$, and dec$.2.0$), with varying dimensions (see Table~\ref{tab:backbone-dims}). For each block the activations are flattened and we fit a linear regression (sparse or ridge) mapping the activations to the target physical scalar ~\citep{kadavath2022language, marks2023geometry}. To this end, we minimize:
\begin{equation}
    \min_{W,b}\ \sum_i \bigl(y_i - \langle W, H_i^{(\ell)}\rangle - b\bigr)^2 + \gamma\,\Omega(W),
\qquad \langle W, H_i^{(\ell)}\rangle = \sum_{p=1}^{N_\ell} \mathbf{w}_p^{\top} h_{i,p}, 
\end{equation}
with $W \in \mathbb{R}^{N_\ell \times d_\ell}$ (one weight per neuron, $\mathbf{w}_p \in \mathbb{R}^{d_\ell}$ its slice at token $p$), $\Omega(W) = \|W\|_2^2$ for the ridge probe (Case A), $\Omega(W) = (1-\rho)\|W\|_2^2 + \rho\|W\|_1$ for the elastic net (Case B) and $y$ being the Niño 3.4 index or the TC maximum sustained wind speed (see \ref{app:methods-extended}). The regression weights identify the neurons (activations) which map linearly to the concept of the target. 

\subsection{Mechanistic Intervention}\label{sec:MI}
The identified concepts can then be used to change or intervene on the model's prediction, e.g. remove toxic language from a generated sentence or change the predicted ENSO phase. To this end, mechanistic interventions replace or adapt the activation values a probe has identified during inference (not during training). The explicit change used on the activations and the achieved change in prediction depend on the intervention method. Thus, we apply four different interventions along the probe direction (i.e activation indicated by the probe weights) during inference. Throughout, $W \in \mathbb{R}^{N \times d}$ is the probe weight matrix of the intervened block, $\mathbf{w}_p \in \mathbb{R}^{d}$ its row at spatial token $p$ and $w_{p,c}$ the scalar weight of channel $c$ at that token (one neuron); $\mathbf{h}_p \in \mathbb{R}^{d}$ and $h_{p,c}$ denote the activation at the same positions, and $\mathbf{h}'_p$ the modified activation.

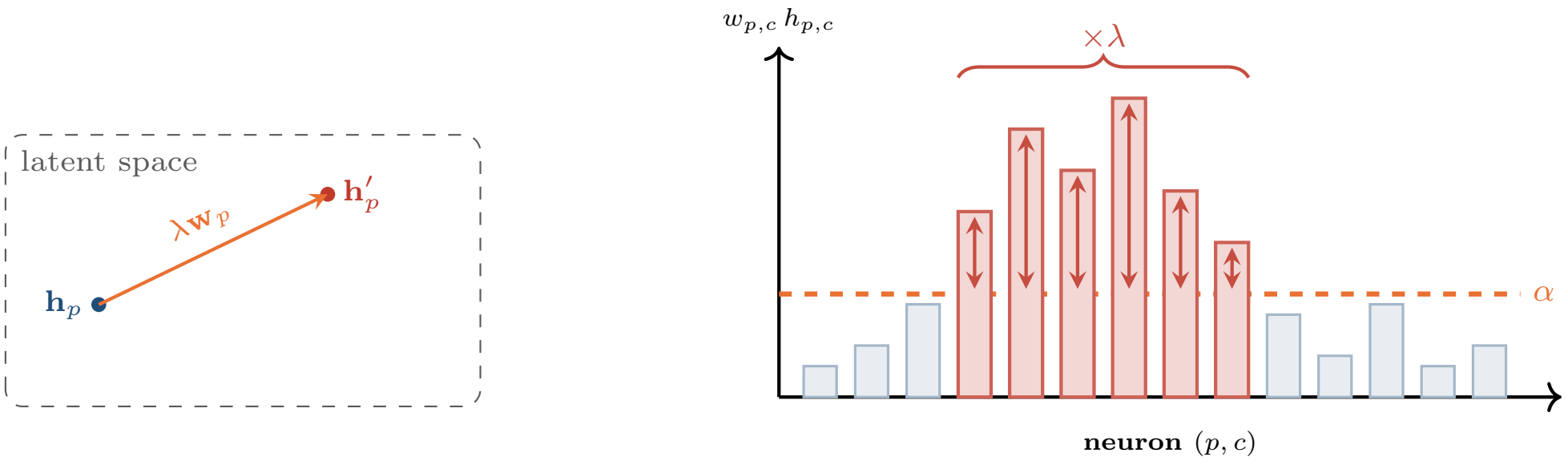
\begin{figure}[tbp]
    \centering
    \begin{subfigure}[b]{0.35\textwidth}
        \centering
        \begin{tikzpicture}[arrow/.style={->, >=stealth, thick}]
            \begin{scope}[scale=0.7]
              \draw[draw=eguGrey, dashed, rounded corners]
                  (-0.3,-1.6) rectangle (5.3,1.6);
              \node[anchor=north west, eguGrey, font=\scriptsize]
                  at (-0.3,1.6) {latent space};
              \fill[eguBlue]  (0.8,-0.4) circle (2.5pt)
                  node[left, font=\scriptsize] {$\mathbf{h}_p$};
              \fill[eguRed]   (3.5, 0.9) circle (2.5pt)
                  node[right, font=\scriptsize] {$\mathbf{h}'_p$};
              \draw[arrow, eguOrange, thick]
                  (0.8,-0.4) -- node[midway, sloped, above, font=\scriptsize]{$\lambda \mathbf{w}_p$}
                  (3.5,0.9);
            \end{scope}
        \end{tikzpicture}
        \vspace{0.5cm}
        \caption{Vanilla additive steering}
        \label{fig:latent_steering}
    \end{subfigure}
    \hfill
    \begin{subfigure}[b]{0.6\textwidth}
        \centering
        \begin{tikzpicture}[
            scale=0.85, transform shape,
            redarrow/.style={<->, >=stealth, color=eguRed!90, thick}
        ]
            \draw[->, thick] (0,0) -- (7.6,0);
            \node[below, font=\scriptsize\bfseries] at (3.8, -0.2) {neuron $(p,c)$};
            
            \draw[->, thick] (0,0) -- (0,3.4) node[above, font=\scriptsize\bfseries] {$w_{p,c}\,h_{p,c}$};

            \draw[dashed, eguOrange, line width=1.2pt] (0,1.0) -- (7.2,1.0);
            \node[eguOrange, right, font=\small\bfseries] at (7.2,1.0) {$\alpha$};

            \foreach \x/\h in {0.4/0.3, 0.9/0.5, 1.4/0.9, 1.9/1.8,
                                2.4/2.6, 2.9/2.2, 3.4/2.9, 3.9/2.0,
                                4.4/1.5, 4.9/0.8, 5.4/0.4, 5.9/0.9,
                                6.4/0.3, 6.9/0.5}{
              \ifdim \h pt > 1.0 pt
                \fill[eguRed!20] (\x-0.16,0) rectangle (\x+0.16,\h);
                \draw[eguRed!80, thick] (\x-0.16,0) rectangle (\x+0.16,\h);
              \else
                \fill[eguBlue!10] (\x-0.16,0) rectangle (\x+0.16,\h);
                \draw[eguBlue!40, semithick] (\x-0.16,0) rectangle (\x+0.16,\h);
              \fi
            }

            \foreach \x/\h in {1.9/1.8, 2.4/2.6, 2.9/2.2, 3.4/2.9, 3.9/2.0, 4.4/1.5}{
              \draw[redarrow] (\x, \h-0.05) -- (\x, 1.05);
            }
            
            \draw [decorate, decoration={brace, amplitude=5pt}, thick, eguRed!90] 
                (1.74, 3.1) -- (4.56, 3.1) node [midway, above=4pt, font=\small\bfseries] {$\times \lambda$};
                
        \end{tikzpicture}
        \caption{MERA spatial gating mask}
        \label{fig:mera_mask}
    \end{subfigure}
    
    \caption{(a) Vector addition in the latent space applying the steering vector $\mathbf{w}_p$, the row of $W$ at token $p$ to the activations $h$. (b) Schematic of the MERA spatial gating mask, showing the conditional selective steering applied to activation positions $p$ exceeding a calibrated threshold $\alpha$.}
    \label{fig:combined_mera_gating}
\end{figure}
\paragraph*{Vanilla additive steering} 
Following \citet{turner2023activation}, we shift the activation $\mathbf{h}_p$ (representations) by the probe weights $W$ across all indices $p$:
\begin{align}\label{eq:vanilla}
  \mathbf{h}'_p = \mathbf{h}_p + \lambda\,\mathbf{w}_p\,,\quad \forall\,p \in \{1,\dots,N\}, \qquad \mathbf{w}_p = \bigl(W/\|W\|_F\bigr)_{p,:}\,,
\end{align}
with the learnable steering strength $\lambda\in\mathbb{R}$ and $\mathbf{w}_p$ the row of the unit-normalised $W$, as shown in Figure~\ref{fig:latent_steering}. This method purely aims to shift the activations uniformly along the direction corresponding to the probe weights, to either strengthen or weaken the concept in the network prediction. For example if the probe weights are trained using the wind target, adding the weights or a multiple is assumed to increase the wind.

\paragraph*{Mechanistic error reduction abstention (MERA)}
Unlike simple vanilla additive steering, MERA \citep{hedstrom2025tmera} restricts the global additive perturbation by inserting a context-dependent per-neuron threshold gate (see the orange dashed line in Figure~\ref{fig:mera_mask}):
\begin{align}\label{eq:mera}
  h'_{p,c} = h_{p,c} + \lambda\,\theta_{p,c} \, , \quad \theta_{p,c} = \begin{cases}
    \dfrac{w_{p,c}\,h_{p,c} - \alpha}{w_{p,c}^{2} + \epsilon} \, w_{p,c} & \text{if } w_{p,c}\,h_{p,c} > \alpha \\[0.6em]
    0 & \text{otherwise}
  \end{cases}
  \qquad \epsilon = 10^{-8},
\end{align}
where $\alpha\in\mathbb{R}$ is a learnable intensity threshold restricting interventions to coordinates $p$ with high target activation (above the red bars in the Figure~\ref{fig:mera_mask}). This gate aims to reduce the risk of oversteering, thereby breaking the network performance (activation too high or low creating invalid outputs). While MERA was developed for LLM research, such a gating could help limit distorting uninvolved atmospheric regions, since the contribution-gated formulation calibrates where and how strongly to intervene.

\begin{figure}[t]
    \centering
    \begin{subfigure}[b]{0.45\textwidth}
        \centering
        \begin{tikzpicture}[
            scale=0.75, transform shape,
            block/.style={rectangle, draw=eguGrey, thick, fill=eguGrey!10, rounded corners, minimum width=2.4cm, minimum height=0.6cm, align=center, font=\scriptsize},
            add/.style={circle, draw=eguOrange, thick, fill=eguOrange!10, inner sep=1pt, font=\bfseries},
            arrow/.style={->, >=stealth, thick}
        ]
            \node (in) at (0,0) {$\mathbf{h}^{(0)}_p$};
            \node[block] (b1) at (0, 1) {Block 1};
            \node[add] (a1) at (0, 2) {+};
            \node[block] (b2) at (0, 3) {Block 2};
            \node[add] (a2) at (0, 4) {+};
            \node[block] (b3) at (0, 5) {Block 3};
            \node[add] (a3) at (0, 6) {+};
            \node[block] (b4) at (0, 7) {Block 4};
            \node[add] (a4) at (0, 8) {+};
            \node (out) at (0, 9) {$\mathbf{h}'^{(4)}_p$};

            \node[font=\scriptsize, text=eguOrange] (v1) at (-1.8, 2) {$\lambda_1\mathbf{w}^{(1)}_p$};
            \node[font=\scriptsize, text=eguOrange] (v2) at (-1.8, 4) {$\lambda_2\mathbf{w}^{(2)}_p$};
            \node[font=\scriptsize, text=eguOrange] (v3) at (-1.8, 6) {$\lambda_3\mathbf{w}^{(3)}_p$};
            \node[font=\scriptsize, text=eguOrange] (v4) at (-1.8, 8) {$\lambda_4\mathbf{w}^{(4)}_p$};

            \draw[arrow] (in) -- (b1);
            \draw[arrow] (b1) -- (a1);
            \draw[arrow] (a1) -- (b2);
            \draw[arrow] (b2) -- (a2);
            \draw[arrow] (a2) -- (b3);
            \draw[arrow] (b3) -- (a3);
            \draw[arrow] (a3) -- (b4);
            \draw[arrow] (b4) -- (a4);
            \draw[arrow] (a4) -- (out);

            \draw[arrow, eguOrange] (v1) -- (a1);
            \draw[arrow, eguOrange] (v2) -- (a2);
            \draw[arrow, eguOrange] (v3) -- (a3);
            \draw[arrow, eguOrange] (v4) -- (a4);
        \end{tikzpicture}
        \caption{Multi-layer additive steering}
        \label{fig:multibackbone blocks_steering}
    \end{subfigure}
    \hfill
    \begin{subfigure}[b]{0.5\textwidth}
        \centering
        \begin{tikzpicture}[
            scale=0.75, transform shape,
            block/.style={rectangle, draw=eguGrey, thick, fill=eguGrey!10, rounded corners, minimum width=2.8cm, minimum height=2.5cm, align=center, font=\scriptsize},
            add/.style={circle, draw=eguOrange, thick, fill=eguOrange!10, inner sep=1pt, font=\bfseries},
            arrow/.style={->, >=stealth, thick},
            matA/.style={rectangle, draw=eguBlue, thick, fill=eguBlue!10, minimum width=2.8cm, minimum height=0.8cm, align=center, font=\scriptsize},
            matB/.style={rectangle, draw=eguRed, thick, fill=eguRed!10, minimum width=2.8cm, minimum height=0.8cm, align=center, font=\scriptsize}
        ]
            \node (in) at (0,0) {$\mathbf{h}_p$};
            \node[block] (backbone) at (0, 2) {Single\\Backbone Block};
            \node[circle, fill, inner sep=1.2pt] (split) at (0, 4.2) {};
            \node[add] (add) at (0, 8) {+};
            \node (out) at (0, 9) {$\mathbf{h}'_p$};

            \node[matA] (A) at (3.5, 5.2) {$A^\top \in \mathbb{R}^{r \times d}$ \\ \tiny (probe top-$r$)};
            \node[matB] (B) at (3.5, 7.0) {$B \in \mathbb{R}^{d \times r}$ \\ \tiny (zeros)};

            \draw[arrow] (in) -- (backbone);
            \draw[-] (backbone) -- (split);
            \draw[arrow] (split) -- node[left, font=\scriptsize] {$\mathbf{h}_p$} (add);
            \draw[arrow] (add) -- (out);

            \draw[arrow, eguBlue] (split) -| (A.south);
            \draw[arrow, eguBlue!80!eguRed] (A.north) -- node[right, font=\scriptsize] {$\mathbb{R}^r$} (B.south);
            \draw[arrow, eguRed] (B.north) |- (add.east);
            
        \end{tikzpicture}
        \caption{Probe-LoRA}
        \label{fig:probelora_steering}
    \end{subfigure}
    
    \caption{(a) Multi-layer additive steering, distributing the globally scaled steering vector $\mathbf{w}_p$ with steering strength $\lambda_{N_{\text{backbone blocks}}}$ across $N_{\text{backbone blocks}}=4$ blocks (3 for ENSO). (b) Probe-LoRA is a targeted rank-$r$ parameter adapter ($BA^\top \mathbf{h}_p$) applied to the residual stream of a single backbone block. The projection matrix $A^\top$ is initialized using the probe direction.}
    \label{fig:multibackbone blocks_lora}
\end{figure}
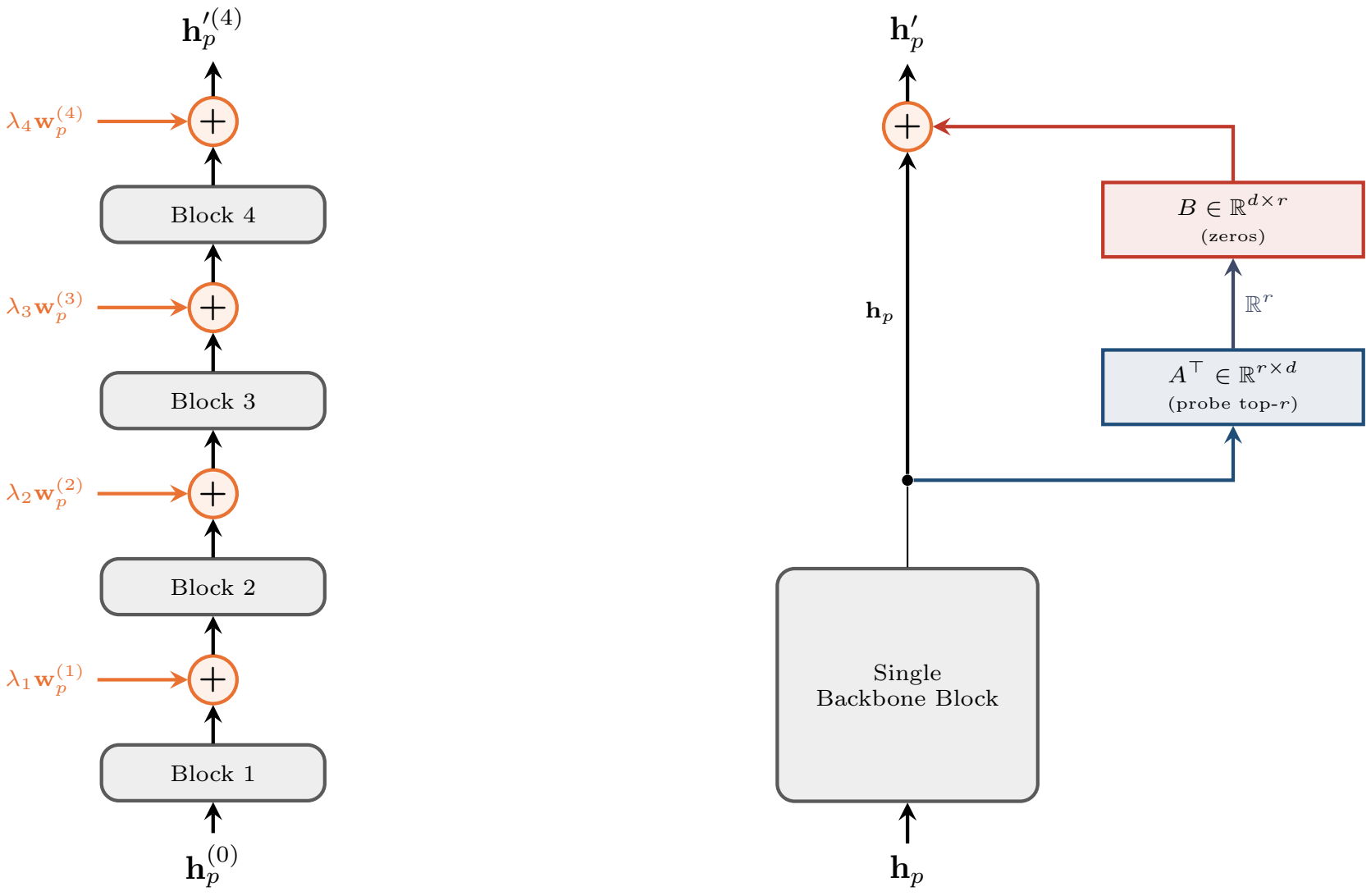

\paragraph*{Multi-layer additive steering} To access multiple intervention sites, global vanilla additive steering can be distributed across multiple backbone blocks~\citep{turner2023activation}. We choose $N_{\text{backbone blocks}}=4$ (3 for ENSO) decoder or encoder blocks:
\begin{align}\label{eq:multibackbone blocks}
  \mathbf{h}'^{(i)}_p = \mathbf{h}^{(i)}_p + \lambda_i\,\mathbf{w}^{(i)}_p\,, \quad \forall\,i \in \{1,\dots,N_{\text{backbone blocks}}\}, \qquad \sum_{i=1}^{N_{\text{backbone blocks}}} \lambda_i = \lambda,
\end{align}
see Figure~\ref{fig:multibackbone blocks_steering}, where $\mathbf{w}^{(i)}_p$ is the unit-normalised probe row of block $i$. The learnable steering strength can be even across all backbone blocks ($\lambda_i = \lambda/N_{\text{backbone blocks}}$, $\mathbf{w}^{(i)}_p = \mathbf{w}^{\ell}_p$ of the headline block) or adapted for each backbone blocks individually. We include multi-layer steering since some atmospheric concept might be present in several backbone blocks and different blocks capture different aspects of the same concept (e.g. different backbone block learn different geographical resolution). Thus, combining changes across several backbone blocks could enable more diverse prediction changes.   

\paragraph*{Probe-based Low Rank Adaptation (Probe-LoRA)}
We build an adaption of the low-rank parameter adapter (LoRA) \citep{hu2022lora} parameterizing a modified hidden state: 
\begin{equation}
    \mathbf{h}'_p = \mathbf{h}_p + B A^\top \mathbf{h}_p, \qquad A = V_{:,1:r}\ \text{with}\ W = U\Sigma V^{\top},\quad B = 0,
    \label{eq:probe-lora}
\end{equation}
where $A \in \mathbb{R}^{d \times r}$ is initialized from the top-$r$ principal directions of the probe weight-vector, $B \in \mathbb{R}^{d \times r}$ ($r \ll d$) is initialized to zero, and all other model parameters remain frozen with trained $A$ and $B$ (see Figure~\ref{fig:probelora_steering}). Unlike conventional LoRA, which applies randomly initialized updates to weights (e.g. changes in attention weights across all blocks) to minimize global (e.g. full-field) errors, Probe-LoRA adapts activations in a single backbone block. By initializing the projection matrix with the linear probe weights and optimizing strictly for the chosen objective (i.e. wind error or ENSO index change), our method is a targeted activation adjustment. This methods offers a more precise dedicated change of the activations and allows for a more flexible use of the probe-identified activations, similar to the gating in MERA.

\subsection{Evaluation and Baselines}\label{sec:eval-baseline}
\paragraph*{Case A} For the ENSO Case Study, we evaluate the mean $\Delta\mathrm{ONI}$ ($\Delta$ Ni\~no~3.4 index). To assess and compare the teleconnection response to interventions during the three different ENSO phases (El Ni\~no/La Ni\~na/Neutral), we extract spatial anomalies across the complete 552-date ERA5 manifestation set~\citep{hersbach2020era5}. Let $F_v(\mathbf{x},t_j,h)$ represent the operational field $v$ at grid target $\mathbf{x}$. Daily means are generated to exclude transient diurnal cycles:
\begin{equation}
  X_{v,j}(\mathbf{x}) \;=\; \tfrac{1}{4}\sum_{h\in\{00,06,12,18\}} F_v(\mathbf{x},t_j,h).
  \label{eq:dailymean}
\end{equation}
To eliminate spurious clustering caused by typical boreal winter seasonal cycles, a strict rolling 90-day ($\pm45$-day) symmetric circular window climatology is subtracted:
\begin{equation}
  w_{jk} \;=\; \frac{\mathbf{1}\!\left[\delta(d_j,d_k)\le 45\right]}
                    {\sum_{k'=1}^{N}\mathbf{1}\!\left[\delta(d_j,d_{k'})\le 45\right]},
  \qquad \sum_k w_{jk}=1,
  \label{eq:climweight}
\end{equation}
yielding pure background anomalies $\bar A_{v,\mathcal{P}}$ per phase:
\begin{equation}
  A_{v,j} \;=\; X_{v,j} - \sum_{k} w_{jk}\,X_{v,k},
  \qquad
  \bar A_{v,\mathcal{P}} \;=\; \frac{1}{|\mathcal{P}|}\sum_{j\in\mathcal{P}} A_{v,j}.
  \label{eq:anoms}
\end{equation}
The composite difference is the phase-minus-neutral differential:
\begin{equation}
  \Delta_{v,\mathcal{P}}(\mathbf{x}) \;=\; \bar A_{v,\mathcal{P}}(\mathbf{x})
  - \bar A_{v,\mathrm{NEU}}(\mathbf{x}),
  \qquad \mathcal{P}\in\{\mathrm{EN},\mathrm{LN}\}.
  \label{eq:enso-composite}
\end{equation}
Finally, the pedicted composite response field (the spatial difference between steered and unsteered trajectories at final step $T=120\,\mathrm{h}$)
\begin{equation}
  M_v(\mathbf{x}) \;=\; \frac{1}{|\mathcal{E}|}\sum_{e\in\mathcal{E}}
  \Bigl[\hat F_v^{\,\mathrm{steered}}(\mathbf{x},e,T{=}120\,\mathrm{h})
       -\hat F_v^{\,\mathrm{unsteered}}(\mathbf{x},e,T{=}120\,\mathrm{h})\Bigr].
       \label{eq:meanfielddiff}
\end{equation}
is compared against the ERA5 composite $\Delta_{v,\mathcal{P}}$. Because transient 5-day forecast anomalies differ in absolute magnitude from quasi-stationary multi-month climate records we compare using amplitude-invariant metrics: specific $\cos\varphi$-weighted regional sign checks~\eqref{eq:reg-index} alongside broad area-weighted tropical Pacific pattern correlations~\eqref{eq:pattern-corr}.
\begin{equation}
  r_{v,\mathcal{P}} \;=\;
  \frac{\sum_{\mathbf{x}\in\Omega}\omega\,
        \bigl(M_v-\langle M_v\rangle_\omega\bigr)
        \bigl(\Delta_{v,\mathcal{P}}-\langle\Delta_{v,\mathcal{P}}\rangle_\omega\bigr)}
       {\sqrt{\sum_{\Omega}\omega\bigl(M_v-\langle M_v\rangle_\omega\bigr)^2\;
              \sum_{\Omega}\omega\bigl(\Delta_{v,\mathcal{P}}-\langle\Delta_{v,\mathcal{P}}\rangle_\omega\bigr)^2}}.
\label{eq:pattern-corr}
\end{equation}
For each index region $\mathcal{R}_i$ (Table~\ref{tab:enso-teleconnection-obs}; six tropical, two extratropical) with its variable $v_i$, the regional index is the $\cos\varphi$-weighted area mean of the model response,
\begin{equation}
  I_{i} \;=\;
  \frac{\sum_{\mathbf{x}\in\mathcal{R}_i}\omega(\mathbf{x})\,M_{v_i}(\mathbf{x})}
       {\sum_{\mathbf{x}\in\mathcal{R}_i}\omega(\mathbf{x})},
  \qquad \omega(\mathbf{x}) = \cos\varphi(\mathbf{x}),
\label{eq:reg-index}
\end{equation}
and the sign test counts the regions whose index carries the same sign as the target phase,
\begin{equation}
  a_i \;=\; \mathrm{1}\!\left[\operatorname{sgn}(I_i) = s_i(\mathcal{P})\right],
  \qquad s_i(\mathcal{P}) =
  \begin{cases} s_i & \mathcal{P} = \text{El Ni\~no} \\ -s_i & \mathcal{P} = \text{La Ni\~na}, \end{cases}
\label{eq:sign-test}
\end{equation}
where $s_i \in \{-1,+1\}$ is the El Ni\~no sign of region $i$ (positive for Ni\~no~3.4 skt, central-Pacific tcwv, western-Pacific $10u$, western Walker msl and north-western North America $2t$; negative for Maritime-Continent tcwv, eastern Walker msl and Aleutian msl). The tropical and extratropical counts $\sum_i a_i$ are reported separately as $k/6$ and $k/2$ and the south-eastern US tcwv proxy is shown but not scored.

\paragraph*{Case B} For the TC Case Study, we quantify maximum sustained wind improvements using a skill score $S = 1 - \mathrm{MAE}_{\text{steered}}/\mathrm{MAE}_{\text{unsteered}}$ which compares both the Mean Absolute Error (MAE) of the predicted maximum sustained wind after the intervention $\mathrm{MAE}_{\text{steered}}$ to the MAE of the original prediction. MAE is the error compared to the observed maximum sustained wind in IBTrACS data. The forecast error is always measured on the maximum sustained wind inside the same $3^\circ$ window that follows the IBTrACS track (the probe target of Section~\ref{sec:exp-data}), and uncertainties are 95\,\% confidence intervals from a bootstrap that resamples whole storms with replacement 2\,000 times, so that the several steps of one storm are never treated as independent samples. 

To further assess the performance of the mechanistic interventions in the context of bias correction, we benchmark the interventions against standard classical post-processing pipelines: constant bias addition, linear Model Output Statistics (MOS), Empirical Quantile Mapping (EQM), and continuous Weibull distribution Quantile Mapping (WQM) (see Appendix~\ref{app:postproc-methods}). These classical post-processing techniques span the usual hierarchy of corrections, from a single offset (bias addition) over a linear rescaling (MOS) to a full remapping of the forecast distribution (EQM, and its parametric form WQM that preserves the Weibull shape of tropical-cyclone wind distributions)~\citep{glahn1972mos,gudmundsson2012downscaling,cannon2015bias, tye2014weibull}. In addition, these technique require low computational cost and can be used with a small number of forecast--observation pairs~\citep{vannitsem2021postprocessing} and have previously been applied to data-driven models~\citep{allen2026aifs,niu2026enhancing,rasp2018postprocessing}.

To validate whether an intervention distorts the forecast field, we use two diagnostics inside a $15^\circ$ box around the storm: the ratio of the mean pixel-to-pixel gradient of the steered to the unsteered wind field (a ratio above 1 means the intervention has added small-scale structure), and the spatial pattern correlation of the steered field with the ERA5 field at the valid time and, where available, with the SAR wind field (Section~\ref{sec:exp-data}). The correlation is insensitive to the overall magnitude testing the shape of the field rather than the size of the correction.

\section{Results} \label{sec:exp-and-res}

\subsection{Case Study A --- Scientific Discovery and Attribution in ENSO}\label{sec:enso-caseA}

To assess whether linear probing and interventions are useful to evaluate the learned DLWP models processes, we start by investigating ENSO in Aurora's activation space and predictions. We assess, a widely used characterization of ENSO, the 
Ni\~no~3.4 index, a scalar index, which measures regional sea surface temperature anomalies in the central equatorial Pacific and provides a definition of the ENSO phases~\citep{trenberth1997definition} (see Section~\ref{sec:data-model} for details on data and processing). 

\subsubsection{Concept identification: Linear probing} 
First, we aim to understand whether the DLWP model Aurora represents ENSO in the learned activation space. To this end, we first train linear probes, using a dense ridge regression. Across nine backbone blocks of the Aurora model (Table~\ref{tab:enso-layers}a) we use the linear probes to identify the representation vector that represents the Nino3.4 index. Given a regression achieves a successful fit (e.g. low error) between all activations in the backbone blocks and the Nino3.4 index of the corresponding Aurora prediction, we can assume that the backbone blocks contains a linear representation of the Nino3.4 index. The weights of the successful probe then indicate the activations in Aurora that represent the Ni\~no~3.4 index (see Section~\ref{sec:methods}). Given a successful probe and identified activations, we can intervene on these activations and assess the corresponding changes in Aurora's predictions.
To this end, we deploy the four representation interventions (single-block vanilla steering, gated MERA, multi-layer steering, and a rank-4 channel Probe-LoRA) either by adding a unit-normalized dual-ridge vector (trained $\lambda$ additive/vanilla steering), applying a contribution-gated change across the activations identified by the probe (MERA), adding block-specific ($\lambda_{\text{block}}$) ridge vectors across three decoder stages (dec.$0.0$, dec.$1.0$, and dec.$2.0$), or optimizing a rank-4 channel adapter ($BA\mathbf{h}$) initialized from the probe's weights optimized across the 20-step rollout (Probe-LoRA).

Our results are presented in Table~\ref{tab:enso-layers}a. All tested backbone blocks lead to similar regression success (e.g. Ni\~no~3.4 index prediction performance) with the RMSE varying only between 0.41 and 0.47. These results indicate that given the scalar Ni\~no~3.4 index, linear regression is able to identify neurons that represent the ENSO index, independent of the predicted ENSO phase and the chosen backbone blocks (see the first column Table~\ref{tab:enso-layers}a  and \ref{app:detailed-probes} for the RMSE of each phase). Given the architectural structure of Aurora where for all backbone blocks each neuron corresponds to a specific latitude and longitude region (see Table~\ref{tab:token-layout}), we can visualize the resulting linear probe weights $\mathbf{W}$. In line with the probe results, we find that for all blocks non-zero weight values concentrate in the ENSO region (see Figure~\ref{fig:probe-weights} and~\ref{fig:enso-probe-weights-layers}).
Thus, our findings indicate that each backbone block contains a linear activation representation of ENSO and we assume that across all blocks we can change the predicted ENSO strength and phase.
\begin{table}[t]
\small
\setlength{\tabcolsep}{6pt}
\renewcommand{\arraystretch}{1.12}

\raggedright
\textbf{a $\mid$ backbone blocks sweep across Aurora backbone blocks}\\[3pt]
\centering
\resizebox{\textwidth}{!}{\begin{tabular}{l c ccc}
\toprule
Backbone & Probe RMSE (K) $\downarrow$ & \multicolumn{3}{c}{Vanilla Steering $\Delta\mathrm{ONI}$ (K) at $|\lambda|=300$} \\
\cmidrule(lr){3-5}
Block & [95\% CI] & El Ni\~no ($-300$) & La Ni\~na ($+300$) & Neutral ($\pm300$) \\
\midrule
e$.0.0$ & 0.41\,{\scriptsize[0.36,\,0.47]} & $-20.44$\,{\scriptsize[$-$20.48,\,$-$20.40]} & $+18.50$\,{\scriptsize[18.42,\,18.59]} & $19.28$\,{\scriptsize[19.24,\,19.32]} \\
e$.0.5$ & 0.42\,{\scriptsize[0.36,\,0.48]} & $-27.72$\,{\scriptsize[$-$27.79,\,$-$27.63]} & $+24.65$\,{\scriptsize[24.53,\,24.75]} & $25.94$\,{\scriptsize[25.89,\,25.98]} \\
e$.1.0$ & 0.42\,{\scriptsize[0.36,\,0.48]} & $-1.20$\,{\scriptsize[$-$1.22,\,$-$1.18]} & $+1.66$\,{\scriptsize[1.64,\,1.68]} & $1.47$\,{\scriptsize[1.46,\,1.49]} \\
e$.1.9$ & 0.47\,{\scriptsize[0.40,\,0.53]} & $-0.86$\,{\scriptsize[$-$0.88,\,$-$0.84]} & $+1.05$\,{\scriptsize[1.04,\,1.07]} & $0.97$\,{\scriptsize[0.96,\,0.98]} \\
e$.2.0$ & 0.46\,{\scriptsize[0.39,\,0.52]} & $-1.88$\,{\scriptsize[$-$1.91,\,$-$1.85]} & $+2.78$\,{\scriptsize[2.72,\,2.83]} & $2.26$\,{\scriptsize[2.24,\,2.29]} \\
e$.2.7$ & 0.45\,{\scriptsize[0.39,\,0.51]} & $-1.90$\,{\scriptsize[$-$1.92,\,$-$1.87]} & $+2.70$\,{\scriptsize[2.64,\,2.75]} & $2.25$\,{\scriptsize[2.23,\,2.28]} \\
\addlinespace[3pt]
d$.0.0$ & 0.45\,{\scriptsize[0.39,\,0.52]} & $-1.82$\,{\scriptsize[$-$1.85,\,$-$1.80]} & $+2.43$\,{\scriptsize[2.38,\,2.49]} & $2.09$\,{\scriptsize[2.06,\,2.11]} \\
d$.1.0$ & 0.46\,{\scriptsize[0.40,\,0.52]} & $-1.15$\,{\scriptsize[$-$1.18,\,$-$1.13]} & $+1.57$\,{\scriptsize[1.55,\,1.60]} & $1.38$\,{\scriptsize[1.36,\,1.40]} \\
d$.2.0$ & $0.47$\,{\scriptsize[0.40,\,0.54]} & $-4.54$\,{\scriptsize[$-$4.57,\,$-$4.51]} & $+4.67$\,{\scriptsize[4.65,\,4.70]} & $4.63$\,{\scriptsize[4.60,\,4.64]} \\
\bottomrule
\end{tabular}}

\vspace{0.4cm}

\raggedright
\textbf{b $\mid$ Comparison of intervention methods at headline block d.2.0}\\[3pt]
\centering
\resizebox{\textwidth}{!}{\begin{tabular}{l l ccc}
\toprule
Method & Target / Scale & El Ni\~no & La Ni\~na & Neutral \\
\midrule
Vanilla     & $|\lambda|=300$ 
            & $-4.54$\,{\scriptsize[$-$4.57,\,$-$4.51]} 
            & $+4.67$\,{\scriptsize[4.65,\,4.70]} 
            & $\pm4.63$\,{\scriptsize[$\pm$4.61,\,$\pm$4.64]} \\
\addlinespace[2pt]
MERA        & $|\lambda|=1$ 
            & $-0.010$\,{\scriptsize[$-$0.010,\,$-$0.009]} 
            & $+0.010$\,{\scriptsize[$+$0.010,\,$+$0.009]} 
            & $\pm0.010$\,{\scriptsize[0.010,\,0.009]} \\
\addlinespace[2pt]
Multi-layer & $|\lambda|=300$ 
            & $-1.15$\,{\scriptsize[$-$1.16,\,$-$1.14]} 
            & $+1.24$\,{\scriptsize[1.23,\,1.25]} 
            & $\pm1.23$\,{\scriptsize[$\pm$1.22,\,$\pm$1.24]} \\
\addlinespace[2pt]
Probe-LoRA  & adapter trained for a $3$\,K reversal  
            & $-0.30$\,{\scriptsize[0.41,\,0.20]} 
            & $+0.19$\,{\scriptsize[$+$0.12,\,$+$0.25]} 
            & $\pm0.19$\,{\scriptsize[$\pm$0.14,\,$\pm$0.25]} \\
\bottomrule
\end{tabular}}

\vspace{0.25cm}
\caption{\textbf{ENSO linear-probe error and steering response across Aurora backbone blocks.}
  \textbf{a}, Held-out probe root-mean-square error (RMSE) on the 112 test events and the vanilla additive steering responses ($\Delta\mathrm{ONI}$ in K) across nine backbone blocks.
  \textbf{b}, Comparison of four intervention methods evaluated at primary block dec$.2.0$.
  Values report mean rollout shifts ($T+6$\,h to $T+120$\,h) for $n=30$ held-out events (validation and test splits) per ENSO phase, with 95\% bootstrap confidence intervals (CI) in brackets (2,000 resamples).}
\label{tab:enso-layers}
\end{table}
\subsubsection{From probing to intervention: vanilla steering}  
To study the assumption that each backbone block and the corresponding activations in that block provide a causal lever to intervene in the ENSO prediction, we focus first on the direct additive change of the activations by applying vanilla steering across all nine backbone blocks at steering strength $\lambda=\pm300$. We report the relative change in the Ni\~no3.4 index (ONI before compared to after the steering) in the last three rows of Table~\ref{tab:enso-layers}a.
While probing results are not sensitive to the applied backbone blocks, the effects of intervention vary. The results show that intervening in the first encoder block (enc$.0.0$) and the following backbone blocks (enc$.0.5$), shifts the ENSO index strongly ($|\Delta\mathrm{ONI}|\leq18.5$K) in the direction of the chosen $\lambda$ (sign of the change matches the sign of $\lambda$) and that the strength of the shift in ONI depends on the ENSO phase of the unsteered prediction.  In contrast, steering the last decoder backbone blocks (dec$.2.0$) results in a lower consistent absolute change in the index for each of the ENSO phases, i.e. $|\Delta\mathrm{ONI}|\approx4.6$K for all three phases. This means, for example, that when steering a prediction during El Ni\~no at the early encoder backbone blocks the change would be strong fo the same steering strength and different to the change in prediction when steering during La Ni\~na. For the other encoder (enc$.1.0$ to enc$.2.7$) and decoder blocks (dec$.0.0$, dec$.1.0$) we find lower performance in terms of the resulting response magnitude to the same steering strength($|\Delta\mathrm{ONI}|\leq2.8$K) (for further analysis on the difference of the steering impact of the different backbone blocks see Appendix~\ref{app:enso-matched3K}). 

While we find that not all backbone blocks provide a consistent steering impact across phases given a fixed $\lambda$, we study the impact of the steering strength across backbone blocks. A $\lambda$-ablation (see \ref{app:enso-methods}) reveals a consistent linear response to increases in steering strength $\lambda$ (for dec$.2.0$ ENSO index changes by $0.0156\,\mathrm{K}$ per unit $\lambda$ across all ENSO phases). In addition, consistent vanilla steering in each rollout step yields an accumulation of the steering impact, as the model retains part of the steering and the change becomes stronger with each rollout step that is steered. In contrast, if we stop steering at a given step in the rollout the system will relax back towards the unsteered state with a discontinuous jump in the first step and more smooth relaxation over the following steps. 

\begin{figure}[th]
    \centering
    \includegraphics[width=0.9\linewidth]{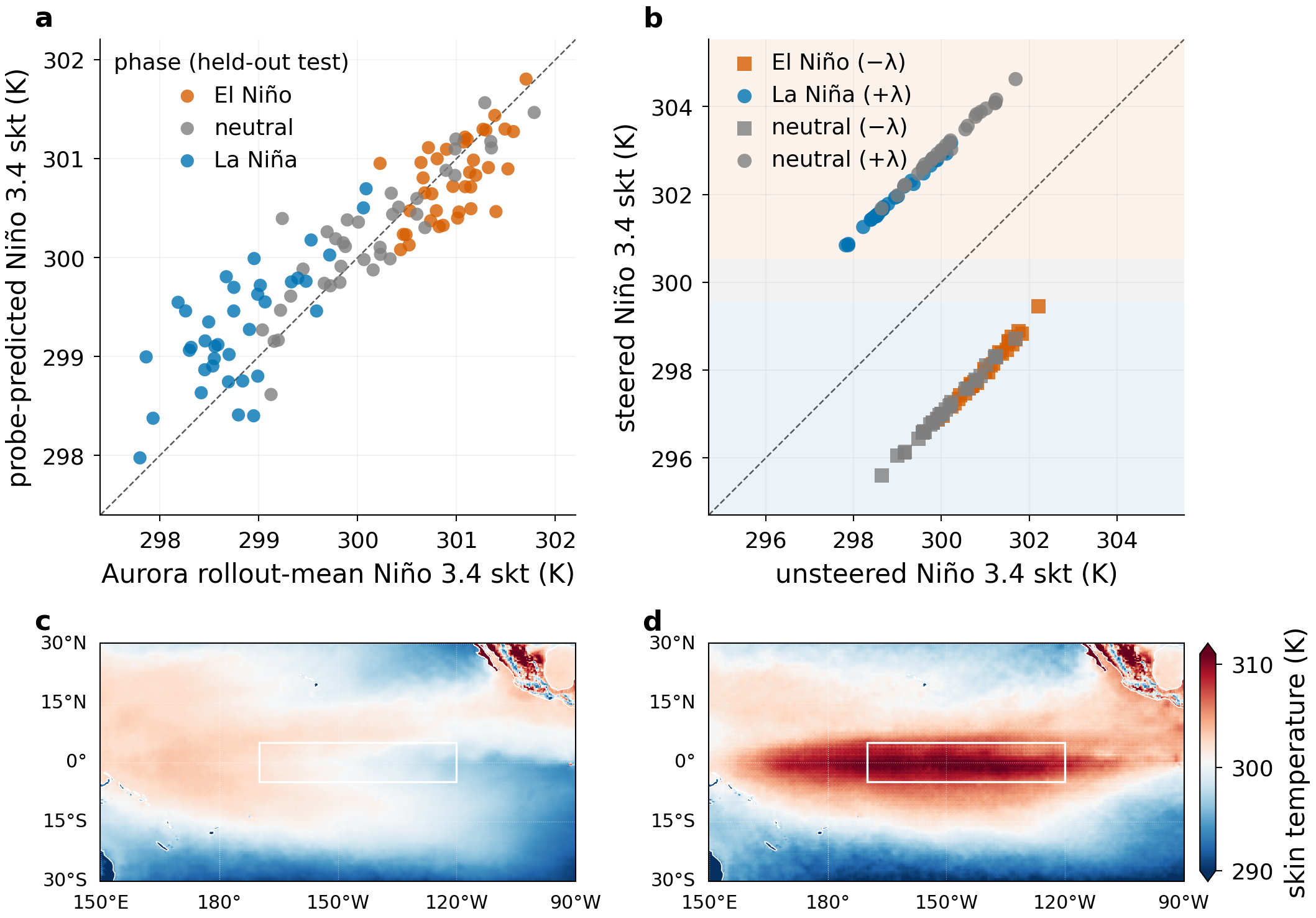}
    \caption{\textbf{Latent probing and representation steering of the ENSO state.}
  (\textbf{a}) Probe-predicted versus unsteered Aurora rollout-mean Ni\~no~3.4 skin temperature at dec$.2.0$ for held-out test events ($r = 0.91$; dashed line indicates $y = x$), coloured by unsteered ONI phase.
  (\textbf{b}) Phase reversal achieved by vanilla additive steering at dec$.2.0$. Steering strengths were calibrated on validation data to achieve a $3\,\mathrm{K}$ shift against the initial phase and applied to held-out events. The steered versus unsteered scatter plot shows that the intervention successfully changes every event into the opposite ONI phase band (shaded regions).
  (\textbf{c},\textbf{d}) Tropical-Pacific skin temperature fields for steered to an El Ni\~no event ($T+120$\,h lead time, initialised 2024-01-04) showing unsteered (\textbf{c}) and vanilla-steered (\textbf{d}) skt forecasts. The warming response is physically coherent and spatially confined to the equatorial band centered on the Ni\~no~3.4 bounding box (white rectangle).}
    \label{fig:enso-headline}
\end{figure}

Lastly, we provide examples of both the linear probe (regression) results and the steering response by visualizing the probe skill, steering response and an skt field of the original and steered prediction. Given the previous findings, these results focus on dec$.2.0$. Figure~\ref{fig:enso-headline}a shows the held-out probe predicted Ni\~no~3.4 index over the Aurora predicted Ni\~no~3.4 index (regression target) indicating high regression skill (dots aligning with black dash line). While this plot is representative for all backbone blocks, Figure~\ref{fig:enso-headline} b displaying the change in predicted Ni\~no~3.4 index produced by vanilla steering highlights the symmetric steering impact for the different phases which we find for steering at dec$.2.0$. In this steering experiment (same as in Table~\ref{tab:enso-layers}) we chose the steering strength $\lambda$ such that each ENSO phase is flipped, with neutral steered towards El Ni\~no (circle in orange region) and La Ni\~na (square in blue region) respectively. We visualize the change in phase by the color and shape of the scatter symbol, indicating the phase of the unsteered prediction and the shading of the plot area, indicating the phase of the ENSO index after steering. In the bottom row of Figure~\ref{fig:enso-headline}(c and d) we show an exemplary comparison of the predicted skin temperature field to the prediction after steering towards a phase reversal from El Ni\~no to La Ni\~na. The corresponding predicted field also matches similar days in ERA5 (matched ENSO phase and index, see Figure~\ref{fig:enso-skt-era5-compair}). Thus, overall, the results on vanilla steering confirm that the identified activations of each backbone block can be used as levers to change the strength and sign of predicted ENSO index. However, while all blocks respond to steering especially steering applied at dec$.2.0$ provides a consistent prediction change, equivalent across all phases.

\subsubsection{Comparing interventions} 
Using vanilla additive steering, we validated that the identified activations can be used as levers to change Aurora's ENSO prediction. However, different interventions might impact the predictions differently, helping us to further understand the learned activation patterns and Aurora's predictions. Thus, we next apply and compare the four intervention techniques, focusing on dec$.2.0$ (see Table~\ref{tab:enso-layers}b). 
We find that vanilla additive steering is the most effective approach for the ENSO target. In other words, while each method is tuned such that we can flip the phase of each ENSO phase (El Ni\~no to La Ni\~na, La Ni\~na to El Ni\~no and neutral in either direction), only with vanilla steering we can steer the Ni\~no~3.4 index successfully to flip the phases starting from all phases. Specifically, at a steering magnitude of $|\lambda| = 300$ (El Ni\~no $\lambda = -300$ and La Ni\~na $\lambda =+300$), vanilla additive steering drives predicted skt and the Ni\~no~3.4 index in either direction, producing an exact shift of $\pm4.6\,\mathrm{K}$ with 100\% change accuracy (all samples in the test set can be changed). In contrast to vanilla steering, more complex methods are not able to recover the same intervention impact. In multi-layer steering, independent experiments show that steering signal across blocks does not accumulate but vanishes. Thus, the final prediction change stems from the final steered backbone blocks. We note, however, that at a higher computational effort, i.e. explicitly tuning $\lambda$ for each backbone block to negate the effect, we can achieve results closer to vanilla (see Appendix~\ref{app:inter-comparison} and Appendix~\ref{app:sparse-probe}). For both MERA and Probe-LoRA performance limitations arise from implementation-specific reasons. While MERA fails to meaningfully influence the predicted ENSO phase given the ridge probe weights (see Appendix~\ref{app:inter-comparison}), Probe-LoRA achieves modest shifts ($-0.30\,\mathrm{K}$ / $+0.19\,\mathrm{K}$) due to its memory efficient loss, targeting only a single rollout step (see Appendix~\ref{app:inter-comparison}). 

To further compare how the different interventions change Aurora's ENSO predictions, we analyze the predicted spatial fields in terms of smoothness. For example, we assess if a strengthening El Ni\~no smoothly increases regional temperature values without inflating individual pixels. While the skt map in Figures~\ref{fig:enso-headline}c, d confirm that the phase shift produces a spatially coherent warming response strictly localized within the Ni\~no~3.4 region, Figure~\ref{fig:enso-crossmethod} shows the four interventions side by side on an El Ni\~no event. Complementary to the field maps we quantify the impact of steering on the predicted fields, by analyzing whether predicted spatial fields align with expected physical constraints and boundaries. For example, does a strengthening El Ni\~no smoothly increases regional temperature values without inflating individual pixels. The last row in Table~\ref{tab:enso-matched3K-rev} confirms the exemplary maps indicating that the steered fields do not violate physical smoothness across predicted variables.

\subsubsection{ENSO teleconnections}
We aim to show that mechanistic interventions can be used as a scientific tool to assess whether Aurora learns ENSO as a physically coupled phenomenon. To this end, we assess whether the intervention-induced change in the ENSO-related activations in Aurora yields patterns in the predictions corresponding to established teleconnection responses (linked weather and climate patterns across the globe)~\citep{lee2019enso, yeh2018enso,cai2021changing,ceppi2021pattern, spuler2026disentangling}. For instance, El Ni\~no induces a weakened and shifted Walker circulation~\citep{bjerknes1969atmospheric}, weakened equatorial trade winds accompanied by eastward warm anomalies~\citep{rasmusson1982variations}, drying over the Maritime Continent with enhanced central Pacific moisture~\citep{ropelewski1987global}, and extended extra-tropical impacts including a deepened Aleutian low and higher temperatures over northwestern North America~\citep{horel1981planetary,wallace1981teleconnections,trenberth1998progress,alexander2002atmospheric}. 
To define these expected ERA5 teleconnections, we calculate the phase-minus-neutral composite (see Section~\ref{sec:exp-data}).

\begin{figure}[t]
    \centering
    \includegraphics[width=0.9\linewidth]{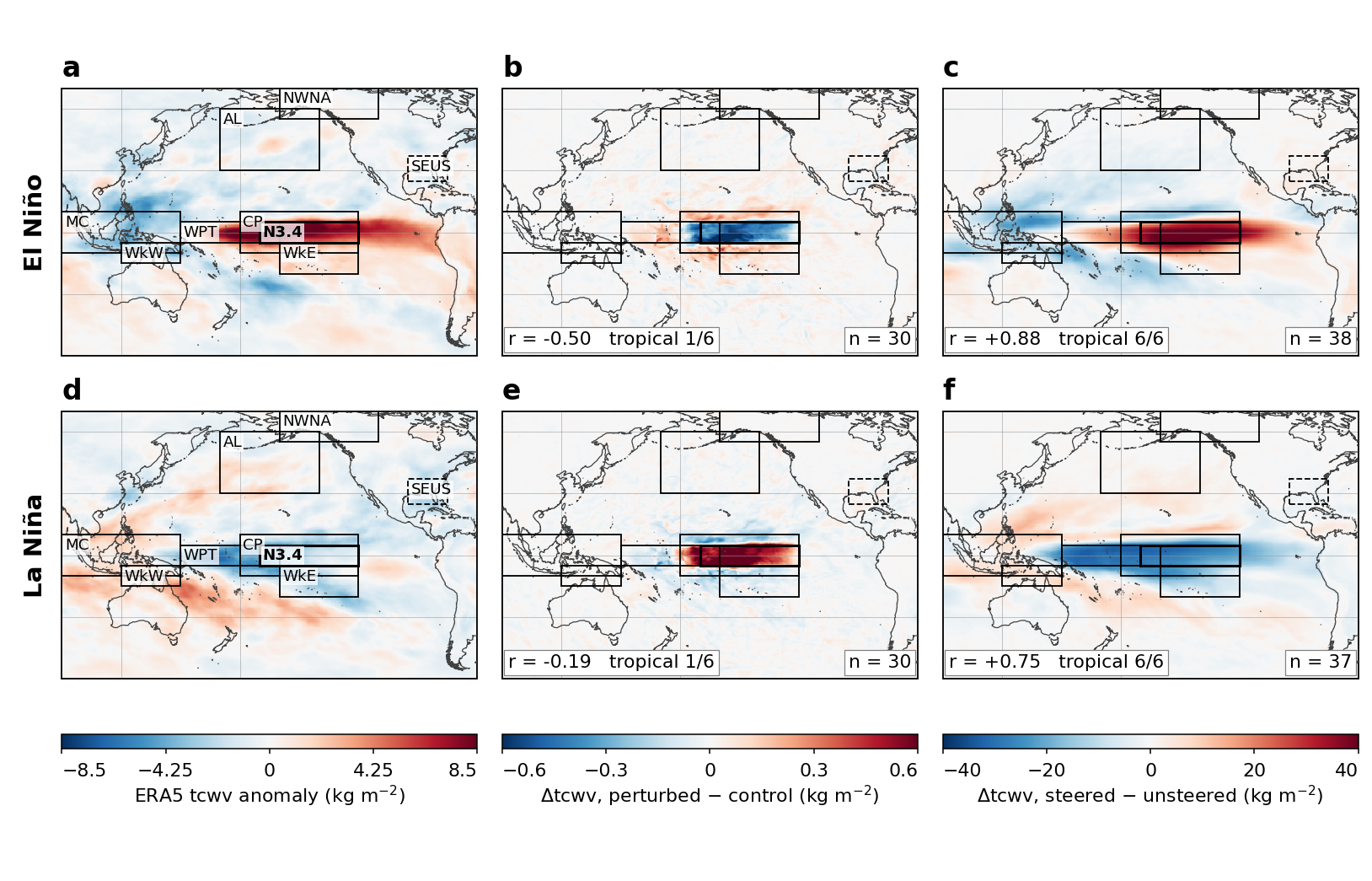}
    \caption{\textbf{Remote ENSO teleconnection response in total column water vapour (tcwv).}
Rows depict El Ni\~no (\textbf{a}--\textbf{c}) and La Ni\~na (\textbf{d}--\textbf{f}).
(\textbf{a},\textbf{d}) Observed ERA5 composite anomalies.
(\textbf{b},\textbf{e}) Input-perturbation control ($\pm3$\,K Ni\~no~3.4 forcing, $T+120$\,h across test samples).
(\textbf{c},\textbf{f}) Vanilla steering at dec$.2.0$ ($\lambda=\pm300$, $T+120$\,h across test samples). Boxes mark regional sign-test indices an the colour scales are normalized per column.
Tropical Pacific pattern correlations ($r$) show that surface input perturbations produce anti-correlated relaxation patterns ($r = -0.50, -0.19$; 1/6 tropical signs), whereas vanilla steering reproduces canonical teleconnections ($r = +0.88, +0.75$; 6/6 signs), capturing the central Pacific--Maritime Continent moisture dipole.}
    \label{fig:enso-teleconnection-maps}
\end{figure}

We quantify the model's intervention response by calculating the mean spatial difference between the steered and unsteered forecasts at the final $T=120\,\mathrm{h}$ lead time (Equation~\ref{eq:meanfielddiff}). While in principle location, pattern, and amplitude of the teleconnection signal are important, a 5-day forecast perturbation differs in absolute magnitude from a long-term seasonal anomaly, which we use for the ERA5 composites. Thus, we assess physical fidelity using two amplitude-invariant metrics: area-weighted pattern correlation against the ERA5 composite over the tropical Pacific and a regional sign test across key geographical sites based on area means (see Section~\ref{sec:methods}).

Figure~\ref{fig:enso-teleconnection-maps} shows the total column water vapor composites as an example of the teleconnection patterns, with other variables presented in Appendix~\ref{app:teleconnections}. After vanilla steering ($\lambda=+300$) we observe a robust tropical Pacific pattern correlation of $+0.88$ (El Ni\~no) and $+0.75$ (La Ni\~na) for tcwv, and correct recovery of the expected signal sign in 6 out of 6 predefined tropical regions. Conversely, when applying the input-perturbation (detailed in Appendix~\ref{app:input-control}) Aurora's forecast yields anti-correlated patterns ($r = -0.47$) and matching the signal sign only in 1 out of 6 regions due to the model relaxation. Since steering changes the internal activations in the backbone, the impact translates to all predicted variables. Thus, we can assess the whole atmospheric system response across both the predicted surface and atmospheric variables. Across all phases and variables, our results (see Table~\ref{tab:enso-teleconnection-scores}) confirm that Aurora's vanilla steering response effectively replicates observed global dynamics, indicating physically consistent behavior. While more targeted input perturbation can also be used to study learned dynamics \citep{hakim2024dynamical}, such perturbations mostly require dedicated design or trained data-driven generators \citep{zhou2025ai}. Thus, overall, our results demonstrate that linear probes in combination with mechanistic interventions provide a training-free, direct lever to assess learned dynamics.

\subsection{Case Study B --- Operational Bias correction in TC maximum sustained wind}
\label{sec:wind-caseB}
In case study B, we assess whether linear probing and mechanistic interventions can be used to find and correct forecast biases in the learned activations.
The correction of forecast biases is another urgent challenge in DLWP models and weather forecasting. Recent validation studies revealed that state-of-the-art DLWP models, including Aurora, systematically underestimate, for example, tropical cyclone (TC) maximum sustained wind intensities relative to observed tracking data, a pattern potentially inherited from the ERA5 reanalysis training data~\citep{Gomez2025,Sahu2025}. Here, we first apply a sparse linear probe to identify the potential learned activation patterns of the maximum sustained wind. Next, we study if we can use the mechanistic interventions to change the activations and increase the predicted maximum sustained wind prediction to mitigate the bias.

Since existing studies of the wind bias focus on the first version of Aurora (v1.0), we perform probing and interventions on Aurora v1.0. We account for potential representations and interventions discrepancies by performing a smaller case study on Aurora v1.5, indicating comparable results (see Appendix~\ref{app:wind-v1p5}). 

\subsubsection{Linear Probes} 
First, we use ElasticNet~\citep{zou2005elasticnet} as linear probe to investigate whether the activations in Aurora's learned latent space represent the maximum sustained wind. To this end, we train individual probes for nine backbone blocks (six encoder and three decoder backbone blocks) and for each of the six ocean basins (see Section~\ref{sec:data-model}). Each probe maps the activations of the block to the maximum sustained wind in the corresponding Aurora forecast. Across all backbone blocks, we find that linear probes result in limited skill (held-out $R^2<0.4$, see Table~\ref{tab:probing-r2}(i)). The probe accuracy reveals no significant backbone blocks (all probe performances are comparable within the confidence intervals). To exemplify the probe performance we focus on dec$0.0$ and visualize the probe prediction over the maximum sustained wind predicted by Aurora in Figure~\ref{fig:wind-headline}a. This shows that the linear probe can only provide a limited forecast of the maximum sustained wind given the activations. These results indicate that maximum sustained wind is not represented linearly in Aurora, in line with recent findings~\citep{kasteleyndoes,mathai2026mechanistic}. In other words, for maximum sustained wind, linear probes might be limited in identifying learned activations which represent the cyclone maximum sustained wind prediction.


\subsubsection{Probe to intervention: vanilla steering}
While linear probes appear to be limited in identifying activations that contain a linear concept of maximum sustained wind, probe activations might still contain wind information. Thus, we apply vanilla additive steering to assess whether the probe activations can still be used in direct intervention. For the vanilla steering we add a normalized, standardized per-basin elastic-net probe vector at a tuned strength ($\lambda$ is optimized towards a minimal MAE between prediction and IBTracs). We report the skill of vanilla steering for bias mitigation (see Section~\ref{sec:methods}) in Table~\ref{tab:probing-r2}(ii) for each basin and backbone block. We find that, vanilla steering results in a limited steering skill with measurable impact only for steering in the EP basin. These results further confirm that to identify and manipulate the maximum sustained wind in the Aurora forecast requires more complex approaches. 

\subsubsection{Intervention method comparison} 
\begin{figure}[t]
    \centering
    \includegraphics[width=0.9\linewidth]{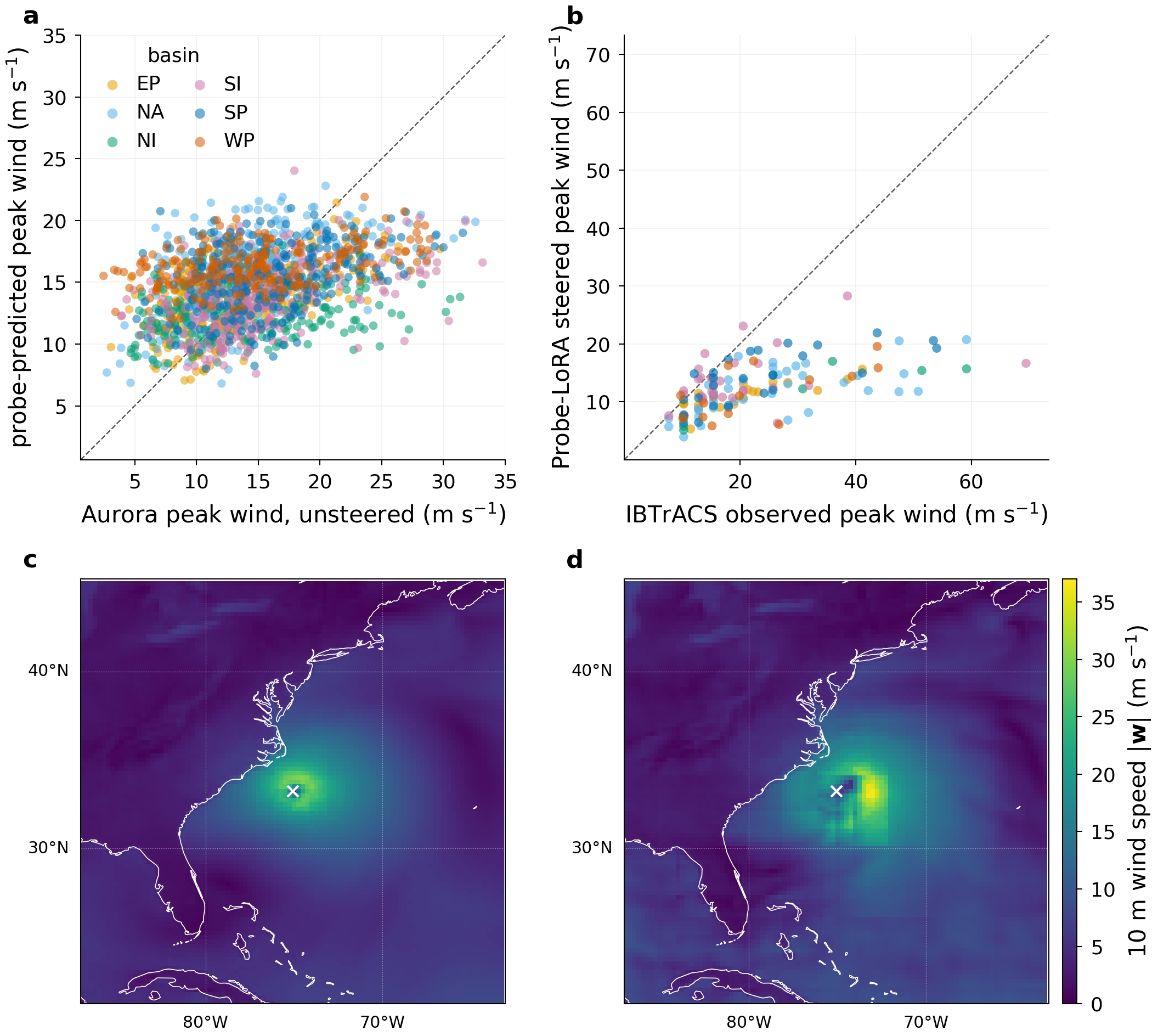}
    \caption{\textbf{Latent probing and Probe-LoRA intervention for tropical cyclone maximum sustained wind.}
  (\textbf{a}) Probe-predicted peak 10\,m wind speed at dec$.0.0$ versus Aurora's original rollout maximum sustained wind across six ocean basins on held-out test storms ($n = 1649$ storm steps, pooled $r = 0.41$; dashed line indicates $y = x$).
  (\textbf{b}), Probe-LoRA maximum sustained wind at the final rollout step ($T+120$\,h) versus IBTrACS observed maximum sustained wind for grouped test storms ($n = 137$ storm steps, $r = 0.58$). The intervention successfully shifts maximum sustained winds towards observations, though intensities for extreme storms remain compressed.
  (\textbf{c},\textbf{d}) 10\,m wind speed field ($|\mathbf{w}|$) for Hurricane Florence ($T+24$\,h lead time, initialised 2018-09-12) for the original (\textbf{c}) and Probe-LoRA-steered (\textbf{d}) forecasts on a common colour scale. Crosses mark the observed IBTrACS position at the valid time.}
  \label{fig:wind-headline}
\end{figure}

To further assess the use of mechanistic interventions and discern whether the limited probe quality impacts the intervention skill, next, we compare all four intervention methods. To this end, we focus on a single backbone block. Given the similar linear probe performance, we choose a backbone block based on both activation size (computational cost) and the results of vanilla steering. The first decoder block (dec$.0.0$) has the lowest dimensionality and steering achieves measurable skill in the EP basin (see Table~\ref{tab:wind-backbone blocks}). 
Similar to vanilla steering, we tune the contribution-gate used in MERA and the rank parameter in Probe-LoRA which we optimize to achieve the lowest MAE between prediction and IBTracs (see Appendix~\ref{app:multi-layer}). For multi-layer steering, we distribute the tuned steering strength $\lambda$ is uniformly across four consecutive blocks. 
The intervention skill across all four methods is reported in Table~\ref{tab:wind-methods}(iii). The results show that, all steering methods (Vanilla, MERA, and multi-layer steering) fail to improve the wind bias. Both vanilla and multi-layer steering yield minimal positive skill ($\approx0.00$), while MERA yields no skill ($-0.08$). Only Probe-LoRA successfully achieves significant bias correction. Probe-LoRA yields skill improvements of $+0.24$ at a 24\,h lead time, decreasing to $+0.16$ at 120\,h. Figure~\ref{fig:wind-headline}b shows the impact of the intervention on the maximum sustained wind predictions based on the alignment between the maximum sustained wind after the intervention (Probe-LoRA) and the IBTrACS observed maximum sustained wind. We also assess the intervention impact on the wind field predictions. The example in Figures~\ref{fig:wind-headline}(c, d) for Hurricane Grace illustrates that Probe-LoRA selectively and consistently reinforces the hurricane intensity.

\begin{table}[t]
\centering
\resizebox{\textwidth}{!}{%
\begin{tabular}{llccccccccc}
\toprule
 & & e$.0.0$ & e$.0.5$ & e$.1.0$ & e$.1.9$ & e$.2.0$ & e$.2.7$ & d$.0.0$ & d$.1.0$ & d$.2.0$ \\
\midrule
\multicolumn{2}{l}{\textit{(i) Probe mean RMSE (m\,s$^{-1}$)}} & 4.94 $\pm$ 0.31 & 4.92 $\pm$ 0.32 & 4.95 $\pm$ 0.34 & 4.94 $\pm$ 0.31 & 5.03 $\pm$ 0.30 & 4.97 $\pm$ 0.32 & 5.01 $\pm$ 0.31 & 5.02 $\pm$ 0.33 & 5.01 $\pm$ 0.27 \\
\midrule
\multirow{8}{*}{\shortstack[l]{(ii) Vanilla\\skill $S$, $T{+}24$\,h}}
 & EP & $+0.00$ & $-0.00$ & $+0.00$ & $+0.01$ & $+0.15$ & $+0.13$ & $+0.16$ & $+0.07$ & $+0.02$ \\
 & NA & $+0.00$ & $-0.00$ & $+0.00$ & $-0.00$ & $+0.00$ & $-0.00$ & $-0.07$ & $+0.01$ & $+0.00$ \\
 & NI & $+0.01$ & $+0.00$ & $-0.00$ & $+0.00$ & $+0.03$ & $-0.01$ & $-0.08$ & $+0.03$ & $-0.00$ \\
 & SI & $-0.00$ & $+0.03$ & $-0.00$ & $-0.00$ & $-0.00$ & $-0.00$ & $-0.06$ & $+0.00$ & $-0.00$ \\
 & SP & $+0.00$ & $-0.02$ & $-0.00$ & $+0.00$ & $-0.00$ & $+0.00$ & $-0.09$ & $-0.00$ & $+0.00$ \\
 & WP & $+0.00$ & $+0.05$ & $-0.00$ & $-0.00$ & $-0.00$ & $-0.08$ & $+0.10$ & $-0.00$ & $+0.02$ \\
\midrule
\multirow{3}{*}{\shortstack[l]{(iii) Skill $S$,\\headline}}
 & MERA & -- & -- & -- & -- & -- & -- & $-0.06$ & -- & -- \\
 & Multi-layer & -- & -- & -- & -- & -- & -- & $-0.02$ & -- & -- \\
 & Probe-LoRA & -- & -- & -- & -- & -- & -- & $+0.24$ & -- & -- \\
\bottomrule
\end{tabular}}
\caption{\textbf{Linear probe error and steering skill for tropical cyclone maximum sustained wind across Aurora backbone blocks.}
  Row (i) shows the held-out probe root-mean-square error (RMSE, in m\,s$^{-1}$) for the maximum 10\,m wind speed, averaged across all six ocean basins.
  In rows (ii) we report the intervention skill ($S = 1 - \mathrm{MAE}_{\text{steered}}/\mathrm{MAE}_{\text{unsteered}}$) for vanilla additive steering evaluated on the test split using a tuned steering strength ($\lambda^\ast$). Skill is calculated at $T+24$\,h against IBTrACS observations, with negative values indicating an increase in forecast error. The nine blocks of a basin row are scored on the same storm-steps (EP 58, NA 50, NI 64, SI 60, SP 61, WP 36). Results are presented per basin alongside cross-basin aggregates.
  Rows (iii) show the median skill for MERA, multi-layer steering, and Probe-LoRA evaluated exclusively at the primary intervention block (dec$.0.0$).}
\label{tab:wind-backbone blocks}
\end{table}

These results indicate that Probe-LoRA holds the advantage for the given intervention task. We argue that the discrepancy in method skill is related to the target of the bias correction as well as Aurora's network architecture. TC maximum sustained wind is a highly localized, rapidly moving extremum. Aurora's internal latent tokens correspond to fixed geographical coordinates over the entire rollout window. Because the probe identifies a stationary and thereby coordinate-fixed subset of tokens per basin, the translating cyclonic vortex moves away from the steered activations over time. While we address the moving target by using a moving activation wind, i.e. for a given basin we shift the subset region following the storm center, this spatial decoupling remains strong: across a 5-day forecast, the storm displaces by $7^\circ$--$12^\circ$ relative to the $3^\circ$ intervention mask. We confirmed this mismatch via a prediction-probe alignment assessment. In neuron ablation tests at dec$.0.0$, zeroing the top output-gradient neurons immediately changes the maximum sustained wind by $5$--$15\,\mathrm{m\,s^{-1}}$, whereas zeroing the corresponding top probe-weight neurons yields output changes matching random baselines (Table~\ref{tab:wind-disconnect-backbone blocks}). Consequently, static activation steering targets activations that do not provide causal downstream influence over the moving cyclone, while Probe-LoRA only uses the probe activations as initialization and further adapts the activation changes during training. Through that training Probe-LoRa can further learn to apply the necessary activation correction. To assess this conclusion and further analyze informativeness of the probe we also compared Probe-LoRA with a randomly-initialized LoRA (closer to state-of-the-art deployment~\citep{hu2022lora}). While both methods achieve similar skill (results agee within CI), the Probe-LoRA converges faster, especially in basins with better probe results. This difference in convergence indicates that for more informative probes, the probe weights facilitate more effective activation intervention with LoRA.

\begin{figure}[t]
    \centering
    \includegraphics[width=0.75\linewidth]{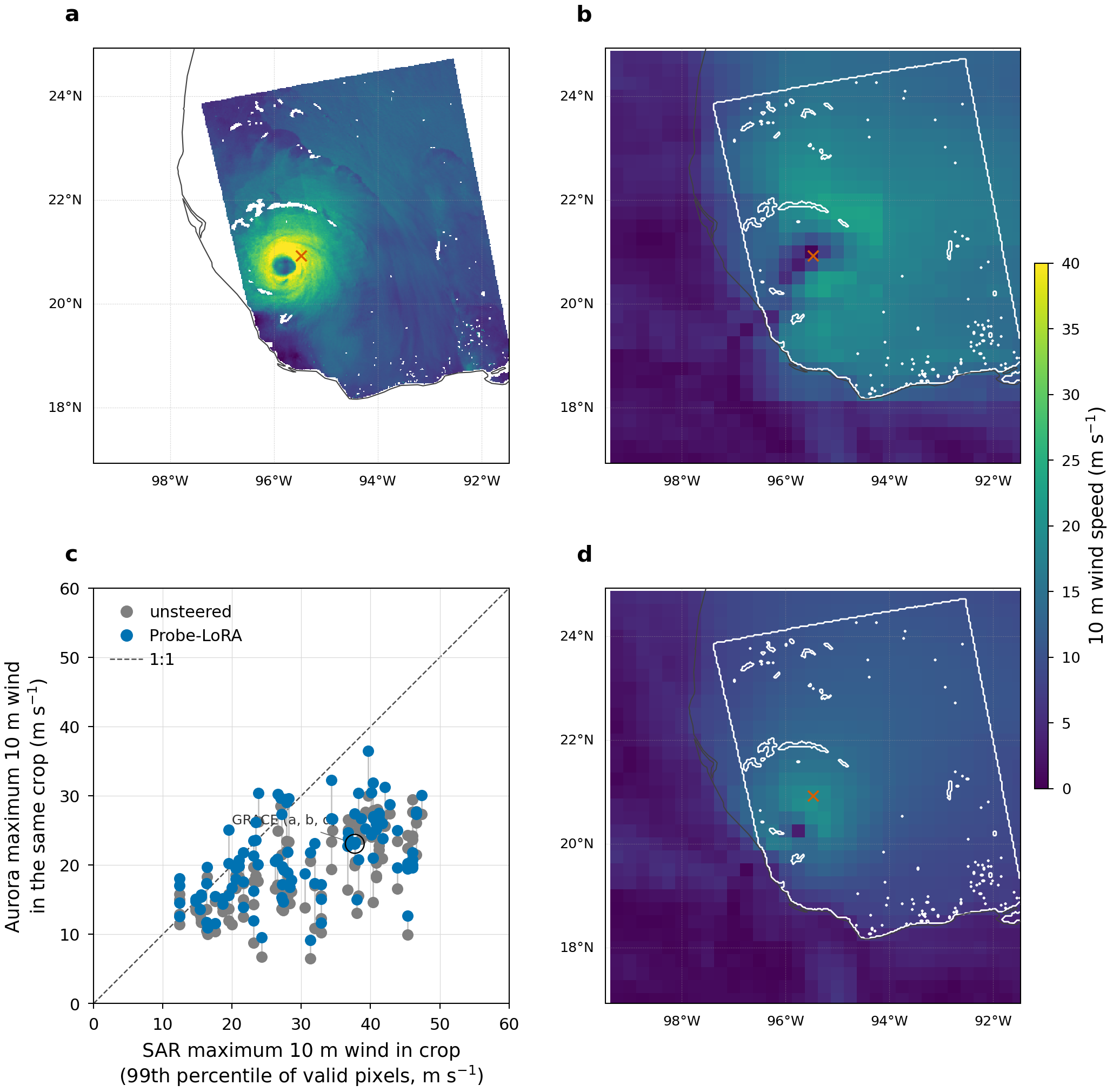}
    \caption{\textbf{Validation of Probe-LoRA bias correction against SAR observations.}
  (\textbf{a}) Cyclobs RADARSAT-2 SAR 10\,m wind speed (L2 OWI) for Hurricane Florence at 2018-09-13 10:59\,UTC. The cross marks the observed IBTrACS storm center.
  (\textbf{b}) Probe-LoRA-steered and (\textbf{d}) unsteered Aurora 10\,m wind speed forecasts at the nearest temporal rollout step (step 3, $T+24$\,h, valid 2018-09-13 12:00\,UTC), shown on a matching $8^\circ\times8^\circ$ spatial crop and colour scale. The white outline denotes the SAR swath footprint. Crop maxima: SAR $39.6\,\mathrm{m\,s^{-1}}$ (99th percentile of valid pixels), Probe-LoRA $36.5\,\mathrm{m\,s^{-1}}$, unsteered $30.0\,\mathrm{m\,s^{-1}}$.
  (\textbf{c}) Maximum regional wind speed across $n=109$ SAR-matched Aurora fields. SAR observations (99th percentile of valid pixels) are plotted against unsteered (grey) and Probe-LoRA-steered (blue) forecasts (dashed line indicates $y = x$). Vertical lines connect paired estimates for each field and the open circle marks Florence (\textbf{a}, \textbf{b}, \textbf{d}), demonstrating that the targeted adapter reduces both mean absolute error and intensity bias (from 12.1/$-11.8\,\mathrm{m\,s^{-1}}$ to 10.0/$-9.2\,\mathrm{m\,s^{-1}}$).}
    \label{fig:sar_validation}
\end{figure}

\subsubsection{Bias correction: classical post-processing and satellite data}

Since the aim of case study B is to assess the use of mechanistic interventions for forecast bias correction, we compare the skill of the intervention methods to the state-of-the-art statistical post-processing. While scalar post-processing techniques (e.g., MOS or Quantile Mapping) can effectively reduce scalar mean absolute wind errors, they fundamentally treat the corrected prediction as a standalone decoupled value. We compare four statistical post-processing techniques, including single variable constant bias offset, Model Output Statistics (MOS), Empirical Quantile Mapping (EQM)~\citep{gudmundsson2012downscaling,cannon2015bias}, and specific continuous parametric Weibull Quantile Mapping (WQM)~\citep{tye2014weibull}, to the Probe-LoRA correction results (all experimental details are provided in Appendix~\ref{app:postprocessing_baselines}). The results presented in Table~\ref{tab:postproc-vs-lora}, show that across most basins, statistical post-processing and Probe-LoRA achieve similar bias correction skill within 95\% intervals, with the exception of the NA and WP where statistical post-processing outperforms LoRA. However, since classical methods adjust the scalar wind magnitude, they break the underlying multivariate physical state, for instance by leaving the minimum sea level pressure (MSLP) entirely unchanged. Probe-LoRA adjusts the high-dimensional latent representation in the backbone, thereby changing the forecast consistently across all predicted variables. Thus, the mechanistic intervention preserves physical consistency. For example, in 71--86\% of storm-steps where Probe-LoRA successfully increases the maximum sustained wind, we find a simultaneous deepening of the central pressure. To quantify whether structural consistency holds, we measured the distance of the corrected wind-pressure pairs from the empirically defined Atkinson-Holliday relation curve~\citep{atkinson1977tropical}. The pairs produced by Probe-LoRA sit about half as far from the physical balance line as those from the scalar wind-only correction ($4.0-8.9$ against $10.6-19.0$ ms$^{-1}$), a paired distance gap of $5.7$ compared to $10.2$ ms$^{-1}$ across basins whose 95\% intervals all exclude zero (where we get positive skill across most test samples). Thus, Probe-LoRA trades part of the scalar wind improvement that a linear post-processor achieves in NA and WP for a correction that keeps the storm's wind and pressure coupled.

\subsection{Comparison to satellite data} For Probe-LoRA to provide a bias correction which can be used to correct operational forecasts, the predicted field of the intervened Aurora forecast needs to be physically consistent. To assess the field change under a Probe-LoRA intervention, we compare the intervened predictions against high-resolution observational wind fields by calculating the anomalie correlation coefficient (ACC). We evaluate $127$ SAR observations, which provide high-resolution ($\sim$2\,km) satellite-derived surface wind fields (see Section~\ref{sec:exp-data}). While Probe-LoRA successfully pushed the peak intensity toward the SAR observations (reducing overall MAE from $12.0$ to $10.2\,\mathrm{m\,s^{-1}}$), the spatial field exhibited localized high-frequency artifacts. Probe-LoRA's corrected $u/v$ wind is anti-correlated with the actual SAR field residuals ($-0.01/-0.02$), driving the overall spatial pattern correlation with the SAR field down from 0.77 (original prediction) to 0.58 (Probe-LoRA). This indicates that while parameterized Probe-LoRA corrects the scalar maximum sustained wind and preserves macro-scale physical balances like MSLP, applying Probe-LoRA compromises fine-scale spatial field integrity.

\section{Discussion and Conclusions}\label{sec:discussion}
This work presents a first systematic assessment of linear probing and four mechanistic representation interventions for DLWP models, focusing on the Aurora foundation model. We study regularized linear regression as linear probes alongside four mechanistic intervention methods: single-block additive steering (vanilla), activation-contribution-gated steering (MERA), multi-layer (multiple blocks) additive steering, and a probe-initialized LoRA version (Probe-LoRA). Across two complementary case studies, our findings reveal that linear probing and mechanistic interventions are promising tools for both physical forecast validation and forecast bias correction, while demonstrating that their applicability and efficiency depend on the physical target and underlying neural network architecture.

In Case Study A, we evaluate probing and interventions as scientific tools for physical forecast validation by targeting Aurora's learned representations of ENSO, the dominant mode of interannual climate variability. Regularized linear probes decode the Ni\~no~3.4 index with high skill ($R^2 \geq 0.80$) across all nine backbone blocks, with spatial weights concentrated in the equatorial Pacific. The skill and weight maps indicate that all backbone blocks contain and ENSO concept. However, to assess whether the ENSO concepts changes the predictions equally across all backbone blocks, we apply vanilla steering. The steering sensitivity varies strongly across network depth. In addition, in comparison to the three other intervention methods only single-block vanilla additive steering at the final decoder block (dec$.2.0$) yields consistent, linear phase intensification and phase reversal across 100\% of events. In contrast, despite similar parameter optimization, multi-layer steering, MERA and Probe-LoRA do not achieve similar results, yielding small or inconsistent prediction changes.%
Crucially, since steering changes the internal activation pattern, the change affects all predicted variable fields that are connected to these activations. By analyzing the steering response, we can therefore confirm that Aurora learned atmospheric teleconnections across the globe. For example, we identify a weakened Pacific trade winds, the shift of the Walker circulation, and an equatorial moisture dipole ($r = +0.88$), alongside remote extratropical responses including a deepened Aleutian low. Compared to the change of random activation entries and naive surface input perturbations, which Aurora dampens into unphysical, anti-correlated relaxation patterns, latent steering offers a direct, training-free lever to test learned dynamics without requiring dedicated perturbation generators~\citep{hakim2024dynamical,zhou2025ai}. 
While post-hoc XAI methods, can provide valuable input-output attributions of individual samples, it is less trivial to validate the direct contribution of input areas identified in heatmaps to the network prediction~\citep{mamalakis2022investigating,bommer2024finding}.

In Case Study B, we examine whether mechanistic interventions can mitigate systematic intensity biases in tropical cyclone maximum sustained winds. In contrast to ENSO, sparse linear probes yield low predictive skill across all nine backbone blocks ($R^2 < 0.40$), indicating limited linear representation of the wind in the Aurora activation. This is further confirmed by the  limitation across all static additive techniques (vanilla, MERA, and multi-layer steering), failing to improve intensity bias ($S \le 0.03$). These findings aligning with recent findings that maximum sustained wind is a nonlinear concept~\citep{kasteleyndoes,mathai2026mechanistic}. In addition we can attribute the failed linear probe to Aurora's latent tokens which correspond to fixed geographical coordinates. Thus,  stationary activations cannot represent the localized, moving storm vortex over the whole rollout. %
Contrary to static steering, Probe-LoRA achieves consistent positive skill across all six ocean basins ($S = +0.24$ at 24\,h to $+0.16$ at 120\,h), and initializing the adapter from the linear probe accelerates training convergence relative to randomly initialized LoRA, particularly in basins with stronger probe fits.

Benchmarking Probe-LoRA against classical statistical post-processors, shows that in basins with many observations (NA and WP), linear MOS and empirical QM achieve higher MAE reductions. However, classical post-processors adjust maximum sustained wind in isolation, detaching the wind field from the underlying pressure state. Since Probe-LoRA intervenes in the latent activation space, the method provides an internal, multivariate adjustment.Thus, Probe-LoRA trades marginal skill improvements in select basins for a structurally coupled correction that preserves wind-pressure consistency.
Lastly, to benchmark the field-wide bias correction we validate steered forecasts against independent Sentinel-1 and SAR observations. Here, Probe-LoRA reduces the overall pattern correlation. Thus, while Probe-LoRA interventions offer a parameter-efficient alternative to whole-network fine-tuning or independent deep-learning field-correction models~\citep{Lockwood2024,lehmann_finetuning_2026}, achieving operational bias correction for the full predicted field will likely require combining latent adaptation with field-observation data. 

Overall this work, established that internal latent probing and interventions can improve our understanding of atmospheric machine learning model. Beyond evaluating existing DLWP models, these results also offer new tools to develop next-generation AI weather models. To support broader application and reproducible experiments across the Earth sciences, we release all methods in the open-source Mechanistic Interpretability and Steering Toolkit for Intelligent Climate (\textbf{MISTIC}). %


While our results demonstrate the scientific potential of linear probes and mechanistic interventions, several methodological and conceptual limitations remain. First, our probing framework relies on the linear representation hypothesis within backbone activations. The gap between ENSO index reconstruction ($R^2 \geq 0.80$) and maximum sustained wind probes ($R^2 < 0.40$, and even lower for Aurora v1.5, see Appendix~\ref{app:wind-v1p5}) shows that localized or extreme atmospheric concepts may be encoded in nonlinear or polysemantic activation patterns that linear probes only partially capture. Moreover, even when concepts are linearly accessible, standard regression-based linear probes have structural limitations, which recent work suggests addressing via for example difference-of-means probing~\citep{fel2026shaping}. Second, our evaluation was conducted only on Microsoft's Aurora architecture and across limited datasets and samples (552 ENSO days and 3,126 storm time steps). Although representation theory indicates that competitive foundation models of similar architecture converge toward shared representational geometries~\citep{huh2024platonic}, confirming whether these intervention dynamics generalize to mesh-based (GraphCast) or spherical-harmonic (AIFS) architectures remains unexplored.

Methodologically, future research should expand the MISTIC toolbox beyond standard linear regression probes toward both improved linear steering estimators (such as difference-of-means probing and covariance steering~\citep{fel2026shaping}) and nonlinear representation analysis, such as Sparse Autoencoders (SAEs)~\citep{King2025} and SAEs with Kolmogorov-Arnold Networks~\citep{cheon2026beyond}. Such nonlinear methods are necessary to map nonlinear concepts and disentangle polysemantic activation patterns associated with complex convective processes~\citep{mathai2026mechanistic}. Furthermore, while our results indicate only limited improvements when Probe-LoRA is trained on 2D observational loss functions (see Appendix~\ref{app:sar-finetune}, based on high-resolution SAR fields), scaling observational training data could enable field-wide forecast bias reduction at lower computational cost than full fine-tuning or retraining. Finally, applying mechanistic interventions to AI-based climate emulators raises an important conceptual question regarding causality and counterfactual validity. Because data-driven models learn statistical dependencies from historical data rather than integrating explicit governing equations, they are not inherently causal in the same way as dynamical numerical models. Therefore, steering an internal representation does not automatically guarantee a physically valid counterfactual, particularly under out-of-distribution climate regimes. However, drawing on work that formalizes mechanistic interpretability through causal abstraction~\citep{geiger2025causal}, targeted internal interventions provide a direct empirical test of whether a network's computation graph implements a faithful approximate causal mechanism. %
Checking whether latent steering reproduces established multivariate dynamics, similar to the ENSO teleconnection tests, therefore helps assess where a data-driven model captures physical couplings versus statistical correlations. Used as an additional diagnostic, internal probing and steering can complement observational auditing, support physical process understanding, and guide the development of next-generation AI weather and climate models in the Earth sciences.

\section*{Open Research Section}
The ERA5 reanalysis data used in this study are openly available from the ECMWF Copernicus Climate Change Service Climate Data Store (\url{https://cds.climate.copernicus.eu/}). Tropical cyclone best-track data are obtained from the NOAA IBTrACS archive (\url{https://www.ncei.noaa.gov/products/international-best-track-archive}). SAR cyclone wind fields are provided by the Cyclobs platform (\url{https://cyclobs.ifremer.fr/}). During the preparation of this manuscript, the authors used Google Gemini to assist with drafting, tightening, and language editing of manuscript sections. All AI-assisted text was critically reviewed, edited, and verified by the authors, who take full responsibility for the scientific accuracy and integrity of the final manuscript. Claude Code (Opus v5.3) was used to generate and improve code for the experiments in this work. All code was critically reviewed and the authors take full responsibility. The complete Python code for extracting linear probes, generating representation steering vectors, configuring the evaluation pipeline, and executing the models is hosted publicly within the MISTIC toolkit repository available at \url{https://github.com/philine-bommer/mistic}.

\section*{Conflict of Interest disclosure}
The authors declare there are no conflicts of interest for this manuscript.

\acknowledgments
P.L.B receives funding from ARIA and DSIT and Pillar VC under the Encode: AI for Science Fellowship. This work was funded by the German Ministry for Education and Research through project Explaining 4.0 (ref. 01IS200551) and REFRAME (ref. 01IS24073B). M.K. acknowledges funding from EXPECT (Horizon Europe research and innovation program under grant agreement No 101137656). This research was supported by the ETH AI Center through ETH AI Center postdoctoral fellowships to F.L and A.H. This research was supported by the ETH AI
Center through an ETH AI Center postdoctoral fellowship
to Anna Hedström. NOAA/CIRES/DOE 20th Century Reanalysis (V3) data was provided by the NOAA PSL, Boulder, Colorado, USA, from their website at \url{https://psl.noaa.gov}. Support for the Twentieth Century Reanalysis Project version 3 dataset is provided by the U.S. Department of Energy, Office of Science Biological and Environmental Research (BER), the National Oceanic and Atmospheric Administration Climate Program Office, and the NOAA Earth System Research Laboratory Physical Sciences Laboratory. 

\newpage
\appendix
\section{Extended Data and Method Descriptions}\label{app:methods-extended}
\subsection{Additional Data Processing}\label{app:data}
\paragraph*{Case A} The ENSO phase of every calendar day between 1981 and 2024 is taken from the NOAA CPC Oceanic Ni\~no Index (ONI; three-month running mean of the ERSSTv5 Ni\~no~3.4 SST anomaly). We assign each day to El Ni\~no, La Ni\~na or neutral according to whether the ONI of its three-month season is $\geq +0.5$\,K, $\leq -0.5$\,K or in between. An \emph{event} in this study is a single forecast initialisation date, i.e.\ one 20-step Aurora~v1.5 rollout started from the two 6-hourly ERA5 states of that day. We draw 184 such dates without replacement from the El Ni\~no days, 184 from the La Ni\~na days and 184 from the neutral days (seed 42, all calendar months) Thus, an El Ni\~no event can be initialised in boreal autumn, winter or spring of a developing or decaying episode. Since ENSO varies on seasonal time scales, these dates cluster into \emph{episodes}, where a new episode starts whenever the phase changes or more than 180 days separate consecutive sampled dates. The 184 El Ni\~no events belong to 14 episodes (the 1982/83, 1986--88, 1991/92, 1993, 1994/95, 1997/98, 2002/03, 2004, 2006/07, 2009/10, 2014--16, 2018/19, 2019/20 and 2023/24 events), the 184 La Ni\~na events to 16 episodes and the 184 neutral events to 30 episodes counted by July-to-June ENSO seasons. The train/validation/test split is made accross episodes. Within each phase, whole episodes are assigned to the three partitions until we reach a 60/20/20 partition (331/109/112 events; 7/3/4 El Ni\~no, 8/4/4 La Ni\~na and 12/9/9 neutral episodes). Accordingly, each episode contributes dates to one partition and, for instance, every date of the 1997/98 and 2015/16 El Ni\~no events sits in one block. A held-out El Ni\~no date is therefore at least 40 days and a held-out La Ni\~na date at least 30 days away from the nearest training date. The ONI classification serves only to balance the sample and to define the direction of a phase-consistent intervention; the regression target is the Ni\~no~3.4 skin temperature of the model's own forecast.

\subsection{Linear Probes on Frozen Aurora Activations}\label{appe:linear-probes}
Let $H^{(\ell)} \in \mathbb{R}^{N_\ell \times d_\ell}$ denote the hidden activation tensor at backbone block $\ell$, with $N_\ell$ spatial tokens and $d_\ell$ channels.  The nine studied blocks range from $(N; d) = (259{,}200; 512)$ at the outermost blocks (enc$.0.*$, dec$.2.*$) to $(16{,}200; 2048)$ at the bottleneck (enc$.2.*$, dec$.0.*$, see Table~\ref{tab:backbone-dims}); every block keeps a latitude--longitude token layout at $1^\circ$, $2^\circ$ or $4^\circ$ (Table~\ref{tab:token-layout}). 
The hidden activation vector $\mathbf{h}_{i,p}^{(\ell)} \in \mathbb{R}^{d}$  at spatial token $p$ of backbone block $\ell$ stacked over $N$ spatial tokens yields $\mathrm{vec}(H^{(\ell)}) \in \mathbb{R}^{Nd}$, concatenating over $n_{\text{train}}$ events gives the design matrix $X \in \mathbb{R}^{n_{\text{train}} \times Nd}$. We use two algorithms in our linear probe:

\begin{itemize}\itemsep-2pt
\item \emph{KernelRidge probe (Case A --- ENSO):} For each backbone tag we solve $\min_{\mathbf{w}}\ \|\mathbf{y} - X\mathbf{w}\|_2^2 + \alpha \|\mathbf{w}\|_2^2$ with $\alpha = 1$, where $\mathbf{y}$ is the Ni\~no~3.4 box-mean skin temperature from Aurora's own 5-day rollout. The 552 phase-split ONI event dates are split $60/20/20$ in episode-blocked fashion (331 / 109 / 112 events; contiguous ONI episodes never straddle a split), and $\mathbf{w}$ is unit-normalized for steering.
\item \emph{Sparse linear probe (Case B --- TC wind):} We solve
  $\min_{\mathbf{w}, b}\ \tfrac{1}{n_{\text{train}}} \|\mathbf{y} - X\mathbf{w} - b\|_2^2 + \alpha \big[ (1-\rho) \|\mathbf{w}\|_2^2 + \rho \|\mathbf{w}\|_1 \big]$ (ElasticNet) via FISTA over a per-basin $(\alpha, \rho)$ grid. The winning $(\alpha, \rho)$ is selected via held-out validation $R^2$.
\end{itemize}
We apply the linear probes to nine backbone backbone blocks, distributed across encoder and decoder. The resolution and dimensions details are provided in Table~\ref{tab:backbone-dims}.

\begin{table}[h]
\centering
\small
\begin{tabular}{lrrrr}
\toprule
Backbone tag & Swin stage & $N$ (spatial tokens) & $d$ (channels) & Flat dim $N \cdot d$ \\
\midrule
enc$.0.0$ & 0 (highest res.)  & $259{,}200$ & $512$  & $132710400$ \\
enc$.0.5$ & 0                 & $259{,}200$ & $512$  & $132710400$ \\
enc$.1.0$ & 1                 & $64{,}800$  & $1024$ & $66355200$  \\
enc$.1.9$ & 1                 & $64{,}800$  & $1024$ & $66355200$  \\
enc$.2.0$ & 2 (bottleneck)    & $16{,}200$  & $2048$ & $33177600$  \\
enc$.2.7$ & 2                 & $16{,}200$  & $2048$ & $33177600$  \\
dec$.0.0$ & 2                 & $16{,}200$  & $2048$ & $33177600$  \\
dec$.1.0$ & 1                 & $64{,}800$  & $1024$ & $66355200$  \\
dec$.2.0$ & 0                 & $259{,}200$ & $512$  & $132710400$ \\
\bottomrule
\end{tabular}
\caption{Hidden-state dimensionality of the nine Aurora backbone blocks we probe and steer.}
\label{tab:backbone-dims}
\end{table}

\begin{table}[h]
\centering
\begin{tabular}{llccc}
\toprule
Stage & Blocks & Token grid (levels $\times$ lat $\times$ lon) & Cell & Channels \\
\midrule
outer  & enc$.0.0$, enc$.0.5$, dec$.2.0$ & $4 \times 180 \times 360$ & $1^\circ$ & 512 \\
middle & enc$.1.0$, enc$.1.9$, dec$.1.0$ & $4 \times 90 \times 180$  & $2^\circ$ & 1\,024 \\
inner  & enc$.2.0$, enc$.2.7$, dec$.0.0$ & $4 \times 45 \times 90$   & $4^\circ$ & 2\,048 \\
\bottomrule
\end{tabular}
\caption{\textbf{Latitude--longitude layout of the backbone tokens.} Every block of Aurora's Swin-3D U-Net keeps four latent levels (the surface level and three learned atmospheric levels) on a regular latitude--longitude grid of tokens; the two patch-merging steps of the encoder halve the grid per stage and the decoder reverses them, so each token of a $1^\circ$, $2^\circ$ or $4^\circ$ cell has 512, 1\,024 or 2\,048 channels. A probe weight therefore always belongs to a geographic cell, a level and a channel; Figure~\ref{fig:enso-probe-weights-layers} draws the per-cell weight norm on these grids.}
\label{tab:token-layout}
\end{table}

\subsection{ENSO case: dense ridge probe}\label{app:dense-ridge}
Due to the variation of targets and experimental scope, the two case studies fit different probes. The ENSO probe is a dual (kernel) ridge regression over the 331 training events, solved in closed form from the event-by-event Gram matrix. At $132.7$\,M features per block reduces compute crucially (hours to minutes on H100 GPU). In addition, while the TC maximum sustained wind is a localised extremum resulting in 380 non-zero weights at dec$.0.0$ for the North Atlantic, the Ni\~no~3.4 index is a basin-scale pattern spread over many tokens, for which a comparison sparse fit at dec$.2.0$ results in $1.16$\,M non-zero weights. Thus, the dense ridge is crucial for the higher computational load of the ENSO. We also find that the dense probe weights give the smooth token-grid maps interpreted in Fig.~\ref{fig:probe-weights}. Nonetheless, our sparse-to-dense dec 2.0. comparison indicates that both probes only vary with respect to the norm ($9.8\times10^{-3}$ against $1.4\times10^{-3}$). Correspondingly, steering results would shift only with respect to the required steering strength. 

While results are comparable across both the sparse and dense probe, two limitations are evident in the ENSO results. The sparse linear probe achieve better index reconstruction on the held-out events ($r = 0.986$ against $0.91$; RMSE $0.18$ against $0.47$\,K), and the MERA steering method is defined on sparse probe leading to losses in performance (see Appendix~\ref{app:inter-comparison}). We therefore report the four interventions using the sparse probe results at dec$.2.0$, as a sensitivity analysis.

\subsection{Multi-layer additive steering: configuration per case study}\label{app:multi-layer}
Multi-layer steering (Section~\ref{sec:data-model}) requires three hyperparameter adaptations, the set of blocks, the direction added at each block and the split of the steering strength $\lambda$, and the two case studies fix them differently. For the TC maximum sustained wind (\textbf{Case~B}) the $N_{\text{backbone blocks}} = 4$ blocks are the consecutive blocks dec$.0.0$ to dec$.0.3$ of the first decoder stage, which share one token grid ($4^\circ$, $2\,048$ channels). The direction is the unit-normed track-following probe of dec$.0.0$, $\mathbf{w}_\mathrm{p}/\|\mathbf{w}_\mathrm{p}\|$, added at every block, and the steering strength is split uniformly, $\lambda_i = \lambda/4$, with $\lambda$ set to each basin's vanilla $\lambda^\ast$ from the tune split (Table~\ref{tab:wind-methods}), keeping the summed steering strength consistent with $\lambda$. We choose this configuration to assess whether spreading the same steering strength over neighboring blocks of one representation yields improved bias correction compared to vanilla steering. For ENSO (\textbf{Case~A}) the $N_{\text{backbone blocks}} = 3$ blocks are one block per decoder stage, dec$.0.0$ ($4^\circ$, $2\,048$ channels), dec$.1.0$ ($2^\circ$, $1\,024$) and dec$.2.0$ ($1^\circ$, $512$), so that the perturbation enters the decoder at different spatial resolutions. Each block $\ell$ is steered along the corresponding probe direction $\mathbf{w}^\ell_\mathrm{p}/\|\mathbf{w}^\ell_\mathrm{p}\|$, and the steering strength is split in proportion to the inverse single-block sensitivity, $\lambda_\ell = \lambda_{\text{total}}\, (1/s_\ell) / \sum_{\ell'} (1/s_{\ell'})$, where $s_\ell$ is the rollout-mean $\Delta\mathrm{ONI}$ per unit $\lambda$ of vanilla steering at block $\ell$ from the Tier-1 backbone blocks sweep. the resulting weights are $0.44 : 0.32 : 0.24$, so that every block is asked for the same $\Delta\mathrm{ONI}$ increment. The total steering strength $|\lambda_{\text{total}}| = 300$ is the vanilla $|\lambda|$ of the single-block rows, applied against the phase (El Ni\~no events at $-300$, La Ni\~na events at $+300$, neutral events at both signs), on the same 30 held-out events per phase and the same 20-step rollouts as the other interventions. An earlier uniform split ($\lambda_\ell = \lambda_{\text{total}}/3$, $\lambda_{\text{total}}$ tuned on the training events to $\pm100$ along the phase) is retained as a control for the calibration.

\subsection{Evaluation Metrics} \label{app:eval-baseline}

\paragraph*{Paired-bootstrap skill score.} For Case A, storms are resampled with replacement $2{,}000$ times per basin to compute mean and $\pm 95\%$ CI of $\skill = 1 - \mathrm{MAE}_{\text{steered}} / \mathrm{MAE}_{\text{unsteered}}$ against IBTrACS observations. One-sided p-values are Bonferroni-corrected across basins.

\paragraph*{Per-event $\dskt$.} For Case B, $\dskt$ is the difference in Ni\~no~3.4 box-mean skin temperature between steered and unsteered rollouts averaged over $K = 20$ steps.

\paragraph*{Field-artifact ratio.} For field $f$ at $T+24$\,h (TC wind, $15^\circ$ storm box) or $T+120$\,h (ENSO, global), we compute mean gradient magnitude ratios $\overline{|\nabla_p f|}_{\text{steered}} / \overline{|\nabla_p f|}_{\text{unsteered}}$. Values $> 1$ indicate gradient sharpening, diagnostic of transformer patch-seam artifacts.

\subsection{Classical post-processing techniques}
\label{app:postproc-methods}

All four baselines in Table~\ref{tab:postproc-vs-lora} correct the scalar track-following peak 10\,m wind $x$ of the unsteered forecast, leaving the predicted wind field unchanged. Each map is fitted to the $N$ pairs $\{(x_i, y_i)\}_{i=1}^{N}$ of forecast and IBTrACS maximum sustained wind $y$ of the grouped training split, separately per basin and lead time (6--120\,h), and applied to the held-out test dates.

\emph{Constant bias offset} subtracts the mean training error,
\begin{equation}
\hat{y} = x + \tfrac{1}{N}\textstyle\sum_{i}\left(y_i - x_i\right),
\end{equation}
correcting the marginal bias but neither the amplitude nor the ordering of the forecasts.

\emph{Linear model output statistics (MOS)} regresses the observation on the forecast,
\begin{equation}
\hat{y} = a + b\,x, \qquad (a, b) = \arg\min_{a,b}\textstyle\sum_{i}\left(y_i - a - b\,x_i\right)^2,
\end{equation}
so that a slope $b > 1$ stretches the under-dispersed forecast peaks and the correction grows with the forecast intensity.

\emph{Empirical quantile mapping (EQM)}~\citep{gudmundsson2012downscaling,cannon2015bias} replaces the forecast by the observed value of the same training quantile,
\begin{equation}
\hat{y} = F_{y}^{-1}\!\left(F_{x}(x)\right),
\end{equation}
with $F_x$, $F_y$ the empirical distribution functions of training forecasts and observations on 101 equidistant probabilities (linear interpolation in between, constant-offset extrapolation beyond the training range); the map is monotone and therefore corrects the marginal distribution while preserving the rank of every storm.

\emph{Weibull quantile mapping (WQM)}~\citep{tye2014weibull} models both marginals by a two-parameter Weibull distribution $F(v) = 1 - \exp[-(v/\lambda)^{k}]$ (scale $\lambda$, shape $k$, maximum likelihood on the positive training values), which turns the quantile map into the closed form
\begin{equation}
\hat{y} = \lambda_{y}\left(x/\lambda_{x}\right)^{k_{x}/k_{y}},
\end{equation}
a parametric, smoothly extrapolating EQM that keeps the Weibull form of tropical-cyclone wind distributions.

\section{Additional results: Linear Probing}\label{app:detailed-probes}
Table~\ref{tab:probing-detailed} and \ref{tab:probing-r2} present the full breakdown of probe $\mathrm{RMSE}$ and $R^2$ across all nine evaluated backbone backbone blocks.

\begin{table}[t]
\centering
\small
\setlength{\tabcolsep}{4pt}
\resizebox{\textwidth}{!}{
\begin{tabular}{llccccccccc}
\toprule
\multicolumn{11}{c}{\textit{Linear-probe held-out error per block}} \\
\midrule
  & Basin / Phase & e$.0.0$ & e$.0.5$ & e$.1.0$ & e$.1.9$ &
    e$.2.0$ & e$.2.7$ & d$.0.0$ & d$.1.0$ & d$.2.0$ \\
\midrule
\multirow{4}{*}{\rotatebox{90}{\parbox{1.7cm}{\centering ENSO RMSE\\(K)}}}
  & el ni\~no ($n\!=\!38$)  & 0.35 & 0.35 & 0.35 & 0.37 & 0.36 & 0.37 & 0.37 & 0.36 & 0.38 \\
  & la ni\~na ($n\!=\!37$)  & 0.55 & 0.57 & 0.56 & 0.64 & 0.63 & 0.62 & 0.63 & 0.62 & 0.65 \\
  & neutral ($n\!=\!37$)    & 0.29 & 0.29 & 0.30 & 0.33 & 0.33 & 0.30 & 0.30 & 0.34 & 0.32 \\
\cmidrule(lr){2-11}
  & \textit{pooled ($n\!=\!112$)} & 0.41 & 0.42 & 0.42 & 0.47 & 0.46 & 0.45 & 0.45 & 0.46 & 0.47$^\ast$ \\
\midrule
\multirow{8}{*}{\rotatebox{90}{\parbox{2.1cm}{\centering Wind RMSE\\(m\,s$^{-1}$)}}}
  & EP            & 4.30 & 4.05 & 4.12 & 4.01 & 4.24 & 4.22 & 4.17 & 4.09 & 4.37 \\
  & NA            & 4.10 & 4.40 & 4.23 & 4.45 & 4.55 & 4.30 & 4.37 & 4.59 & 4.35 \\
  & NI            & 5.82 & 5.98 & 6.03 & 5.85 & 6.00 & 5.99 & 5.88 & 5.91 & 5.77 \\
  & SI            & 4.91 & 4.74 & 4.93 & 4.80 & 4.78 & 4.63 & 4.72 & 4.77 & 4.89 \\
  & SP            & 4.65 & 4.53 & 4.49 & 4.72 & 4.74 & 4.79 & 4.89 & 4.64 & 4.79 \\
  & WP            & 5.85 & 5.81 & 5.90 & 5.83 & 5.86 & 5.89 & 6.01 & 6.11 & 5.86 \\
\cmidrule(lr){2-11}
  & \textit{mean} & 4.94 & 4.92 & 4.95 & 4.94 & 5.03 & 4.97 & 5.01$^{\ast}$ & 5.02 & 5.01 \\
  & \textit{std}  & 0.75 & 0.79 & 0.84 & 0.75 & 0.72 & 0.78 & 0.77 & 0.80 & 0.66 \\
\bottomrule
\end{tabular}}
\caption{\textbf{Aurora linear-probe held-out error per block.}
\emph{(i)} For ENSO, RMSE across all three enso phases and mean RMSE (pooled). \emph{(ii)} For wind, the RMSE is calculated for each basin alongside the mean and standard deviation (std).}
\label{tab:probing-detailed}
\end{table}

\begin{table}[h]
\centering
\small
\setlength{\tabcolsep}{4pt}
\resizebox{\textwidth}{!}{
\begin{tabular}{llccccccccc}
\toprule
\multicolumn{11}{c}{\textit{Linear-probe held-out squared correlation $r^2$ per block}} \\
\midrule
  & Basin / Phase & e$.0.0$ & e$.0.5$ & e$.1.0$ & e$.1.9$ &
    e$.2.0$ & e$.2.7$ & d$.0.0$ & d$.1.0$ & d$.2.0$ \\
\midrule
\multirow{4}{*}{\rotatebox{90}{\parbox{1.7cm}{\centering ENSO $r^2$}}}
  & el ni\~no ($n\!=\!38$)  & 0.49 & 0.48 & 0.46 & 0.47 & 0.46 & 0.43 & 0.41 & 0.48 & 0.38 \\
  & la ni\~na ($n\!=\!37$)  & 0.61 & 0.59 & 0.59 & 0.56 & 0.53 & 0.54 & 0.54 & 0.58 & 0.53 \\
  & neutral ($n\!=\!37$)  & 0.85 & 0.85 & 0.84 & 0.82 & 0.83 & 0.85 & 0.85 & 0.78 & 0.80 \\
\cmidrule(lr){2-11}
  & \textit{pooled ($n\!=\!112$)} & 0.86 & 0.86 & 0.86 & 0.85 & 0.85 & 0.86 & 0.86 & 0.85 & 0.83 \\
\midrule
\multirow{8}{*}{\rotatebox{90}{\parbox{2.1cm}{\centering Wind $r^2$}}}
  & EP            & 0.22 & 0.32 & 0.30 & 0.34 & 0.26 & 0.27 & 0.29 & 0.31 & 0.26 \\
  & NA            & 0.37 & 0.31 & 0.37 & 0.28 & 0.26 & 0.33 & 0.31 & 0.36 & 0.30 \\
  & NI            & 0.09 & 0.05 & 0.02 & 0.06 & 0.03 & 0.04 & 0.06 & 0.05 & 0.10 \\
  & SI            & 0.15 & 0.22 & 0.16 & 0.16 & 0.18 & 0.23 & 0.20 & 0.18 & 0.15 \\
  & SP            & 0.17 & 0.19 & 0.20 & 0.14 & 0.13 & 0.11 & 0.10 & 0.16 & 0.12 \\
  & WP            & 0.18 & 0.18 & 0.16 & 0.20 & 0.19 & 0.20 & 0.20 & 0.15 & 0.17 \\
\cmidrule(lr){2-11}
  & \textit{mean} & 0.20 & 0.21 & 0.20 & 0.20 & 0.17 & 0.20 & 0.19 & 0.20 & 0.18 \\
  & \textit{std}  & 0.09 & 0.09 & 0.11 & 0.09 & 0.08 & 0.10 & 0.09 & 0.11 & 0.07 \\
\bottomrule
\end{tabular}}
\caption{\textbf{Aurora linear-probe held-out squared correlation per block.} Squared Pearson correlation $r^2$ between probe prediction and target on the held-out test sets of Table~\ref{tab:probing-detailed} (same probes, splits and fitting hosts): (i) ENSO ridge probes of the Ni\~no~3.4 skin temperature on the test events, per ONI phase and pooled (ii) wind track-target probes of the storm peak 10\,m wind on the storm-grouped test storm-steps (EP 286, NA 324, NI 221, SI 318, SP 285, WP 215).}
\label{tab:probing-r2}
\end{table}

\subsection{Spatial structure of the linear probes}\label{app:probe-weights}
\begin{figure}[h!]
\centering
\includegraphics[width=0.8\textwidth]{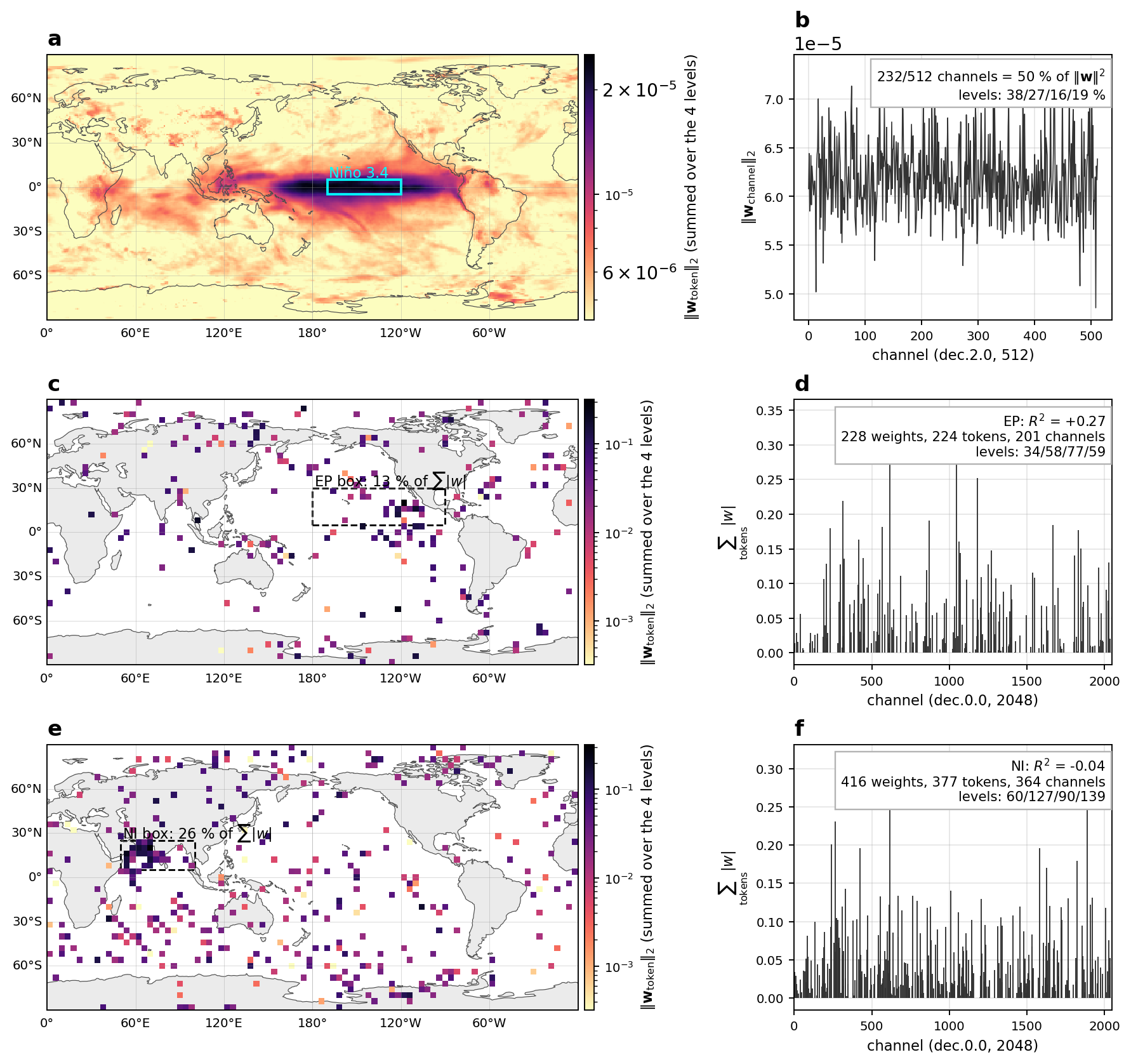}
\caption{\textbf{Weight matrix determined by the linear probes.} Probe weights on the backbone token grid (token level $\times$ latitude $\times$ longitude) at the headline block of each case study. Aurora's encoder compresses the vertical dimension into four token levels: the surface level and three learned latent atmospheric levels that aggregate the 13 pressure levels. Maps show the $\ell_2$ norm of the weights per token, summed over the four levels (log colour scale). (\textbf{a}) Case~A (ENSO, dec$.2.0$, dual ridge, dense weights) The cyan box: Ni\~no~3.4. (\textbf{b}) $\ell_2$ norm per channel (512), 232 channels carry half of the squared norm, and the surface level and the three atmospheric levels hold 38/27/16/19\,\% of the weight. (\textbf{c, e}) Case~B (TC maximum sustained wind, dec$.0.0$, sparse elastic net) for the best (EP, $R^2 = 0.27$) and the worst (NI, $R^2 = -0.04$) basin probe on the $4^\circ$ token grid. The empty cells carry no weight, the dashed box is the basin and the label gives the share of $\sum|w|$ in the area. (\textbf{d, f}) $\sum|w|$ per channel (2048) with the number of non-zero weights, tokens and channels and their split over the four levels. Weights are in the standardised feature space of the fit.}
\label{fig:probe-weights}
\end{figure}

Figure~\ref{fig:probe-weights} shows the fitted probe weights on the backbone token grid. The dense ENSO ridge probe weights at dec$.2.0$ (Fig.~\ref{fig:probe-weights}a) are concentrated in the equatorial Pacific, along and east of the Ni\~no~3.4 box, with a secondary band along the South Pacific convergence zone and weaker responses over the Maritime Continent and the eastern Indian Ocean. Overall, the weights are spread almost uniformly over the 512 channels (Fig.~\ref{fig:probe-weights}b) and with a focus on the surface level (38\,\% of the squared norm), consistent with a surface target. 

The sparse TC-wind probes weights at dec$.0.0$ (Fig.~\ref{fig:probe-weights}c--f) are clustered over their own basin (13\,\% of $\sum|w|$ inside the East Pacific box for EP, 26\,\% inside the North Indian box for NI), but most of the weights are distributed as isolated tokens scattered over the globe and over all four token levels, with no preferred channel. The probe thus reads the tracked storm's intensity largely through non-local context rather than through the tokens that cover the storm, which is the mechanism we hold responsible for the failure of activation steering in Case~B (Section~\ref{sec:data-model}). Correspondingly, adding the probe direction perturbs many remote tokens of a moving system rather than the vortex itself. The better-fitting EP probe is the sparser of the two (228 versus 416 non-zero weights). Thus, sparsity does not correspond to low probe performance.

\begin{figure}[h!]
\centering
\includegraphics[width=\textwidth]{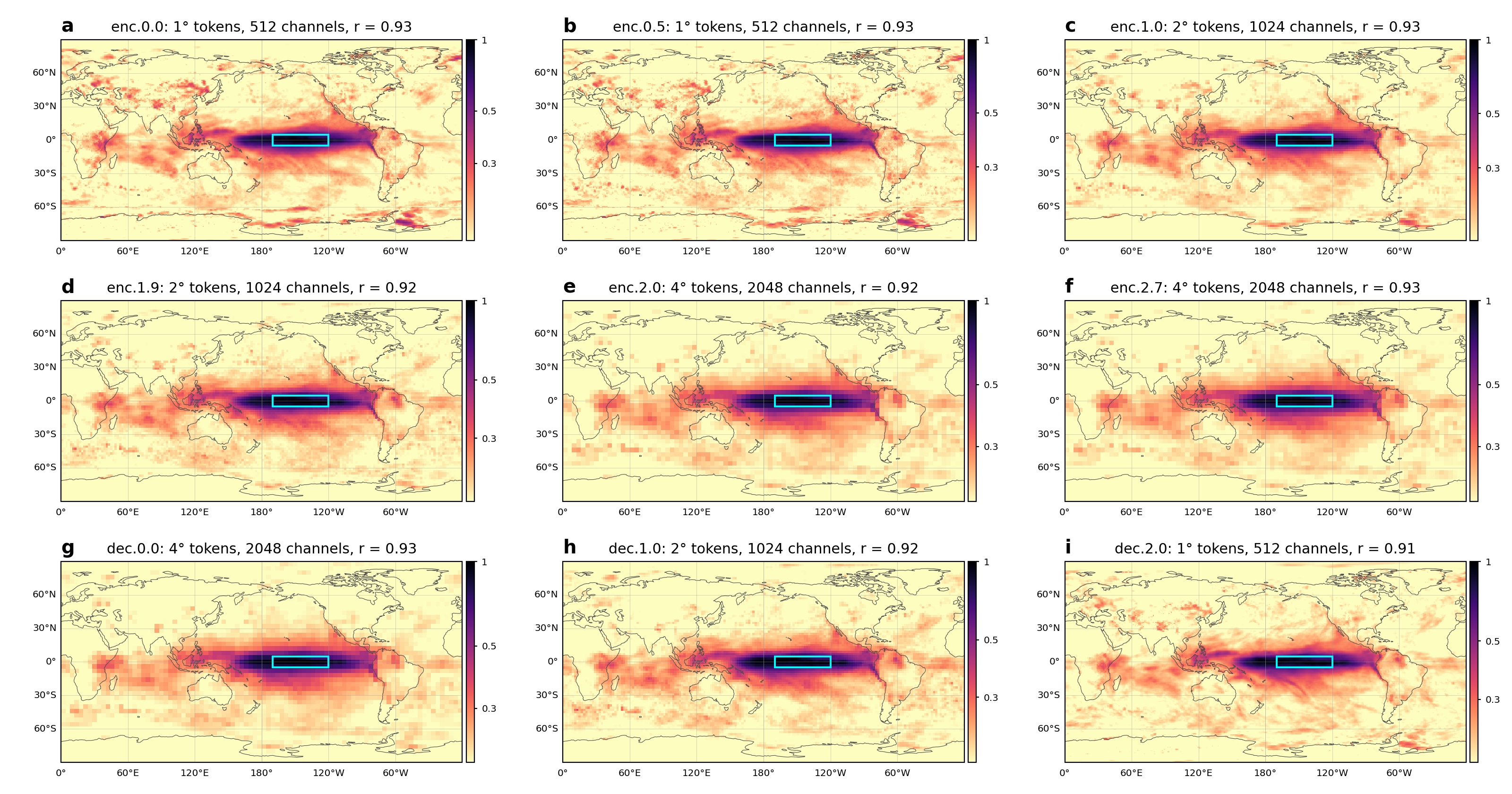}
\caption{\textbf{Probe weights across backbone blocks.} $\ell_2$ norm of the ridge-probe weights per token, summed over the four latent levels, on the native token grid of each block ($1^\circ$, $2^\circ$ or $4^\circ$ cells; panel titles give the cell size, the channel count and the held-out Pearson $r$ of the probe). Each map is normalised by the largest token norm (log colour scale from the median token to 1), because the absolute weight scale of a ridge fit differs between blocks with 16\,200 and 259\,200 tokens. Cyan box: Ni\~no~3.4 region ($5^\circ$S--$5^\circ$N, $170^\circ$W--$120^\circ$W). (\textbf{a} - \textbf{f}), encoder blocks in network order; (\textbf{g} - \textbf{i}), decoder blocks.}
\label{fig:enso-probe-weights-layers}
\end{figure}

The geographic alignment of the probe weights is not specific to dec$.2.0$. Every backbone block of Aurora keeps the token layout of the Swin-3D U-Net, four latent levels on a latitude,-longitude grid, only the resolution changes with the stage: the first encoder stage and the last decoder stage (enc$.0.x$, dec$.2.0$) use $4 \times 180 \times 360$ tokens of $1^\circ$ with 512 channels, the middle stage (enc$.1.x$, dec$.1.0$) $4 \times 90 \times 180$ tokens of $2^\circ$ with 1\,024 channels, and the innermost stage (enc$.2.x$, dec$.0.0$) $4 \times 45 \times 90$ tokens of $4^\circ$ with 2\,048 channels. Figure~\ref{fig:enso-probe-weights-layers} shows the ENSO ridge probe at all nine blocks on their native grids. Across all backbone blocks, the weight norm concentrates in the equatorial Pacific along and east of the Ni\~no~3.4 box, with the South Pacific convergence zone and the Maritime Continent as secondary sites. The Ni\~no~3.4 box, $0.8$--$1.0$\,\% of the token cells, carries $11$--$15$\,\% of the squared weight norm at every block, and the tropical Pacific ($20^\circ$S--$20^\circ$N, $120^\circ$E--$80^\circ$W, $10$--$11$\,\% of the cells) carries $41$--$45$\,\%. The surface token level holds $37$--$51$\,\% of the squared norm, most at the first encoder blocks. Thus, only the the granularity of the map changes with the backbone blocks: the $1^\circ$ blocks resolve the equatorial cold tongue and the convergence zone as narrow bands, the $4^\circ$ blocks show the same structure as a broad equatorial feature.

\subsection{Per-block probe statistics and fitting noise}\label{app:probe-stats}
Table~\ref{tab:probe-block-stats} summarises the TC-wind probes of Table~\ref{tab:probing-detailed} per block: the mean held-out $R^2$ and RMSE over the six basins with their standard error, the median and range, and the half-width of a 95\,\% bootstrap interval over basins. The blocks are statistically indistinguishable, i.e. every mean $R^2$ lies between $0.12$ and $0.16$ with a standard error of about $0.05$, and the per-basin ordering (EP and NA best, NI at or below zero) is the same at every block. The block choice for Case~B is therefore based on the intervention results and on the activation size, not on the probe fit, as stated in Section~\ref{sec:wind-caseB}.

\begin{table}[h]
\centering
\small
\resizebox{\textwidth}{!}{%
\begin{tabular}{llcccccc}
\toprule
Block & host & $n$ basins & mean $R^2$ $\pm$ s.e. & median $R^2$ & range & mean RMSE $\pm$ s.e. (m\,s$^{-1}$) & bootstrap 95\,\% half-width $R^2$ \\
\midrule
enc.0.0 & C & 6 & $+0.150 \pm 0.047$ & $+0.150$ & $[-0.01, +0.32]$ & $4.94 \pm 0.31$ & $0.088$ \\
enc.0.5 & ATB & 6 & $+0.157 \pm 0.052$ & $+0.178$ & $[-0.07, +0.31]$ & $4.92 \pm 0.32$ & $0.097$ \\
enc.1.0 & ATB & 6 & $+0.146 \pm 0.058$ & $+0.174$ & $[-0.09, +0.29]$ & $4.95 \pm 0.34$ & $0.090$ \\
enc.1.9 & ATB & 6 & $+0.148 \pm 0.047$ & $+0.142$ & $[-0.02, +0.33]$ & $4.94 \pm 0.31$ & $0.102$ \\
enc.2.0 & A & 6 & $+0.118 \pm 0.043$ & $+0.138$ & $[-0.07, +0.24]$ & $5.03 \pm 0.30$ & $0.110$ \\
enc.2.7 & A & 6 & $+0.141 \pm 0.050$ & $+0.162$ & $[-0.07, +0.25]$ & $4.97 \pm 0.32$ & $0.107$ \\
dec.0.0 & ATB & 6 & $+0.127 \pm 0.046$ & $+0.126$ & $[-0.04, +0.27]$ & $5.01 \pm 0.31$ & $0.104$ \\
dec.1.0 & B & 6 & $+0.126 \pm 0.045$ & $+0.135$ & $[-0.04, +0.30]$ & $5.02 \pm 0.33$ & $0.105$ \\
dec.2.0 & C & 6 & $+0.126 \pm 0.034$ & $+0.122$ & $[+0.00, +0.23]$ & $5.01 \pm 0.27$ & $0.097$ \\
\bottomrule
\end{tabular}}
\caption{\textbf{Per-block statistics of the TC peak-wind probes (track-following target, storm-grouped test split).} Mean $\pm$ standard error, median and range over the six basins of the held-out $R^2$ and RMSE of the sparse elastic-net probe the last column is the half-width of a 95\,\% bootstrap interval of the mean $R^2$ over basins (2000 resamples). \emph{Host} is the machine the probe was fitted on (ATB: local H100 node, [A, B]: cloud H200 nodes, C: cloud RTX~PRO~6000 node). All probes were scored on the same compute unit (C) (Table~\ref{tab:probe-host-check}).}
\label{tab:probe-block-stats}
\end{table}

\paragraph*{Fitting noise across compute environments} The nine probes were fitted on four machines. To make sure that the per-block differences in Table~\ref{tab:probe-block-stats} are not an artifact of where a probe was fitted, every probe was re-scored on one host (C) on activations collected there, and the activations of the test storms were compared between hosts (Table~\ref{tab:probe-host-check}). While the results are mostly consistent we report two differences across machines. First, a fixed probe is insensitive to the environment with activations differing between the local node and the cloud container by about $1.3\,\%$ of their spread (the three cloud nodes agree with each other to $0.003$\,m\,s$^{-1}$ in the probe target) and probe scoring changes of at most most $0.007$ given the other environment's activations. Second, refitting a probe in a different environment results in variations of the probe score. Given identical data, code and weights, the refit of the dec$.0.0$ probes on the cloud node moved the held-out $R^2$ by $-0.05$ to $+0.07$ per basin (mean $|\Delta R^2| = 0.03$), because the elastic-net solution is not unique at the chosen regularisation and the solver's path depends on floating-point details of the hardware. Thus, differences between blocks smaller than this refit variability are not interpretable. We report standard errors in Table~\ref{tab:probe-block-stats} and include this variability into the ranking of blocks by probe $R^2$.

\begin{table}[h]
\centering
\small
\resizebox{\textwidth}{!}{%
\begin{tabular}{llcccc}
\toprule
Block & fitted on & $\max_b |\Delta R^2|$ & mean $|\Delta R^2|$ & target RMSE between hosts (m\,s$^{-1}$) & prediction RMSE between hosts (m\,s$^{-1}$) \\
\midrule
enc$.0.0$ & C   & $0.000$ & $0.000$ & $0.00$ & $0.00$ \\
enc$.0.5$ & ATB & $0.007$ & $0.003$ & $0.10$ & $0.13$ \\
enc$.1.0$ & ATB & $0.005$ & $0.002$ & $0.10$ & $0.10$ \\
enc$.1.9$ & ATB & $0.004$ & $0.002$ & $0.10$ & $0.10$ \\
enc$.2.0$ & A   & $0.000$ & $0.000$ & $0.01$ & $0.01$ \\
enc$.2.7$ & A   & $0.000$ & $0.000$ & $0.01$ & $0.00$ \\
dec$.0.0$ & ATB & $0.003$ & $0.002$ & $0.10$ & $0.10$ \\
dec$.1.0$ & B   & $0.000$ & $0.000$ & $0.00$ & $0.00$ \\
dec$.2.0$ & C   & $0.000$ & $0.000$ & $0.00$ & $0.00$ \\
\bottomrule
\end{tabular}}
\caption{\textbf{Host comparison of the fixed probes.} Each corrected TC-wind probe (six basins per block) was scored on the compute unit C on activations collected on C. $\Delta R^2$ is the held-out $R^2$ on C minus the value on the host the probe was fitted on, maximised and averaged over the six basins. The last two columns give the RMS difference of the probe target (the model's own forecast maximum sustained wind, across all test storm-steps per basin) and of the probe prediction between the two hosts.}
\label{tab:probe-host-check}
\end{table}

\section{ENSO Intervention Results and Evaluation Protocol}\label{app:enso-methods}

Table~\ref{tab:enso-methods} summarises the results across 30 events per phase on the test split compared to the random probe weight initialization. 

\begin{table}[h]
\centering
\resizebox{\textwidth}{!}{
\begin{tabular}{lrrrr}
\toprule
Intervention (tag) & El Ni\~no $\dskt$ & La Ni\~na $\dskt$ & Neutral $|\dskt|$ & Sign Acc \\
\midrule
Vanilla @ dec$.2.0$, $\lambda = \pm 300$          & $\mathbf{-4.54}$ & $\mathbf{+4.67}$ & $\mathbf{\pm 4.63}$ & 100\% / 100\% \\
MERA @ dec$.2.0$, $\lambda = \pm 1$  & $-0.010$         & $+0.010$         & $\pm 0.010$ & 100\% / 100\% \\
Multi-layer @ dec$.2.0$ (3-backbone blocks)          & $-1.15$          & $+1.24$          & $\pm 1.23$          & 100\% / 100\%\\
Probe-LoRA @ dec$.2.0$ (phase-consistent adapter) & $-0.30$          & $+0.19$          & $\pm 0.19$ & 83\% / 93\% \\
Random direction @ dec$.2.0$, $\lambda = \pm 100$ & $+0.007\,\mathrm{K}$ & $0.000\,\mathrm{K}$ & $0.000\,\mathrm{K}$ & 100\% / 19\% \\
\bottomrule
\end{tabular}}
\caption{\textbf{ENSO intervention results} at best hyperparameter settings on the test split ($n = 30$ events/phase).}
\label{tab:enso-methods}
\end{table}

\begin{figure}[h!]
\centering
\includegraphics[width=\textwidth]{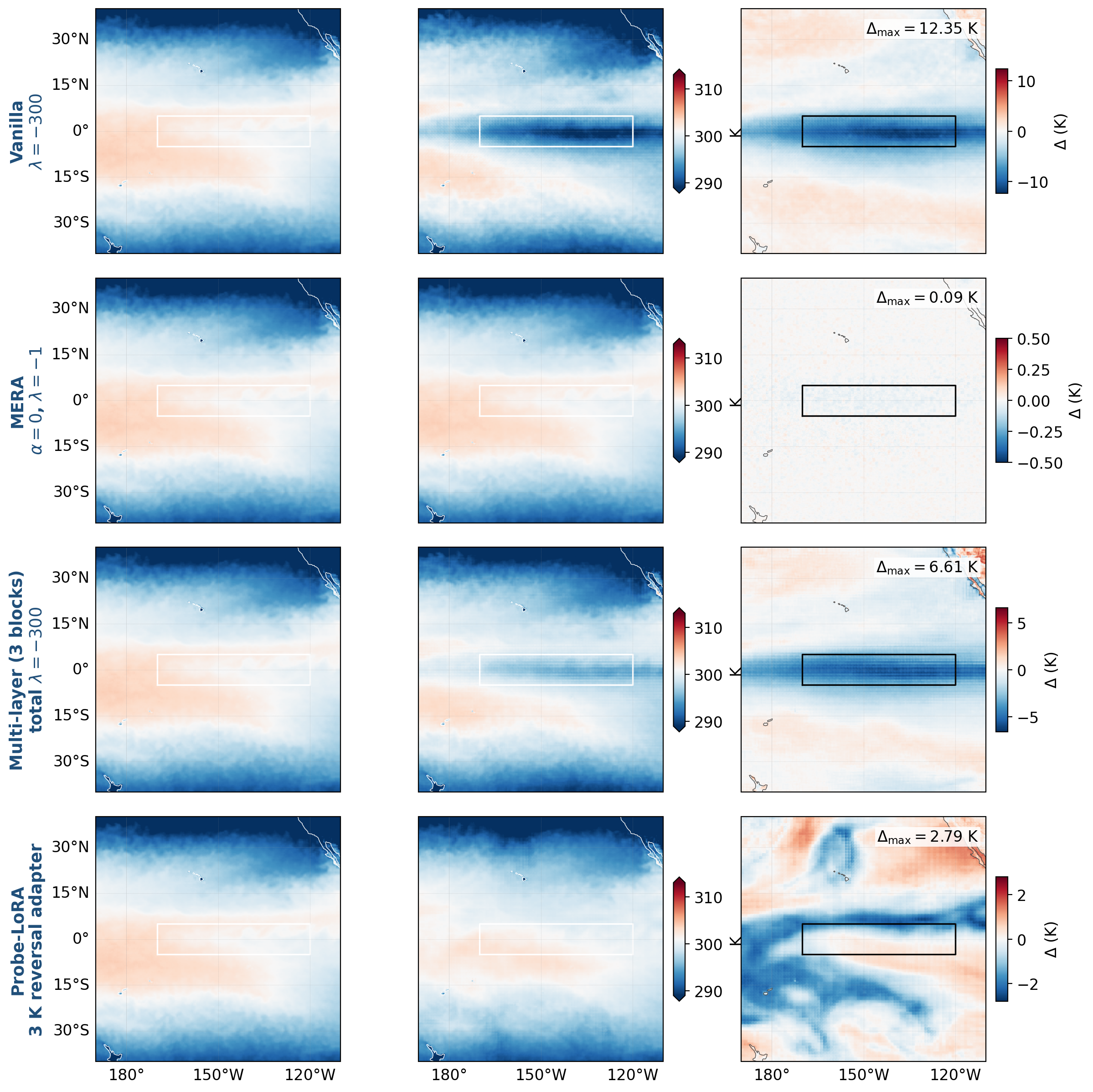}
\caption{\textbf{Cross-method skin-temperature response under phase reversal} for the showcase El Ni\~no event of Figure~\ref{fig:enso-headline} (initialised 2024-01-04, steered towards La Ni\~na, $T+120\,\mathrm{h}$), all interventions were performed at the ENSO headline block dec$.2.0$ with the same parameters as Table~\ref{tab:enso-methods}. Rows display interventions: vanilla additive steering ($\lambda = -300$), MERA ($\alpha = 0$, $\lambda = -1$), multi-layer steering (dec$.0.0$, dec$.1.0$ and dec$.2.0$, weights $0.44/0.32/0.24$ of total strength $-300$) and Probe-LoRA (the rank-4 adapter trained for a 3\,K phase reversal, epoch 5). Columns show unsteered skt, steered skt on the colour scale matching Figure~\ref{fig:enso-headline} (289--313\,K), and the difference (steered minus unsteered) on a symmetric scale per row. The white and black rectangles mark the Ni\~no~3.4 box. Only vanilla steering produces the coherent equatorial cooling of a La Ni\~na state; multi-layer steering yields a weaker response, MERA leaves the forecast unchanged, and Probe-LoRA leaves the Ni\~no~3.4 box almost unchanged.}
\label{fig:enso-crossmethod}
\end{figure}

\subsection{Choice of the steering block}\label{app:enso-matched3K}
Table~\ref{tab:enso-layers} compares the blocks at a common $|\lambda|$. A comparison by steering response under fixed $|\lambda|$, favours blocks with a large response per unit of $\lambda$ (Figure~\ref{fig:enso-dose-response}). Since steering across all blocks results in a measurable response, each block carries a representation of ENSO at varying strength. This variation is further confirmed in a sensitivity study that compares the neurons with the highest gradient-contribution to the predicted ENSO area pixels to the neurons with the strongest probe values, where the largest overlap in dec$.2.0$ in Table~\ref{tab:enso-disconnect-backbone blocks}. Thus, we assess whether another block would reproduce the teleconnections of the opposite phase as well as dec$.2.0$, optimizing the $\lambda$ such that we achieve similar steering amplitude. We repeat the reversal validation of Section~\ref{sec:enso-caseA} at every block with a block-specific $\lambda$. For each block the steering strength was calibrated on the neutral events to a Ni\~no~3.4 shift of $\pm 3$\,K at $T+120$\,h, and the same 75 held-out events (38 El Ni\~no, 37 La Ni\~na; validation and test pooled) were then steered against their phase, the El Ni\~no events towards La Ni\~na with the $-3$\,K value and the La Ni\~na events towards El Ni\~no with the $+3$\,K value. We scored the resulting $T+120$\,h change fields following the protocol in \ref{app:methods-extended} against the ERA5 composite of the target phase. The report the results of the area-weighted pattern correlation over the tropical Pacific for the twelve surface and atmospheric variables, the nine-region sign test, and the gradient-magnitude ratio of the steered to the unsteered skin-temperature field over the tropical Pacific as a roughness measure in  Table~\ref{tab:enso-matched3K-rev}.

\begin{table}[h]
\centering
\small
\begin{tabular}{lrrrrrrr}
\toprule
block & $D$ & shared & Jaccard & $k^2/D$ & Pearson $r$ & median rank & in top 1\,\% \\
\midrule
d.2.0 & 132{,}710{,}400 & 228 & 0.129 & 0.0075 & +0.15 & 0.1\,\% & 99.7\,\% \\
e.0.5 & 132{,}710{,}400 & 98 & 0.052 & 0.0075 & +0.26 & 0.1\,\% & 95.5\,\% \\
e.0.0 & 132{,}710{,}400 & 123 & 0.066 & 0.0075 & +0.22 & 0.1\,\% & 97.4\,\% \\
d.0.0 & 33{,}177{,}600 & 44 & 0.022 & 0.0301 & +0.30 & 0.1\,\% & 88.0\,\% \\
\bottomrule
\end{tabular}
\caption{\textbf{ENSO Gradient-vs-Probe overlap per backbone block} (grouped ridge probes, El Ni\~no event 1982-10-07, $k=1000$). Columns as in Table~\ref{tab:enso-disconnect-probes}; $D$ is the number of neurons of the block output and $k^2/D$ the random expectation of the intersection. The ridge probes are dense, so the gradient-mass column is omitted.}
\label{tab:enso-disconnect-backbone blocks}
\end{table}

Notably, the calibrated $\lambda$ differ by a factor of 35 between blocks ($29$ at enc$.0.5$ and $1\,009$ at enc$.1.9$), but the realised Ni\~no~3.4 amplitude at $T+120$\,h is comparable, $-4.3$ to $-5.7$\,K for the El Ni\~no $\rightarrow$ La Ni\~na reversal and $+5.2$ to $+6.4$\,K for the La Ni\~na $\rightarrow$ El Ni\~no reversal. This variation in $\lambda$ further solidifies the assumption that different blocks contribute to ENSO patterns at differing strengths. Nonetheless, based on the comparable steering response for the teleconnection evaluation we can assume that we can compare the scores. On the El Ni\~no $\rightarrow$ La Ni\~na reversal dec$.2.0$ reproduces the La Ni\~na composite best ($\bar r = 0.66$, against $0.65$ at dec$.1.0$, $0.63$ at enc$.2.7$ and dec$.0.0$, and $0.57$--$0.62$ at the remaining blocks). On the La Ni\~na $\rightarrow$ El Ni\~no reversal all blocks lie within $0.03$ of one another ($\bar r = 0.68$--$0.71$; dec$.2.0$ $0.70$). However, dec$.2.0$ is the only block that passes all nine sign tests in both directions (enc$.0.0$ passes 9 of 9 and 8 of 9, every other block 7 or 8 of 9 in at least one direction). In addition, we find that interventions at dec$.2.0$ preserve field smoothness better compared to other backbone blocks. The last column in Table~\ref{tab:enso-matched3K-rev} shows tropical-Pacific skt gradient ratio of $1.23$ is the smallest of all blocks ($1.31$ at enc$.0.0$, $1.43$--$1.51$ at the inner encoder blocks, enc$.0.5$ and dec$.0.0$, $1.74$ at dec$.1.0$). At matched amplitude the last decoder block therefore reproduces the target-phase teleconnections at least as well as any other block and adds the least small-scale structure. These results further validate the use throughout Case~A.

\begin{table}[h]
\centering
\resizebox{\textwidth}{!}{%
\begin{tabular}{l rr rr rr rr r}
\toprule
Block & \multicolumn{2}{c}{$\lambda$ (goal $\mp3$\,K reversal)} & \multicolumn{2}{c}{$\Delta$Ni\~no3.4 skt [K]} & \multicolumn{2}{c}{$\bar r$ trop.\ Pacific} & \multicolumn{2}{c}{sign tests passed} & smooth.\ \\
 & EN & LN & EN & LN & EN & LN & EN & LN & skt \\
\midrule
enc{.}0{.}0 & $-42.0$ & $+42.4$ & $-5.68\pm0.01$ & $+5.75\pm0.01$ & 0.62 & 0.71 & 9/9 & 8/9 & 1.31 \\
enc{.}0{.}5 & $-29.4$ & $+28.7$ & $-5.63\pm0.01$ & $+5.90\pm0.01$ & 0.60 & 0.71 & 8/9 & 7/9 & 1.44 \\
enc{.}1{.}0 & $-728.2$ & $+536.6$ & $-4.63\pm0.02$ & $+6.32\pm0.02$ & 0.57 & 0.69 & 8/9 & 8/9 & 1.43 \\
enc{.}1{.}9 & $-1009.4$ & $+843.6$ & $-4.31\pm0.02$ & $+6.25\pm0.03$ & 0.59 & 0.68 & 7/9 & 9/9 & 1.48 \\
enc{.}2{.}0 & $-472.3$ & $+318.3$ & $-5.14\pm0.02$ & $+5.17\pm0.03$ & 0.61 & 0.70 & 7/9 & 8/9 & 1.48 \\
enc{.}2{.}7 & $-470.7$ & $+330.0$ & $-5.39\pm0.02$ & $+5.21\pm0.03$ & 0.63 & 0.71 & 7/9 & 9/9 & 1.50 \\[2pt]
dec{.}0{.}0 & $-489.9$ & $+364.1$ & $-5.43\pm0.02$ & $+5.20\pm0.04$ & 0.63 & 0.71 & 7/9 & 9/9 & 1.51 \\
dec{.}1{.}0 & $-769.5$ & $+571.7$ & $-5.01\pm0.02$ & $+6.39\pm0.03$ & 0.65 & 0.70 & 7/9 & 8/9 & 1.74 \\
dec{.}2{.}0 & $-199.3$ & $+190.3$ & $-5.61\pm0.02$ & $+5.49\pm0.01$ & 0.66 & 0.70 & 9/9 & 9/9 & 1.23 \\
\bottomrule
\end{tabular}}
\caption{\textbf{Phase reversal by vanilla steering at every backbone block with a block-specific, amplitude-matched $\lambda$.} $\lambda$: steering strength calibrated per block on the neutral events to a $\mp 3$\,K Ni\~no~3.4 shift at $T+120$\,h; El Ni\~no events (EN, $n = 38$) are steered towards La Ni\~na with the negative value, La Ni\~na events (LN, $n = 37$) towards El Ni\~no with the positive value. $\Delta$Ni\~no3.4: realised steered-minus-unsteered Ni\~no~3.4 box-mean skin temperature at $T+120$\,h (mean $\pm$ s.e.m.\ over events). $\bar r$: pattern correlation between the mean change field and the ERA5 composite of the \emph{target} phase over the tropical Pacific, averaged over the twelve scored variables. Sign tests: index regions (of nine) whose area-mean change has the sign of the target phase. Smooth.: median ratio of the gradient magnitude of the steered to the unsteered skt field over the tropical Pacific (1 = no added small-scale structure). Scorers identical to those of Figures~\ref{fig:enso-teleconnection-maps} and \ref{fig:enso-neutral-push}.}
\label{tab:enso-matched3K-rev}
\end{table}

\begin{figure}[b!]
\centering
\includegraphics[width=0.95\linewidth]{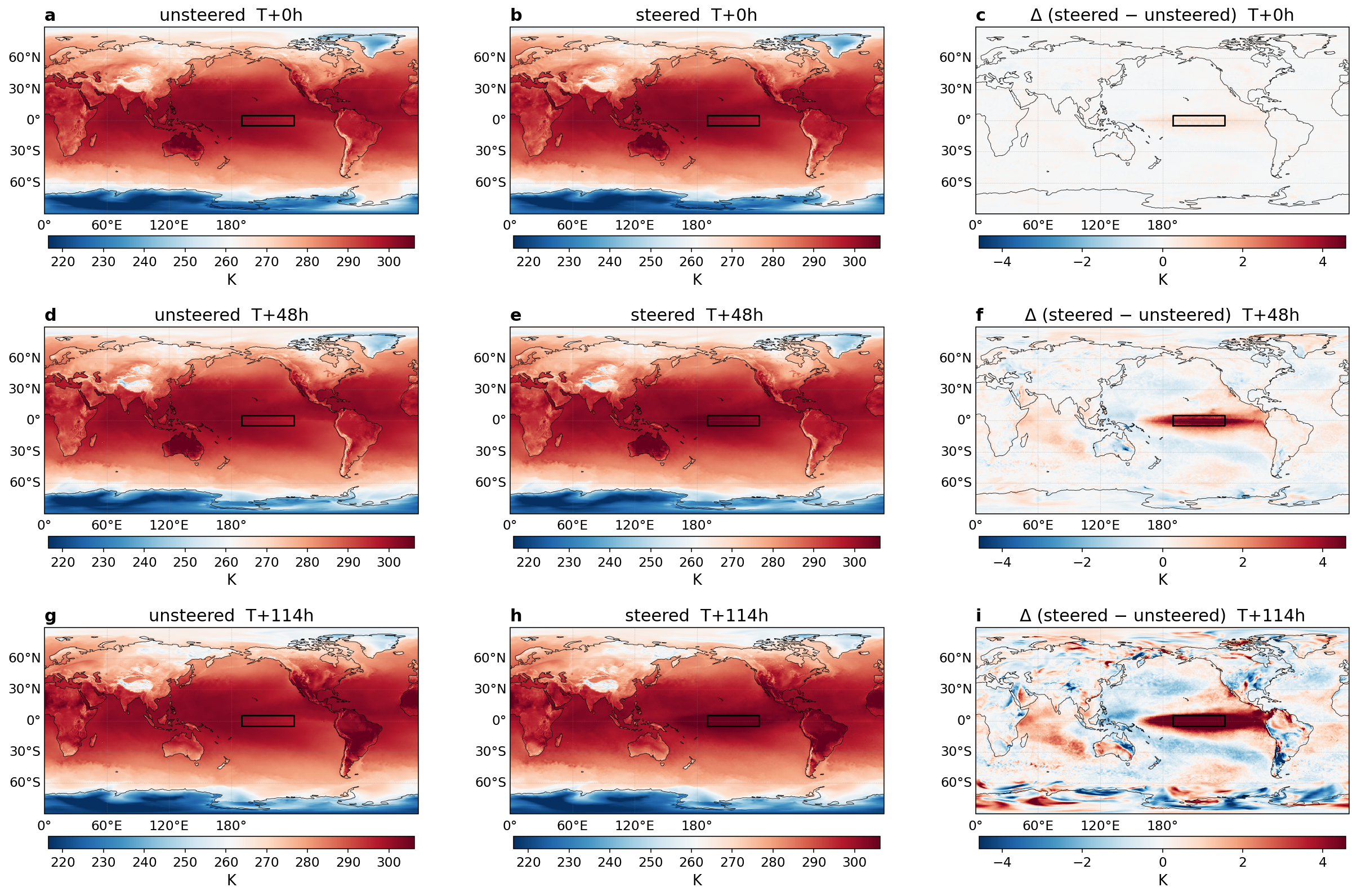}
\caption{\textbf{Global steering-response map} for dec$.2.0$ at $\lambda = +300$ on an El Ni\~no event. The warm anomaly is spatially coherent and physically consistent with Walker-circulation dynamics.}
\label{fig:enso-steering-map}
\end{figure}

\subsection{Additional results: steering strength response}\label{app:dose-response}
\begin{figure}[h!]
\centering
\includegraphics[width=0.95\textwidth]{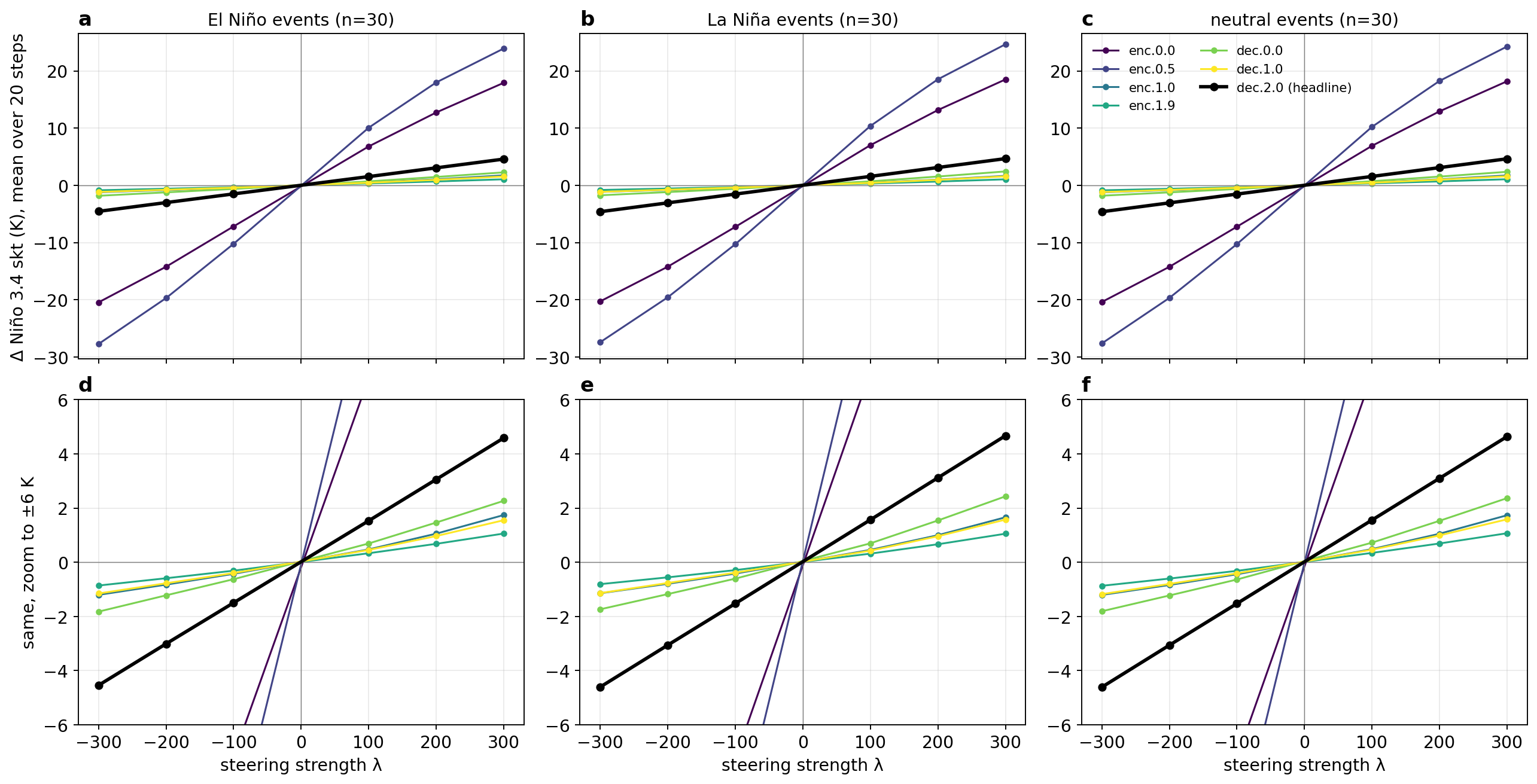}
\caption{\textbf{Steering strength response of vanilla steering on the held-out ENSO events.} (\textbf{a} - \textbf{c}) $\dskt$ (steered minus unsteered Ni\~no~3.4 box-mean skin temperature, averaged over the 20 rollout steps and over the 30 events of each phase) against the steering strength $\lambda$, one line per block. The headline block dec$.2.0$ in black with its 95\,\% event-bootstrap band. Bottom row (\textbf{d} - \textbf{f}) shows the same curves within $\pm 6$\,K.}
\label{fig:enso-dose-response}
\end{figure}

The headline ENSO results use $|\lambda| = 300$. Figure~\ref{fig:enso-dose-response} shows the held-out response over the full lambda-range $\lambda \in \{-300, \dots, +300\}$ for the seven blocks with 30 events per phase and $\dskt$ averaged over the 20 rollout steps. At every block the response is linear in $\lambda$ and shows minor variations for El Ni\~no, La Ni\~na and neutral initial states. For dec$.2.0$  the slope is $1.52$--$1.55$\,K per 100 units of $\lambda$, with a 95\,\% event-bootstrap band narrower than the line width, so the per-event variability of the response is negligible compared with the mean. The slope depends on the block. The first-stage encoder blocks enc$.0.0$ and enc$.0.5$ respond four to six times more strongly per unit of $\lambda$ ($6.5$ and $9.0$\,K per 100), the later encoder and the other decoder blocks two to five times more weakly ($0.3$--$0.7$\,K per 100).

\subsection{Additional results: steering signal over the rollout}\label{app:steer-until}
\begin{figure}[h!]
\centering
\includegraphics[width=\textwidth]{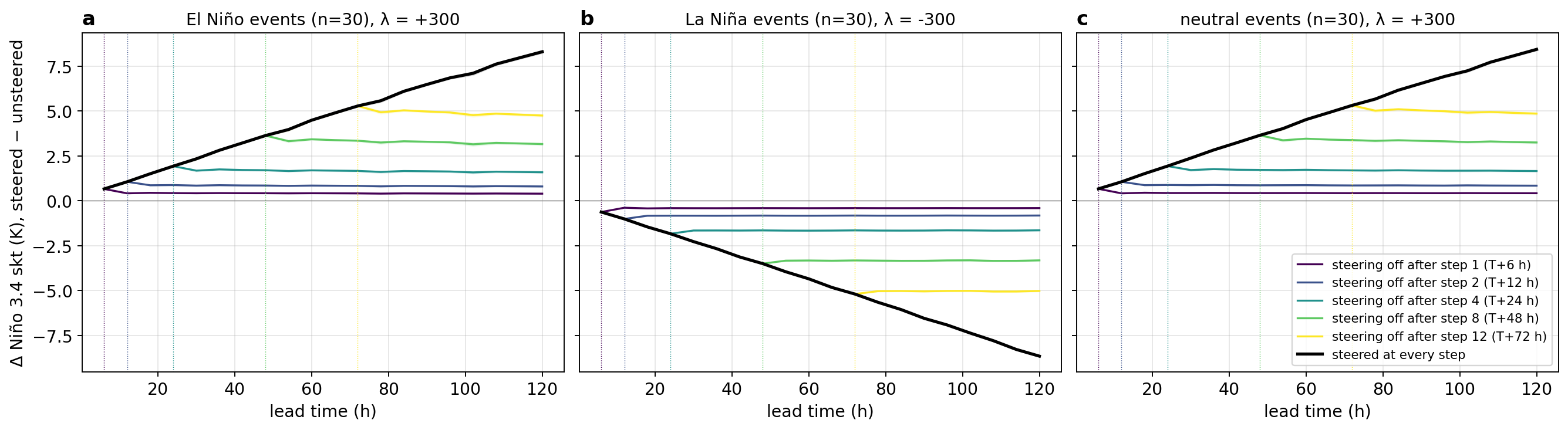}
\caption{\textbf{Accumulation and persistence of the steering signal over the rollout.} Change of the Ni\~no~3.4 box-mean skin temperature (steered minus unsteered) over the 20 rollout steps for the held-out events of each phase ($n = 30$), steered at dec$.2.0$ with $\lambda = +300$ (El Ni\~no in \textbf{a}, neutral in \textbf{c}) or $-300$ (La Ni\~na in \textbf{b}). Black: steering applied at every step; coloured: steering applied only for the first 1, 2, 4, 8 or 12 steps (dotted verticals) and then switched off. Shading: 95\,\% bootstrap interval over events.}
\label{fig:enso-steer-until}
\end{figure}

The interventions in the main manuscript add the probe direction at every rollout step. To investigate the effect of continued steering, we steered the 30 held-out events across all phases at dec$.2.0$ with the phase-consistent $\lambda = \pm 300$ for only the first $s \in \{1, 2, 4, 8, 12\}$ of the 20 steps, letting the model continue the rollout without perturbation and tracking the Ni\~no~3.4 box mean of skt to $T+120$\,h in every case (Figure~\ref{fig:enso-steer-until}). We find that under continued steering the response grows linearly with the number of steered steps, by $0.42$\,K per 6-hourly step across all ENSO phases ($+8.3$, $-8.7$ and $+8.4$\,K at $T+120$\,h for El Ni\~no, La Ni\~na and neutral events). Thus, the steering response accumulates over the rollout with each added steering intensifying the change in the predicted fields. In addition, we observe that, once steering is stopped the response does not decay. Instead, the steering response drops by about a quarter within the first unperturbed step, corresponding to the previous step steering impact (the instantaneous shift of the decoded field), showing almost no decay after the initial drop as depicted in Figure~\ref{fig:enso-steer-until}. Third, the three phases respond identically in magnitude and shape, as the vanilla results at a fixed $\lambda$ already indicated. Aurora~v1.5 therefore carries a surface temperature anomaly imposed in the latent state forward without relaxing it over five days, which is what makes a per-step $\lambda$ a well-defined dose and the goal-based selection of \ref{app:enso-methods} possible.

\subsection{Additional results: Intervention method comparison}\label{app:inter-comparison}
As discussed in Section~\ref{sec:enso-caseA} a dense-probe-initialised MERA steering does not result in a measurable steering response. The closed-form edit divides each activation by $w_i^2 + \varepsilon$ with $\varepsilon = 10^{-8}$ (Section~\ref{sec:methods}). Thus, the regulariser is optimised for sparse probes with weights of order one. The dense ENSO ridge probe spreads its norm of $1.4\times10^{-3}$ over $132.7\,\mathrm{M}$ features, with a median weight of $6\times10^{-8}$; the factor $w_i^2/(w_i^2+\varepsilon)$ is then $4\times10^{-7}$ at the median and never exceeds $3\times10^{-4}$. The edit MERA applies at $\alpha = 0$, $\lambda = 1$ has an $\ell_2$ norm of $0.08$ against $300$ for vanilla steering and moves the probe read-out by $2\times10^{-5}\,\mathrm{K}$ per step against $0.42\,\mathrm{K}$, which is the $\pm0.01\,\mathrm{K}$ of Table~\ref{tab:enso-layers}b. The gating mechanism also warrens $\alpha = 0$, since at the $\alpha \geq 0.01$ no feature passes the gate, because the largest single contribution $x_i w_i$ is of order $10^{-6}$. To assess MERA under corresponding sparse-probe conditions, we rerun the sparse-probe rerun confirms this directly. Using the elastic-net direction of dec$.2.0$ ($1.16$\,M non-zero weights of order $10^{-2}$), the same closed form with $\alpha = 0$ moves the index by $-9.9$ and $+14.6$\,K at $|\lambda| = 0.4$ and by $-16.9$ and $+38.9$\,K at $|\lambda| = 1$ (Table~\ref{tab:enso-sparse-probe}); the asymmetry between the two directions comes from the gate, which admits the entries with $x_i w_i > 0$ and therefore a different set of features in each phase.

To test whether distributing perturbations across decoder resolutions improves control, multi-layer steering splits the total budget ($|\lambda_{\text{total}}| = 300$) across one block per decoder stage (dec$.0.0$, dec$.1.0$, dec$.2.0$) using block-specific ridge directions and inverse-sensitivity weights ($0.44{:}0.32{:}0.24$; $\lambda_\ell = 132, 96, 72$) designed to equalize each stage's expected linear $\Delta\mathrm{ONI}$ increment. At matched total budget, this configuration yields a smaller response ($-1.15$/$+1.24$\,K) than single-block steering at dec$.2.0$ ($\mp4.6$\,K), reaching roughly half of the linear additive expectation. This worsened result reflects the localization of ENSO readout in dec$.2.0$: inverse-sensitivity weighting assigns the smallest share ($24\%$) to the most responsive block while allocating $76\%$ to coarser upstream stages whose perturbations are lost during downstream decoding. Multi-layer steering can thus be improved by calibrating weights jointly—via sensitivity-proportional or validation-tuned splits of the steering strength and using probe directions that compose across depth. Notably, sparse elastic-net probes eliminate cross-backbone blocks interference and achieve $-10.3$/$+10.4$\,K (within $3\,\%$ of linear additivity see Appendix~\ref{app:sparse-probe}).

The limited amplitude achieved by Probe-LoRA for ENSO phase reversal ($-0.30\,\mathrm{K}$ and $+0.19\,\mathrm{K}$ on test events against $\mp3\,\mathrm{K}$ targets) is a result of optimization underfitting. On 90 training events the adapter reaches $-0.88\,\mathrm{K}$ (El Ni\~no) and $+0.35\,\mathrm{K}$ (La Ni\~na) after the fifth epoch, with the training loss still decreasing ($5.8 \rightarrow 4.0\,\mathrm{K}^2$). This bottleneck arises from two structural constraints. First, memory limitations require detaching rollout steps 1--19. Thus, we evaluate the loss solely at $T+120\,\mathrm{h}$, giving the optimizer only the single 6-hour increment of the adapter ($\sim0.05\,\mathrm{K}$). This single-step optimization neglects that the steering effect accumulates along the rollout ($-0.07\,\mathrm{K}$ after one step, $-0.49\,\mathrm{K}$ after twenty on the test events) and severely constrains adapter weight growth ($\|B\| \approx 0.19$ after 450 gradient-clipped steps). Vanilla steering has no such limitation: it injects the same intervention at every step, and the intervention compounds to $8.5\,\mathrm{K}$ at $T+120\,\mathrm{h}$. Second, Probe-LoRA is parameterized as a channel-only rank-4 mapping applied uniformly across all $259{,}200$ spatial tokens. Thus, the four leading channel directions capture only $25\,\%$ of the probe's weight mass (rank 1: $11\,\%$, rank 64: $77\,\%$), whereas vanilla steering adds the full token-specific pattern. For ENSO, a basin-scale phenomenon, the adapter therefore lacks the spatial degrees of freedom required to impose a large-scale effect. In contrast to the wind case, where Probe-LoRA amplifies a feature that is already localised in the activations. These findings are further supported by two ablation test we performed. The sign reversed Probe-LoRA intervention (scale $-1$) gives $-0.19$ and $+0.21$\,K, which is equivalent to a reversal-trained Probe-LoRA. Thus, the limit is not the training target. We also seeded Probe-LoRA from the sparse elastic-net probe instead of the ridge probe and trained with the same procedure and ending at $-0.04$ and $+0.04$\,K (Table~\ref{tab:enso-sparse-probe}). Thus, a fixed channel map applied to every token has no sign of its own to flip between the phases and Probe-LoRA must obtain the opposite shifts from the phase difference of the activations, which a rank-4 map did not resolve independent of the probe.

\subsection{Additional results: random-direction control}\label{app:random-direction}
The response in Table~\ref{tab:enso-methods} is specific to the probe direction. Replacing $\mathbf{w}$ at dec$.2.0$ by a random unit vector of the same dimension (three seeds) and steering the same 30 held-out events per phase with $\lambda = \pm 100$ changes the Ni\~no~3.4 box mean by at most $0.009$\,K in either direction (mean over seeds $+0.007$\,K at $+100$ and $+0.002$\,K at $-100$; the probe direction at the same $|\lambda|$ moves it by $+1.53$ and $-1.53$\,K with the correct sign on every event). The sign-accuracy column of the random row is therefore not meaningful: all three seeds produce a tiny positive drift at either sign of $\lambda$, which is take as correct for $+100$ and as wrong for $-100$. The same control for the TC case is reported in Appendix~\ref{app:wind-random-direction}.

\subsection{Input-Perturbation Control}\label{app:input-control}
To establish that latent representation steering acts natively as an internal dynamical physical lever rather than a simplistic local proxy for raw field input modification, we run isolated input-perturbation tests. For 30 events (10 per ENSO phase, drawn dynamically across cross-split evaluation profiles), we injected persistent scalar anomaly offsets scaling from $\pm 0.5\,\mathrm{K}$ to $\pm 3\,\mathrm{K}$ into the base surface boundary condition restricted across the structural Ni\~no~3.4 mapping mask on both primary input temporal tracking horizons. We compare the original model integration against these artificially hot states and calculate downstream divergence against zero-state background fields.

Aurora's baseline autoregressive evolution dampens, relaxes, and overshoots. Thus, the generated input-space perturbations fail to reproduce targeted ENSO changes. Specifically, a consecutive $+3\,\mathrm{K}$ input perturbation injected results safely in cooling by $0.17\,\mathrm{K}$. Extrapolating the regression slope (calculated actively at $-0.064\,\mathrm{K/K}$ [95\% bootstrap CI $-0.066, -0.062$]) yields results confirming that isolated surface parameter changes degrades structural alignment rather than activating baseline dynamical states.

\begin{figure}[h!]
\centering
\includegraphics[width=0.95\linewidth]{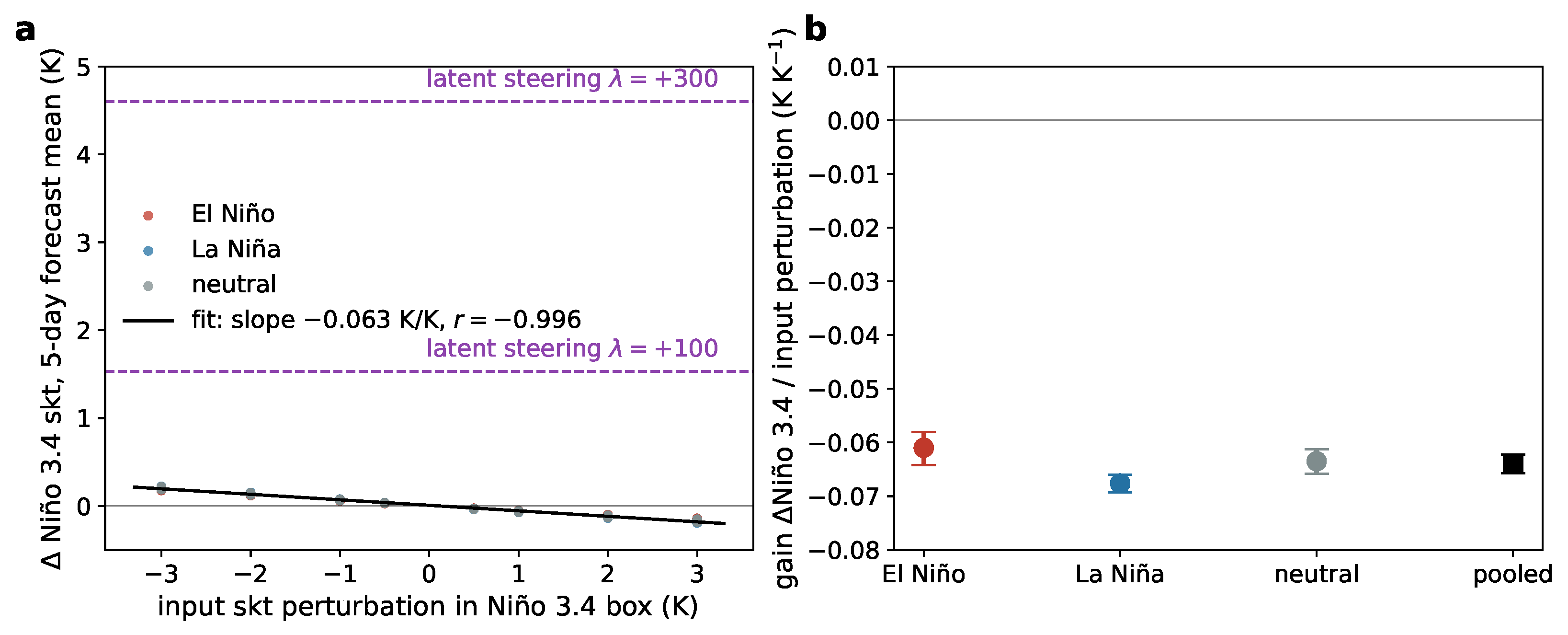}
\caption{\textbf{Input-perturbation control dynamics.} \textbf{(a)} Measured systemic drift scaling over final 5-day horizon outputs relative to baseline static thermal surface anomalies injected tightly inside specific boundary validation domains. Measured outputs globally register exactly inverse reactions scaling continuously across standard operational envelopes. \textbf{(b)} Extracted mean perturbation compensation scaling structures measured per targeted regional phase validation matrix.}
\label{fig:enso-input-control}
\end{figure}


\subsection{Sensitivity of the interventions to the probe estimator}\label{app:sparse-probe}
\begin{table}[h]
\centering
\small
\setlength{\tabcolsep}{4pt}
\resizebox{\textwidth}{!}{\begin{tabular}{lllrlrlrl}
\toprule
Probe & Method & Setting & \multicolumn{2}{c}{El Ni\~no $\rightarrow$ La Ni\~na} & \multicolumn{2}{c}{La Ni\~na $\rightarrow$ El Ni\~no} & \multicolumn{2}{c}{Neutral (mean $|\Delta|$)} \\
\cmidrule(lr){4-5}\cmidrule(lr){6-7}\cmidrule(lr){8-9}
\midrule
\multicolumn{9}{l}{\textit{Dense ridge (published rows)}} \\
\addlinespace[1pt]
 & Vanilla & $\lambda = \mp300$ & $-4.54$ & \scriptsize[$-$4.57,\,$-$4.50] & $+4.67$ & \scriptsize[4.64,\,4.70] & $4.63$ & \scriptsize[4.61,\,4.64] \\
 & MERA & $\alpha = 0$, $\lambda = \mp1$ & $-0.01$ & \scriptsize[$-$0.01,\,$-$0.01] & $+0.01$ & \scriptsize[0.01,\,0.01] & $0.00$ & \scriptsize[0.00,\,0.00] \\
 & Multi-layer & $\lambda_{\text{total}} = \mp300$, ridge at all three blocks & $-1.15$ & \scriptsize[$-$1.16,\,$-$1.14] & $+1.24$ & \scriptsize[1.23,\,1.25] & $1.23$ & \scriptsize[1.22,\,1.24] \\
 & Probe-LoRA & reversal-trained, rank 4 & $-0.30$ & \scriptsize[$-$0.40,\,$-$0.21] & $+0.19$ & \scriptsize[0.12,\,0.25] & $0.19$ & \scriptsize[0.14,\,0.24] \\
\addlinespace[3pt]
\multicolumn{9}{l}{\textit{Sparse elastic net ($1.16$\,M non-zeros)}} \\
\addlinespace[1pt]
 & Vanilla & $\lambda = \mp43$ (dose-matched) & $-5.06$ & \scriptsize[$-$5.08,\,$-$5.04] & $+5.27$ & \scriptsize[5.25,\,5.29] & $5.17$ & \scriptsize[5.15,\,5.19] \\
 & Vanilla & $\lambda = \mp300$ & $-29.7$ & \scriptsize[$-$29.8,\,$-$29.6] & $+29.8$ & \scriptsize[29.7,\,29.9] & $29.6$ & \scriptsize[29.5,\,29.6] \\
 & MERA & $\alpha = 0$, $\lambda = \mp0.4$ & $-9.9$ & \scriptsize[$-$10.0,\,$-$9.8] & $+14.6$ & \scriptsize[14.5,\,14.6] & $14.8$ & \scriptsize[14.7,\,14.9] \\
 & MERA & $\alpha = 0$, $\lambda = \mp1$ & $-16.9$ & \scriptsize[$-$17.1,\,$-$16.7] & $+38.9$ & \scriptsize[38.7,\,39.1] & $39.5$ & \scriptsize[39.3,\,39.7] \\
 & Multi-layer & $\lambda_{\text{total}} = \mp300$, sparse at dec$.2.0$ & $-10.3$ & \scriptsize[$-$10.3,\,$-$10.2] & $+10.4$ & \scriptsize[10.4,\,10.5] & $10.3$ & \scriptsize[10.3,\,10.4] \\
 & Probe-LoRA & seeded from the sparse probe, same recipe & $-0.04$ & \scriptsize[$-$0.05,\,$-$0.04] & $+0.04$ & \scriptsize[0.03,\,0.04] & $0.02$ & \scriptsize[0.01,\,0.02] \\
\bottomrule
\end{tabular}}
\caption{\textbf{Sensitivity of ENSO interventions to probe estimator at dec$.2.0$.}
Mean rollout response ($\Delta\mathrm{ONI}$ in K, $T+6$ to $T+120$\,h, steered minus unsteered) for phase-reversal steering across $n=30$ held-out events per phase (brackets indicate 95\% bootstrap intervals, 2,000 resamples). Compares the baseline dense ridge probe (Table~\ref{tab:enso-layers}b) against a sparse ElasticNet probe ($\alpha = 0.01$, $\ell_1$ ratio $0.5$, $1.16$\,M non-zero weights, held-out $r = 0.986$). Vanilla steering uses a dose-matched strength ($\lambda = \mp43$) equivalent to $\lambda = \mp300$ along the ridge direction. MERA ($\alpha = 0$) and multi-layer steering (exchanging only the dec$.2.0$ direction) follow baseline configurations; Probe-LoRA is initialized from the sparse probe.}
\label{tab:enso-sparse-probe}
\end{table}

Table~\ref{tab:enso-sparse-probe} repeats the four interventions at dec$.2.0$ with the sparse elastic-net probe of \ref{app:detailed-probes} in place of the dense ridge probe, on the same 30 held-out events per phase and with every other setting unchanged. In addition, we also compare the neurons with the highest output-gradients to the neurons identified by the probe and find that the overlap remains similar (see Table~\ref{tab:enso-disconnect-probes}). The two directions differ greatly in their effect per unit $\lambda$: the sparse direction, whose norm is seven times larger, moves the index by $0.12$\,K per unit of $\lambda$ against $0.015$\,K for the ridge direction, so the dose-matched setting $\lambda = \mp43$ reproduces the published $\lambda = \mp300$ response ($-5.1$ and $+5.3$\,K against $-4.5$ and $+4.7$\,K), while $\lambda = \mp300$ along the sparse direction overshoots to $\mp30$\,K, far outside the range of observed anomalies; the sparse vanilla rows are reported for the slope and the matched dose only. MERA becomes a strong intervention with this probe, $-9.9$ and $+14.6$\,K at $|\lambda| = 0.4$ and $-16.9$ and $+38.9$\,K at $|\lambda| = 1$, which confirms the numerical reading of its ridge-probe entries in Appendix~\ref{app:inter-comparison}: the regulariser of the closed form is inert for weights of order $10^{-2}$ and dominant for weights of order $10^{-7}$. Multi-layer steering with the sparse direction at dec$.2.0$ and the ridge directions at dec$.0.0$ and dec$.1.0$ gives $-10.3$ and $+10.4$\,K, within $5\,\%$ of the sum of the single-block responses at the calibrated shares ($10.0$\,K), whereas the all-ridge configuration of Table~\ref{tab:enso-layers}b reaches half of its additive prediction; the loss of the coarse-block pushes is therefore specific to the ridge configuration and not a property of depth-distributed steering. Probe-LoRA seeded from the sparse probe collapses to $\mp0.04$\,K under the same recipe: the first epoch moved both phases in the same direction ($-1.2$ and $-1.9$\,K) and the optimiser then shrank the adapter, so the probe estimator does not relieve the parameterisation limit identified in Appendix~\ref{app:inter-comparison}. The sensitivity analysis changes the operating point of every method but none of the conclusions the main text draws from the ridge-based rows: additive steering along the probe direction is the usable control, the gated edit is defined only for a sparse probe, depth-distributed steering at a fixed steering strength does not exceed the single best block at that steering strength ($10.3$\,K against $30$\,K for the sparse direction at dec$.2.0$), and the adapter does not reverse the phase at this scale.

\begin{table}[h]
\centering
\small
\resizebox{\textwidth}{!}{\begin{tabular}{llrrrrrr}
\toprule
probe & event & shared & Jaccard & Pearson $r$ & median rank & in top 1\,\% & gradient mass \\
\midrule
grouped ridge & 1982-10-07 & 228 & 0.129 & +0.15 & 0.1\,\% & 99.7\,\% & -- \\
grouped ridge & 1983-04-24 & 234 & 0.133 & +0.16 & 0.0\,\% & 99.7\,\% & -- \\
sparse FISTA & 1982-10-07 & 391 & 0.243 & +0.44 & 0.0\,\% & 99.2\,\% & 0.31 (0.009) \\
sparse FISTA & 1983-04-24 & 391 & 0.243 & +0.43 & 0.0\,\% & 99.2\,\% & 0.29 (0.009) \\
\bottomrule
\end{tabular}}
\caption{\textbf{ENSO Gradient-vs-Probe overlap at d.2.0 for the two probe generations.} Top-$k$ ($k=1000$) neurons by $|w_{\mathrm{probe}}|$ against top-$k$ neurons by $|\partial\,\mathrm{skt}_{\mathrm{Ni\tilde no\,3.4}}/\partial\mathbf{h}|$ (one forward step, $D=132{,}710{,}400$ neurons). The random expectation of the intersection is $k^2/D=0.0075$. Median rank is the median gradient rank of the top-$k$ probe neurons (50\,\% for an unrelated set), in top 1\,\% the share of them inside the gradient's top 1\,\%, and gradient mass the fraction of $\sum|\partial\cdot/\partial h|$ carried by the probe's non-zero support (random expectation in parentheses). Grouped ridge probe is the dense probe used in the main section. The sparse FISTA probe is an elastic-net probe of the sparse-direction experiments (1.16\,M non-zero coefficients).}
\label{tab:enso-disconnect-probes}
\end{table}

\subsection{Additional results: teleconnections}\label{app:teleconnections}

\begin{table}[h]
\centering
\small
\resizebox{\textwidth}{!}{\begin{tabular}{llcrrl}
\toprule
Region & Variable & Exp.\ sign & El Ni\~no & La Ni\~na & Tier \\
\midrule
Ni\~no~3.4 (5$^\circ$S--5$^\circ$N, 190--240$^\circ$E)          & skt  & $+$ & $+1.35$  & $-0.93$ & tropical \\
Central Pacific (10$^\circ$S--10$^\circ$N, 180--240$^\circ$E)    & tcwv & $+$ & $+4.76$  & $-2.52$ & tropical \\
Maritime Continent (10$^\circ$S--10$^\circ$N, 90--150$^\circ$E)  & tcwv & $-$ & $-2.04$  & $+0.85$ & tropical \\
W.\ Pacific trades (5$^\circ$S--5$^\circ$N, 150--200$^\circ$E)   & 10u  & $+$ & $+1.88$  & $-1.68$ & tropical \\
Walker, west node (15--5$^\circ$S, 120--150$^\circ$E)            & msl  & $+$ & $+91.0$  & $-98.4$ & tropical \\
Walker, east node (20--5$^\circ$S, 200--240$^\circ$E)            & msl  & $-$ & $-52.6$  & $+69.0$ & tropical \\
Aleutian low (30--60$^\circ$N, 170--220$^\circ$E)                & msl  & $-$ & $-170.2$ & $+12.6$ & extratropical \\
NW North America (55--70$^\circ$N, 200--250$^\circ$E)            & 2t   & $+$ & $+0.31$  & $-0.52$ & extratropical \\
SE United States (25--37$^\circ$N, 265--285$^\circ$E)            & tcwv & $+$ & $-0.05$  & $-1.40$ & proxy \\
\bottomrule
\end{tabular}}
\caption{\textbf{Observed ENSO composite used as the teleconnection
validation.} Area-mean phase-minus-neutral anomaly over each region in the
ERA5 composite (184 events per phase, $\pm45$-day climatology removed),
with the canonical El Ni\~no sign
\citep{bjerknes1969atmospheric,rasmusson1982variations,ropelewski1987global,horel1981planetary}.
All eight scoreable regions carry the expected sign in both phases; the
proxy region does not and is excluded from the counts. Units: K for skt and
2t, Pa for msl, kg\,m$^{-2}$ for tcwv, m\,s$^{-1}$ for 10u.}
\label{tab:enso-teleconnection-obs}
\end{table}

\paragraph*{Input perturbation} The teleconnection patterns analysed in the predictions of the input-perturbation control result in fully anti-correlated properties compared against the ERA5 composites. For an $+3\,\mathrm{K}$ input change over the El Ni\~no region, the tropical-Pacific pattern correlation crashes to $-0.47$ (skt), $-0.50$ (tcwv) and $-0.59$ (10v). We find expected physical teleconnection patterns in exactly one out of six tropical validation regions. Similarly, the $-3\,\mathrm{K}$ La Ni\~na control results in identical failures ($r=-0.48$ for skt, one of six). Overall we find that an explicit warm skin-temperature anomaly forcing in the input fields results in severe local model relaxation, leading to downstream anti-El-Ni\~no remote teleconnection tracking. 

\begin{table}[h]
\centering
\small
\setlength{\tabcolsep}{4pt}
\resizebox{\textwidth}{!}{\begin{tabular}{lrrrrrrrcc}
\toprule
 & \multicolumn{7}{c}{pattern correlation, tropical Pacific} & \multicolumn{2}{c}{sign agreement} \\
\cmidrule(lr){2-8}\cmidrule(lr){9-10}
Intervention & skt & 2t & msl & tcwv & 10u & 10v & tcc & trop. & extratrop. \\
\midrule
Input $+3\,\mathrm{K}$ (vs El Ni\~no) & $-0.47$ & $-0.41$ & $-0.39$ & $-0.50$ & $-0.22$ & $-0.59$ & $-0.22$ & 1/6 & 1/2 \\
Input $-3\,\mathrm{K}$ (vs La Ni\~na) & $-0.48$ & $-0.57$ & $-0.49$ & $-0.19$ & $-0.23$ & $-0.25$ & $-0.08$ & 1/6 & 0/2 \\
Input $+1\,\mathrm{K}$ (vs El Ni\~no) & $-0.48$ & $-0.41$ & $-0.41$ & $-0.52$ & $-0.26$ & $-0.59$ & $-0.20$ & 1/6 & 1/2 \\
Input $-1\,\mathrm{K}$ (vs La Ni\~na) & $-0.47$ & $-0.55$ & $-0.40$ & $-0.17$ & $-0.19$ & $-0.24$ & $-0.07$ & 0/6 & 0/2 \\
\midrule
Vanilla, $\lambda{=}{+}300$ (vs El Ni\~no), $n{=}38$ & $+0.89$ & $+0.85$ & $+0.94$ & $+0.88$ & $+0.79$ & $+0.82$ & $+0.76$ & 6/6 & 2/2 \\
Vanilla, $\lambda{=}{-}300$ (vs La Ni\~na), $n{=}37$ & $+0.87$ & $+0.86$ & $+0.71$ & $+0.75$ & $+0.67$ & $+0.63$ & $-0.05$ & 6/6 & 1/2 \\
\bottomrule
\end{tabular}}
\caption{\textbf{Teleconnection response of active representation interventions compared to constant input-pertubations.} Left axis tracks normalized $\cos\varphi$-weighted field correlation spanning active intervention differentials targeting composite phase tracking structures over broad Pacific zones. Right axis indicates discrete valid region matches mirroring target signatures across 6 tropical and 2 peripheral markers. Artificial input perturbations reliably register inverse structural outputs compared to representation intervention.}
\label{tab:enso-teleconnection-scores}
\end{table}

\subsection{Additional results: Visual comparison of intervened and original field prediction}\label{app:enso-era5-analogue}
\begin{figure}[h!]
    \centering
    \includegraphics[width=0.9\linewidth]{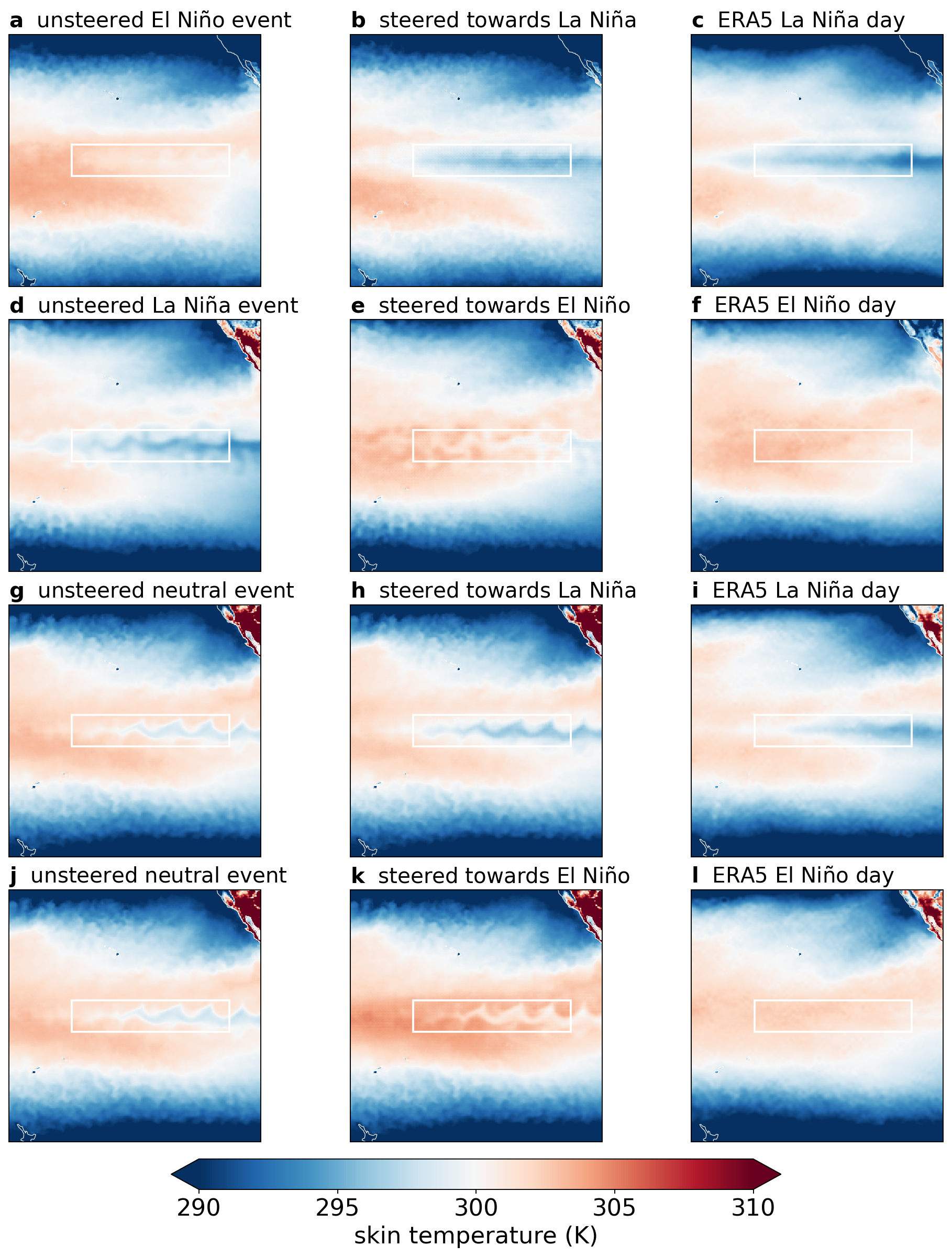}
    \caption{\textbf{Steered skin temperature compared to an ERA5 day with the same Ni\~no~3.4 index.} (\textbf{a} - \textbf{c}) El Ni\~no event steered towards La Ni\~na, (\textbf{d} - \textbf{f}) La Ni\~na event steered towards El Ni\~no, (\textbf{g} - \textbf{i}) a neutral event steered towards La Ni\~na and in (\textbf{j} - \textbf{l}) towards El Ni\~no, all using vanilla steering at dec$.2.0$ with a steering strength chosen so that the implied ONI (event ONI plus the Ni\~no~3.4 skt change at $T+120$\,h) causes the target shift. Columns: unsteered Aurora~v1.5 skt at $T+120$\,h, the steered forecast at the same lead, and the ERA5 skt (daily mean) of the day in our event pool whose ONI is closest to the implied ONI. White box: Ni\~no~3.4 region; the label gives the box-mean skt. Crop $170^\circ$E--$110^\circ$W, $40^\circ$S--$40^\circ$N, common colour scale.}
    \label{fig:enso-skt-era5-compair}
\end{figure}

To assess the field-level change of the predictions we perform several experiment, including a field smoothness study in Table~\ref{tab:enso-matched3K-rev}, Here, we provide an exemplified visual comparison of the phase-reversed skt temperature prediction which were steered using vanilla steering at $|\lambda|=300$ to an ERA5 of coinciding ONI index. In Figure~\ref{fig:enso-skt-era5-compair} we plot the steered ENSO region skt prediction and the corresponding approximate climatological analogue from ERA5 reanalysis data~\citep{thompson2026using}. While we find that the Aurora forecast naturally contains local turbulent patterns, the overall skt field structure qualitatively matches a comparable ERA5 day across all phases and steering directions.

\subsection{Additional results: phase reversal and neutral-to-phase steering for all variables}\label{app:reversal-maps}

\begin{figure}[h!]
\centering
\includegraphics[width=\textwidth]{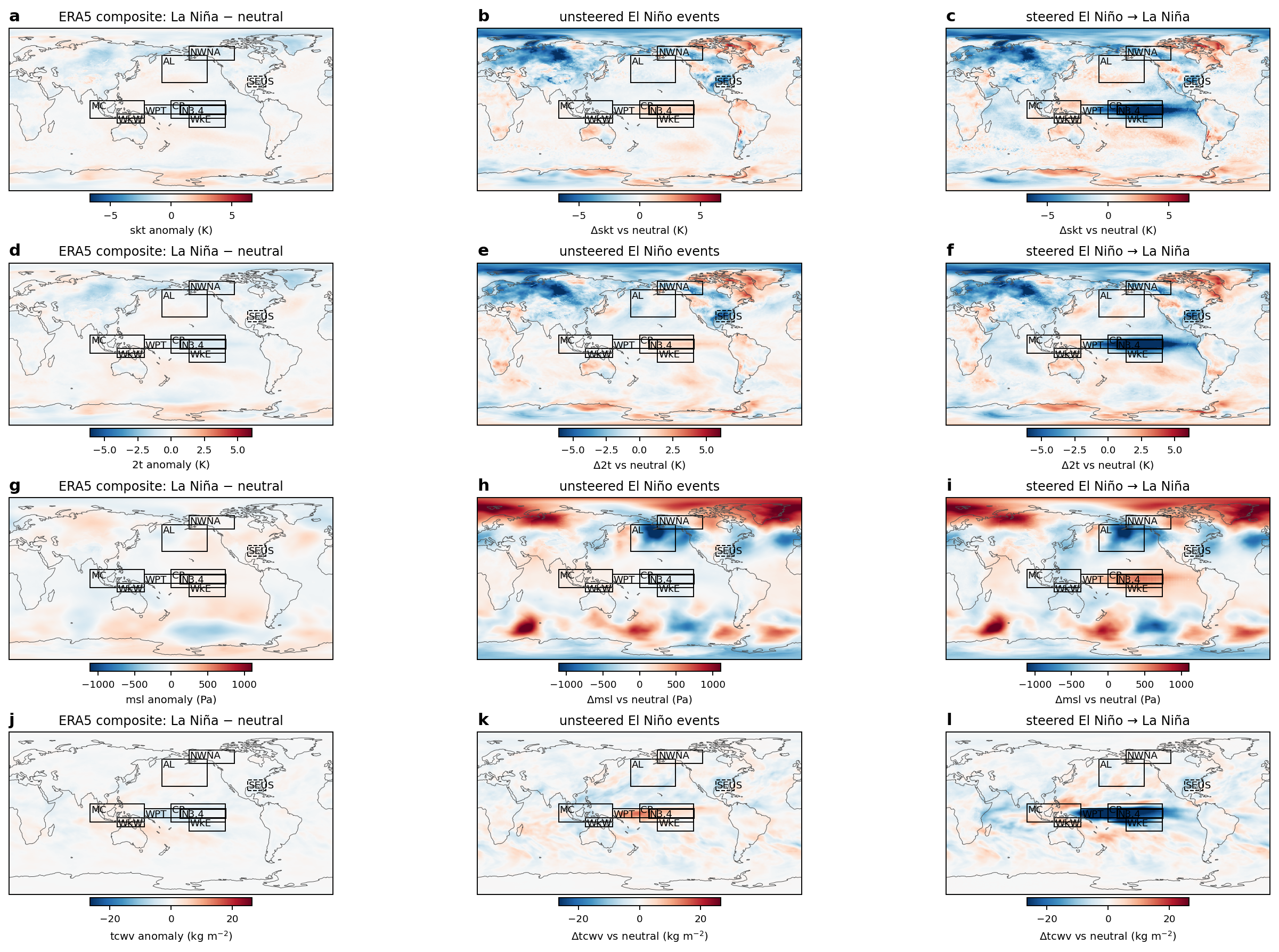}
\caption{\textbf{Global maps of surface variables (skt, 2t, msl, tcwv) for a phase reversal of the held-out El Ni\~no events.} Left column (\textbf{a}, \textbf{d}, \textbf{g}, \textbf{j}): ERA5 La Ni\~na-minus-neutral composite. Middle (\textbf{b}, \textbf{e}, \textbf{h}, \textbf{k}): the model's unsteered $T+120$\,h mean of the held-out El Ni\~no events ($n = 38$) minus its neutral-event mean. Right (\textbf{c}, \textbf{f}, \textbf{i}, \textbf{l}): the same events steered at dec$.2.0$ with $\lambda = -300$, referenced the same way. The three panels of a row share one symmetric colour range (99th percentile of the absolute values over the three fields); boxes mark the index regions of the sign test (Figure~\ref{fig:enso-teleconnection-maps}). Tropical-Pacific pattern correlation with the La Ni\~na composite, unsteered $\rightarrow$ steered: skt $-0.72 \rightarrow +0.88$, 2t $-0.67 \rightarrow +0.87$, msl $-0.77 \rightarrow +0.74$, tcwv $-0.70 \rightarrow +0.75$; with the El Ni\~no composite: $+0.83$, $+0.80$, $+0.83$, $+0.80 \rightarrow -0.86$, $-0.75$, $-0.83$, $-0.79$. Index regions with the canonical La Ni\~na sign (surface indices, identical for all rows): tropical 0 of 6 before and 6 of 6 after steering, extratropical 1 of 2 before and after. Amplitudes of the composite and of the five-day forecast response are not comparable; the common range therefore shows where the forecast response exceeds the climatological anomaly. All values: Table~\ref{tab:enso-reversal-scores}.}
\label{fig:enso-reversal-maps}
\end{figure}

\begin{figure}[h!]
\centering
\includegraphics[width=\textwidth]{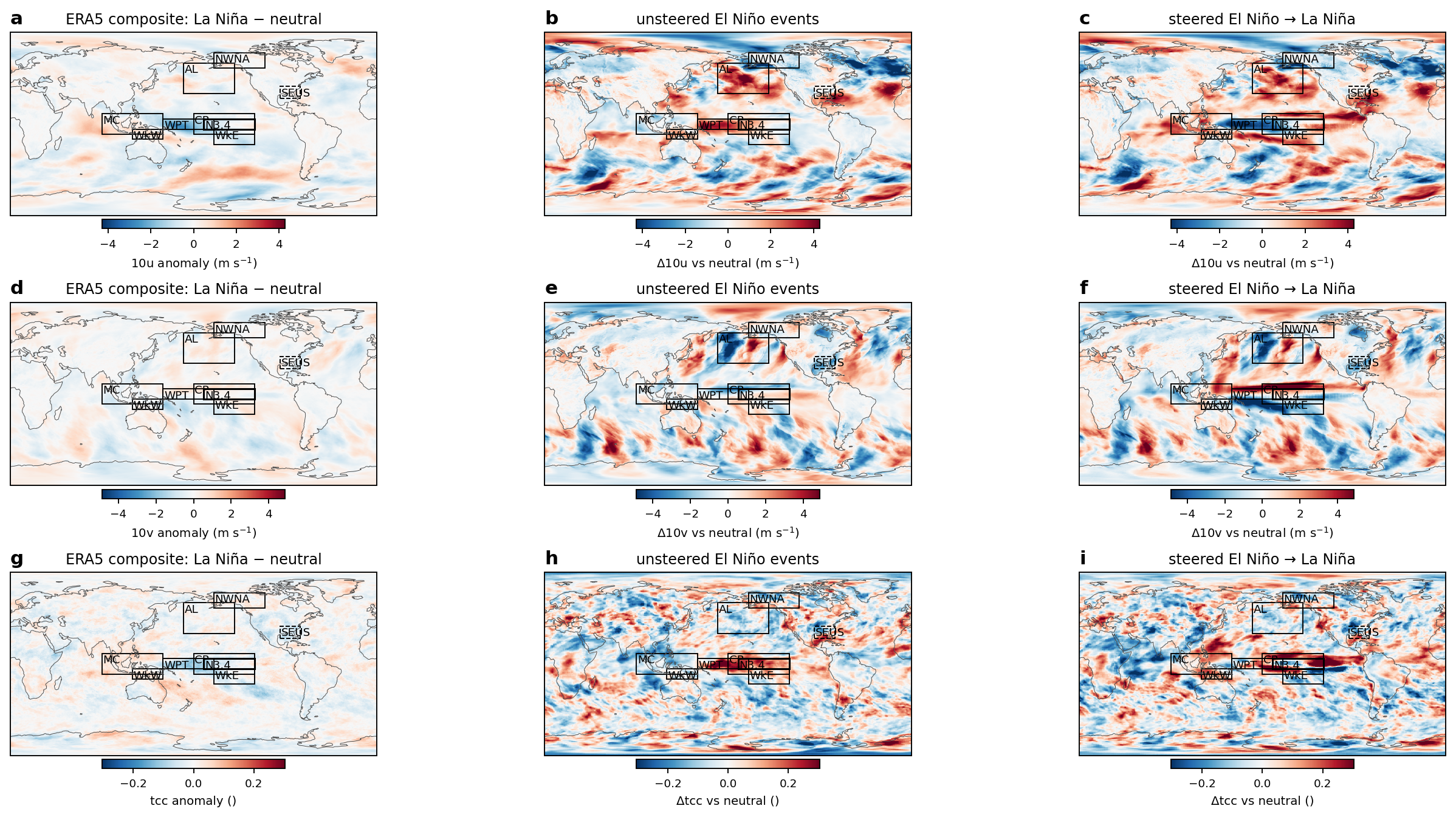}
\caption{\textbf{Global maps of surface variables (10u, 10v, tcc) for a phase reversal of the held-out El Ni\~no events.} Left column (\textbf{a}, \textbf{d}, \textbf{g}): ERA5 La Ni\~na-minus-neutral composite. Middle (\textbf{b}, \textbf{e}, \textbf{h}): the model's unsteered $T+120$\,h mean of the held-out El Ni\~no events ($n = 38$) minus its neutral-event mean. Right (\textbf{c}, \textbf{f}, \textbf{i}): the same events steered at dec$.2.0$ with $\lambda = -300$, referenced the same way. The three panels of a row share one symmetric colour range (99th percentile of the absolute values over the three fields); boxes mark the index regions of the sign test (Figure~\ref{fig:enso-teleconnection-maps}). Tropical-Pacific pattern correlation with the La Ni\~na composite, unsteered $\rightarrow$ steered: 10u $-0.59 \rightarrow +0.68$, 10v $-0.54 \rightarrow +0.59$, tcc $-0.54 \rightarrow -0.01$; with the El Ni\~no composite: $+0.75$, $+0.66$, $+0.68 \rightarrow -0.69$, $-0.74$, $+0.02$. Total cloud cover is the one surface field whose reversed response does not project onto the La Ni\~na composite. Sign counts as in Figure~\ref{fig:enso-reversal-maps}. Amplitudes of the composite and of the five-day forecast response are not comparable; the common range therefore shows where the forecast response exceeds the climatological anomaly. All values: Table~\ref{tab:enso-reversal-scores}.}
\label{fig:enso-reversal-maps-wind_cloud}
\end{figure}

\begin{figure}[h!]
\centering
\includegraphics[width=\textwidth]{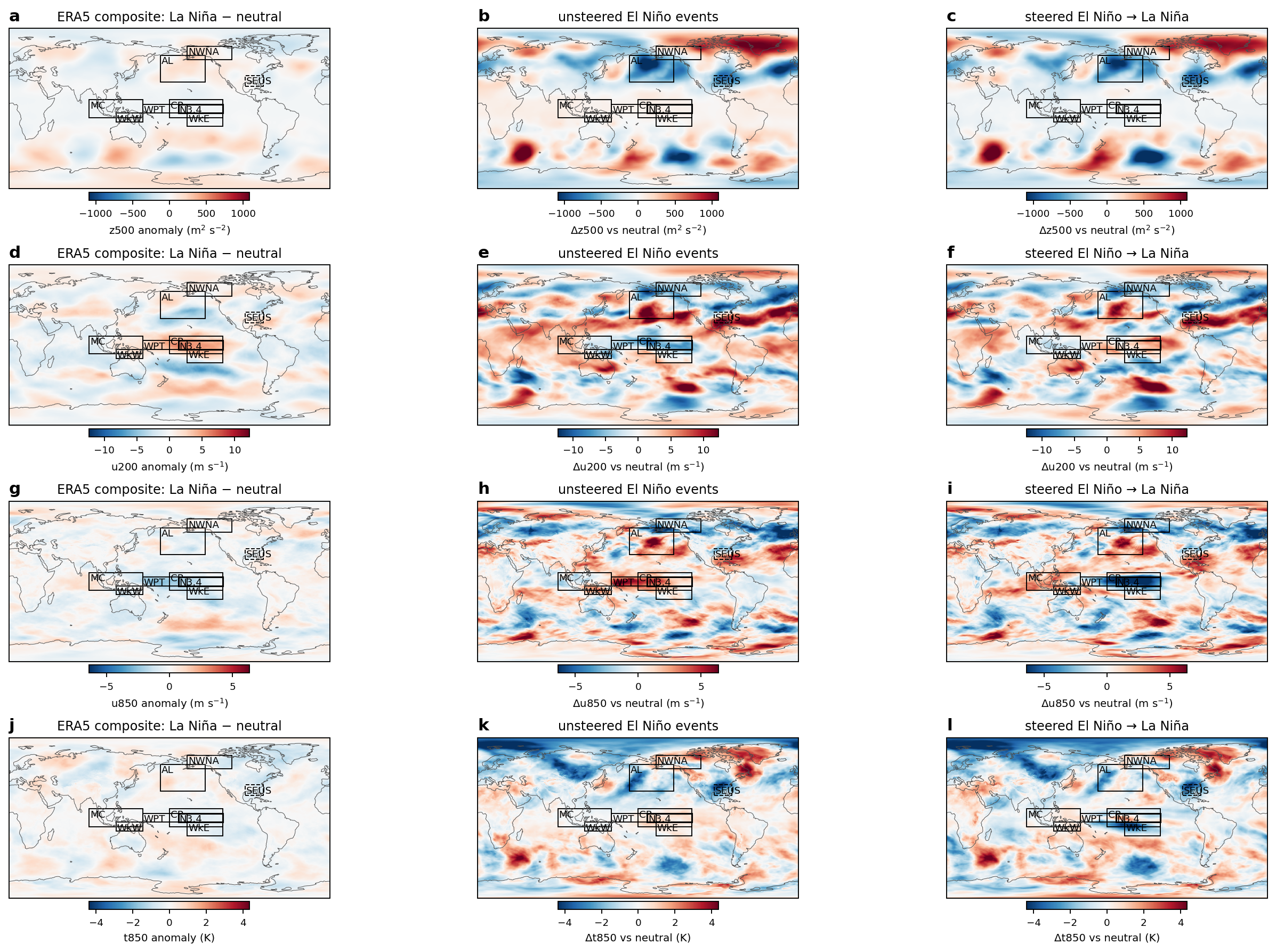}
\caption{\textbf{Global maps of atmospheric fields ($z_{500}$, $u_{200}$, $u_{850}$, $t_{850}$) for the phase reversal of the held-out El Ni\~no events.} Left column (\textbf{a}, \textbf{d}, \textbf{g}, \textbf{j}): ERA5 La Ni\~na-minus-neutral composite. Middle (\textbf{b}, \textbf{e}, \textbf{h}, \textbf{k}): the model's unsteered $T+120$\,h mean of the held-out El Ni\~no events ($n = 38$) minus its neutral-event mean. Right (\textbf{c}, \textbf{f}, \textbf{i}, \textbf{l}): the same events steered at dec$.2.0$ with $\lambda = -300$, referenced the same way. The three panels of a row share one symmetric colour range (99th percentile of the absolute values over the three fields); boxes mark the index regions of the sign test (Figure~\ref{fig:enso-teleconnection-maps}). Tropical-Pacific pattern correlation with the La Ni\~na composite, unsteered $\rightarrow$ steered: $z_{500}$ $-0.57 \rightarrow -0.30$, $u_{200}$ $-0.63 \rightarrow +0.33$, $u_{850}$ $-0.61 \rightarrow +0.51$, $t_{850}$ $-0.53 \rightarrow +0.33$; with the El Ni\~no composite: $+0.18$, $+0.50$, $+0.53$, $+0.57 \rightarrow -0.26$, $-0.38$, $-0.53$, $-0.35$. Sign counts as in Figure~\ref{fig:enso-reversal-maps}. Amplitudes of the composite and of the five-day forecast response are not comparable; the common range therefore shows where the forecast response exceeds the climatological anomaly. All values: Table~\ref{tab:enso-reversal-scores}.}
\label{fig:enso-reversal-maps-atmos}
\end{figure}

\begin{figure}[h!]
\centering
\includegraphics[width=\textwidth]{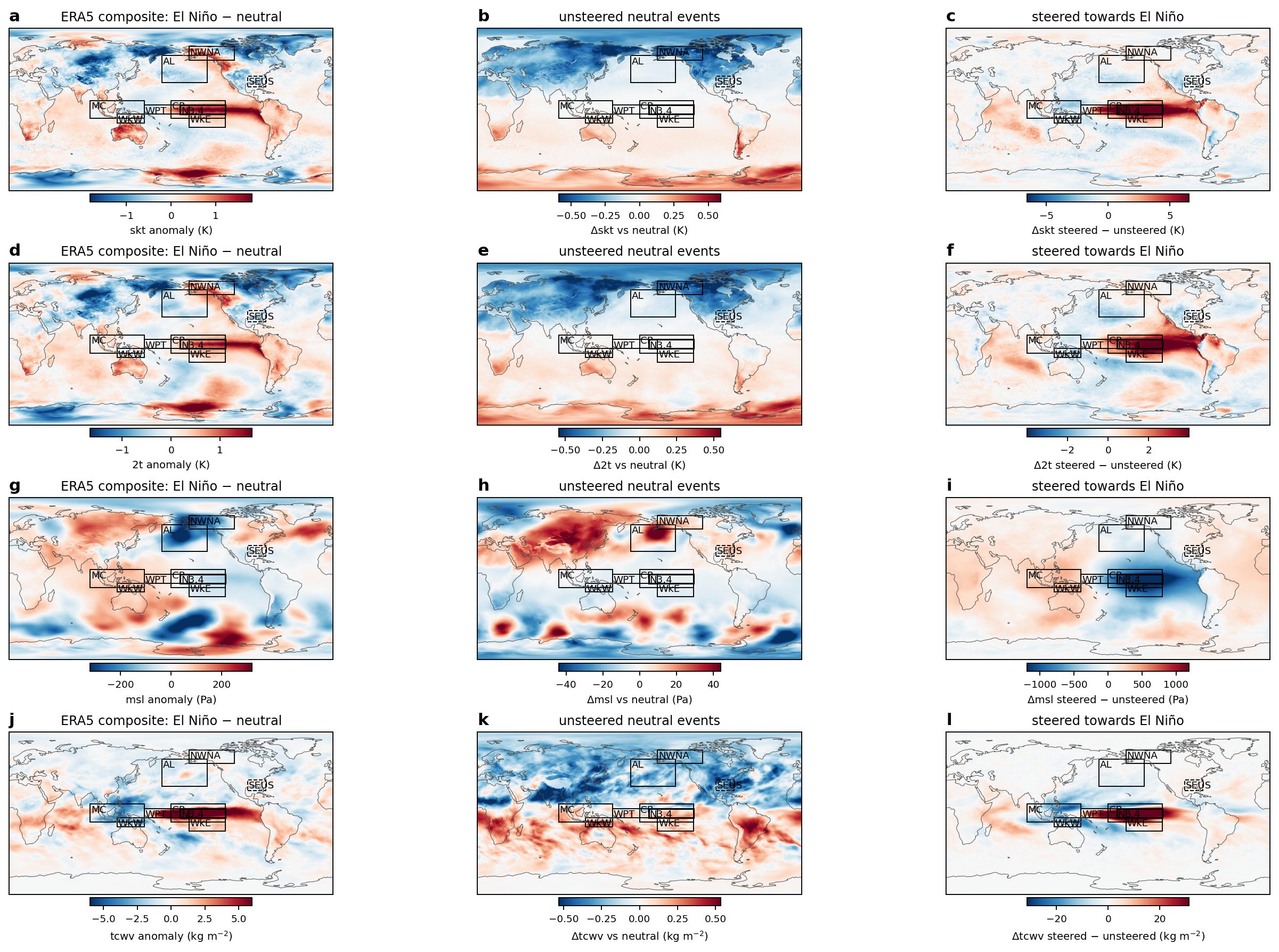}
\caption{\textbf{Global maps of surface variables (skt, 2t, msl, tcwv)for a neutral event pushed towards El Ni\~no.} Left column (\textbf{a}, \textbf{d}, \textbf{g}, \textbf{j}): ERA5 El Ni\~no-minus-neutral composite. Middle (\textbf{b}, \textbf{e}, \textbf{h}, \textbf{k}): the unsteered $T+120$\,h mean of the held-out neutral events ($n = 37$) as an anomaly against the season-matched neutral reference (the same events within $\pm 45$ days of year), i.e.\ the starting point before steering. Right (\textbf{c}, \textbf{f}, \textbf{i}, \textbf{l}): steered-minus-unsteered change at $T+120$\,h of the same events steered at dec$.2.0$ with $\lambda = +300$. Colour ranges are set per panel; boxes mark the index regions of the sign test (Figure~\ref{fig:enso-teleconnection-maps}). Pattern correlation of the change with the El Ni\~no composite over the tropical Pacific (in parentheses: with the La Ni\~na composite; over the globe): skt $+0.88$ ($-0.87$; $+0.56$), 2t $+0.87$ ($-0.84$; $+0.52$), msl $+0.91$ ($-0.87$; $+0.36$), tcwv $+0.90$ ($-0.56$; $+0.81$). Index regions with the canonical El Ni\~no sign (surface indices, identical for all rows): 6 of 6 tropical and 2 of 2 extratropical. The La Ni\~na push ($\lambda = -300$) and all values are in Table~\ref{tab:enso-reversal-scores}.}
\label{fig:enso-neutral-push}
\end{figure}

\begin{figure}[h!]
\centering
\includegraphics[width=\textwidth]{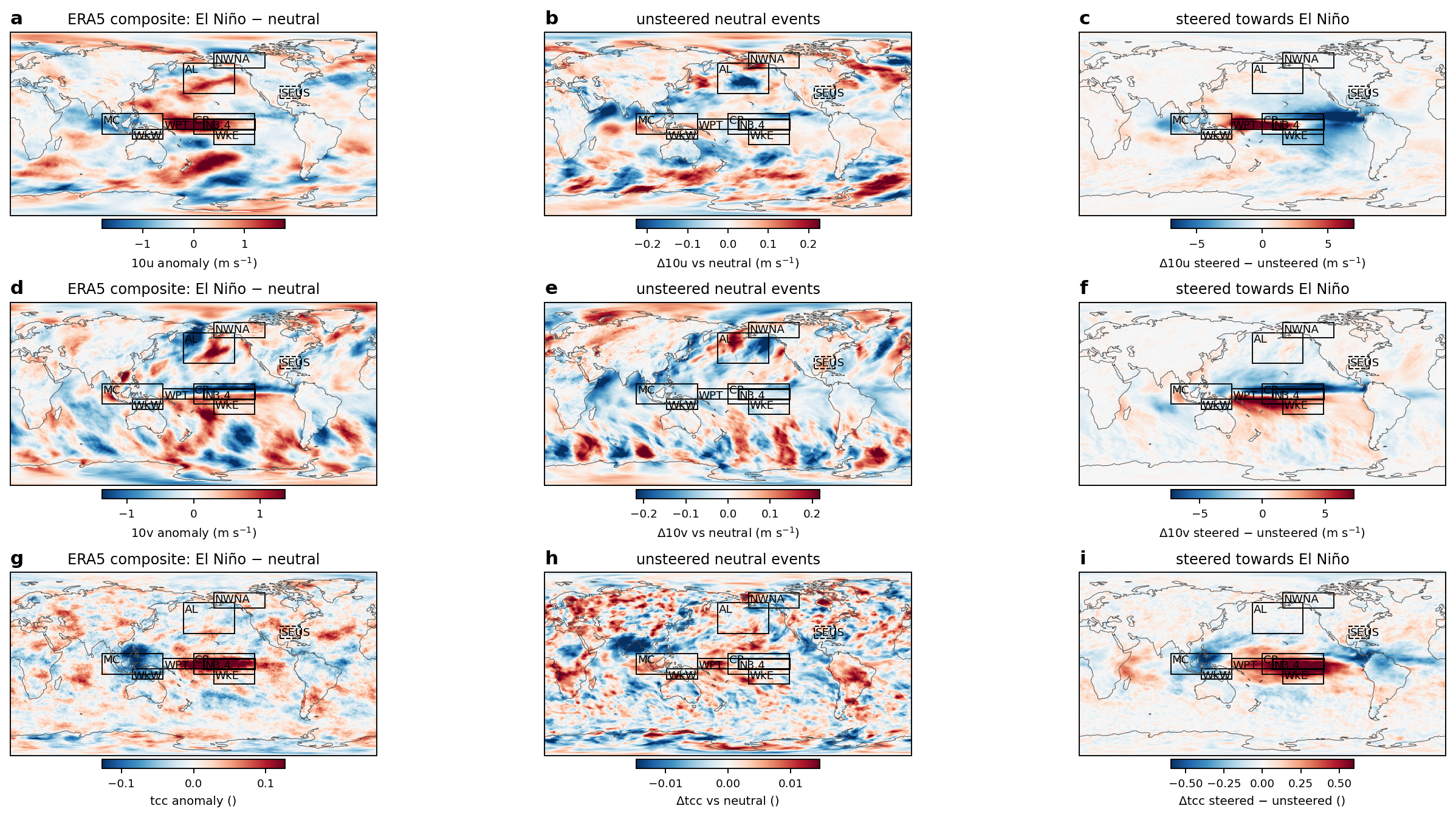}
\caption{\textbf{Global maps of surface variables (10u, 10v, tcc) of neutral events pushed towards El Ni\~no.} Left column (\textbf{a}, \textbf{d}, \textbf{g}): ERA5 El Ni\~no-minus-neutral composite. Middle (\textbf{b}, \textbf{e}, \textbf{h}): the unsteered $T+120$\,h mean of the held-out neutral events ($n = 37$) as an anomaly against the season-matched neutral reference (the same events within $\pm 45$ days of year), i.e.\ the starting point before steering. Right (\textbf{c}, \textbf{f}, \textbf{i}): steered-minus-unsteered change at $T+120$\,h of the same events steered at dec$.2.0$ with $\lambda = +300$. Colour ranges are set per panel; boxes mark the index regions of the sign test (Figure~\ref{fig:enso-teleconnection-maps}). Pattern correlation of the change with the El Ni\~no composite over the tropical Pacific (in parentheses: with the La Ni\~na composite; over the globe): 10u $+0.76$ ($-0.62$; $+0.45$), 10v $+0.86$ ($-0.56$; $+0.50$), tcc $+0.78$ ($-0.45$; $+0.59$). Sign counts as in Figure~\ref{fig:enso-neutral-push}. The La Ni\~na push ($\lambda = -300$) and all values are in Table~\ref{tab:enso-reversal-scores}.}
\label{fig:enso-neutral-push-wind_cloud}
\end{figure}

\begin{figure}[h!]
\centering
\includegraphics[width=\textwidth]{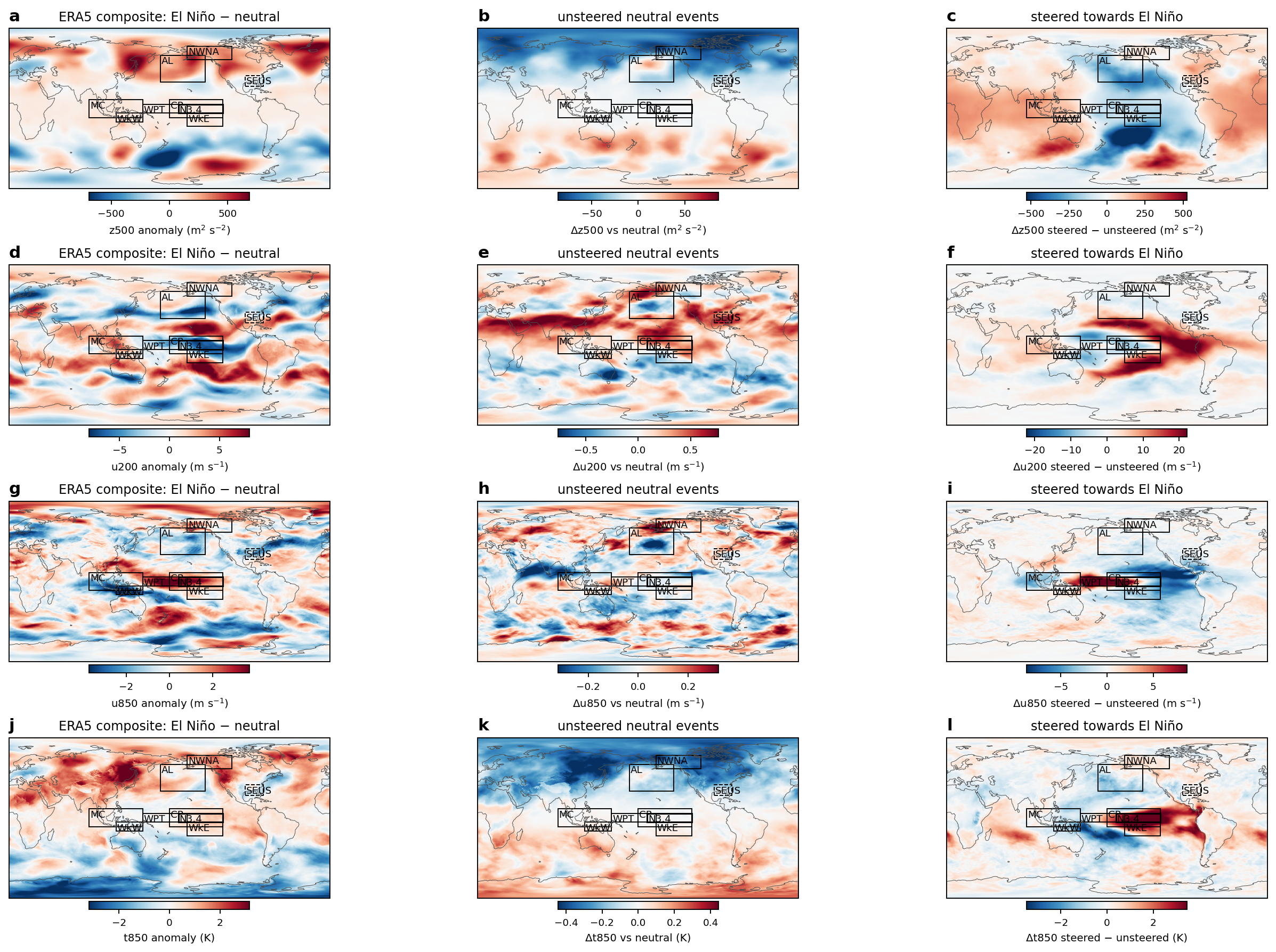}
\caption{\textbf{Neutral events pushed towards El Ni\~no, global maps, atmospheric fields ($z_{500}$, $u_{200}$, $u_{850}$, $t_{850}$).} Left column (\textbf{a}, \textbf{d}, \textbf{g}, \textbf{j}): ERA5 El Ni\~no-minus-neutral composite. Middle (\textbf{b}, \textbf{e}, \textbf{h}, \textbf{k}): the unsteered $T+120$\,h mean of the held-out neutral events ($n = 37$) as an anomaly against the season-matched neutral reference (the same events within $\pm 45$ days of year), i.e.\ the starting point before steering. Right (\textbf{c}, \textbf{f}, \textbf{i}, \textbf{l}): steered-minus-unsteered change at $T+120$\,h of the same events steered at dec$.2.0$ with $\lambda = +300$. Colour ranges are set per panel; boxes mark the index regions of the sign test (Figure~\ref{fig:enso-teleconnection-maps}). Pattern correlation of the change with the El Ni\~no composite over the tropical Pacific (in parentheses: with the La Ni\~na composite; over the globe): $z_{500}$ $+0.26$ ($-0.00$; $+0.21$), $u_{200}$ $+0.27$ ($-0.43$; $+0.30$), $u_{850}$ $+0.49$ ($-0.73$; $+0.31$), $t_{850}$ $+0.81$ ($-0.72$; $+0.17$). Sign counts as in Figure~\ref{fig:enso-neutral-push}. The La Ni\~na push ($\lambda = -300$) and all values are in Table~\ref{tab:enso-reversal-scores}.}
\label{fig:enso-neutral-push-atmos}
\end{figure}

The teleconnection test above scores the phase-consistent intervention on events of that phase. Two further experiments at dec$.2.0$ with $|\lambda| = 300$ use the same scoring against the ERA5 composite (Table~\ref{tab:enso-teleconnection-obs}) for all seven surface variables and four atmospheric fields ($z_{500}$, $u_{200}$, $u_{850}$, $t_{850}$). The first is focusing on \emph{Phase reversal}. The held-out El Ni\~no events ($n = 38$) are steered with $\lambda = -300$ and the La Ni\~na events ($n = 37$) with $\lambda = +300$, and the $T+120$\,h field of the steered forecast, referenced to the aurora's predicted neutral-event mean and compared with the composite of the \emph{opposite} phase (Figures~\ref{fig:enso-reversal-maps}--\ref{fig:enso-reversal-maps-atmos}). (ii) For the second we focus on the \emph{Neutral phase shift}. The neutral events ($n = 37$) are steered with $\lambda = +300$ or $-300$ and the steered-minus-unsteered change is compared with the El Ni\~no or La Ni\~na composite (Figures~\ref{fig:enso-neutral-push}--\ref{fig:enso-neutral-push-atmos}). Table~\ref{tab:enso-reversal-scores} lists the tropical-Pacific pattern correlations. Before steering, the El Ni\~no events project onto the El Ni\~no composite ($r = +0.83$ for skt) and anti-correlate with the La Ni\~na one ($-0.72$). After steering the same events match the La Ni\~na composite ($+0.88$) with the canonical sign in six of six tropical regions, and the La Ni\~na events reverse likewise ($-0.30 \rightarrow +0.89$). Pushing neutral events into either phase reproduces the respective composite for every surface variable (skt $+0.88$ / $+0.87$, tcwv $+0.90$ / $+0.78$, msl $+0.91$ / $+0.75$) with six of six tropical signs, and both extratropical regions for the El Ni\~no shift, one of two for the La Ni\~na shit. The atmospheric fields follow with lower correlations: the low-level zonal wind and 850\,hPa temperature respond with the right pattern ($u_{850}$ $+0.49$ / $+0.55$, $t_{850}$ $+0.81$ / $+0.36$ for the two pushes), whereas $z_{500}$ and $u_{200}$ reach only $0.24$--$0.69$ and are the weakest part of the response. Total cloud cover results in separate responses for the two directions, following the composite for the El Ni\~no shift ($+0.78$) but not for the La Ni\~na shift ($+0.04$), the one surface field for which the model's response is not antisymmetric in $\lambda$.

\begin{table}[t]
\centering
\small
\setlength{\tabcolsep}{4pt}
\resizebox{\textwidth}{!}{\begin{tabular}{lrrrrrrrrrrrcc}
\toprule
 & \multicolumn{11}{c}{pattern correlation with the target-phase composite, tropical Pacific} & \multicolumn{2}{c}{sign agreement} \\
\cmidrule(lr){2-12}\cmidrule(lr){13-14}
Experiment (dec$.2.0$, $|\lambda| = 300$) & skt & 2t & msl & tcwv & 10u & 10v & tcc & $z_{500}$ & $u_{200}$ & $u_{850}$ & $t_{850}$ & trop. & extratrop. \\
\midrule
El Ni\~no events before steering (vs La Ni\~na), $n{=}38$ & $-0.72$ & $-0.67$ & $-0.77$ & $-0.70$ & $-0.59$ & $-0.54$ & $-0.54$ & $-0.57$ & $-0.63$ & $-0.61$ & $-0.53$ & 0/6 & 1/2 \\
El Ni\~no $\rightarrow$ La Ni\~na ($\lambda = -300$) & $+0.88$ & $+0.87$ & $+0.74$ & $+0.75$ & $+0.68$ & $+0.59$ & $-0.01$ & $-0.30$ & $+0.33$ & $+0.51$ & $+0.33$ & 6/6 & 1/2 \\
La Ni\~na events before steering (vs El Ni\~no), $n{=}37$ & $-0.30$ & $-0.17$ & $-0.63$ & $+0.11$ & $-0.17$ & $+0.04$ & $-0.03$ & $-0.31$ & $-0.21$ & $-0.46$ & $-0.19$ & 1/6 & 1/2 \\
La Ni\~na $\rightarrow$ El Ni\~no ($\lambda = +300$) & $+0.89$ & $+0.89$ & $+0.90$ & $+0.90$ & $+0.74$ & $+0.86$ & $+0.81$ & $+0.24$ & $+0.34$ & $+0.42$ & $+0.70$ & 6/6 & 1/2 \\
\midrule
Neutral $\rightarrow$ El Ni\~no ($\lambda = +300$), $n{=}37$ & $+0.88$ & $+0.87$ & $+0.91$ & $+0.90$ & $+0.76$ & $+0.86$ & $+0.78$ & $+0.26$ & $+0.27$ & $+0.49$ & $+0.81$ & 6/6 & 2/2 \\
Neutral $\rightarrow$ La Ni\~na ($\lambda = -300$), $n{=}37$ & $+0.87$ & $+0.87$ & $+0.75$ & $+0.78$ & $+0.71$ & $+0.64$ & $+0.04$ & $+0.45$ & $+0.69$ & $+0.55$ & $+0.36$ & 6/6 & 1/2 \\
\bottomrule
\end{tabular}}
\caption{\textbf{Phase reversal and neutral shift scored against the observed ENSO composites.} $\cos\varphi$-weighted pattern correlation over the tropical Pacific ($20^\circ$S--$20^\circ$N, $120$--$280^\circ$E) between the model field at $T+120$\,h and the ERA5 phase-minus-neutral composite of the target phase, for the seven surface variables of Table~\ref{tab:enso-teleconnection-scores} and four atmospheric fields (500\,hPa geopotential, 200 and 850\,hPa zonal wind, 850\,hPa temperature). Reversal rows: the unsteered or steered mean of the events of one phase minus the aurora's predicted neutral-event mean ($\pm 45$ days of year, 74 neutral events), scored against the composite of the opposite phase. Neutral-shift rows use the steered minus unsteered change of the neutral events. Sign agreement as in Table~\ref{tab:enso-teleconnection-scores}.}
\label{tab:enso-reversal-scores}
\end{table}

\section{Wind Intervention Results and Evaluation Protocol}\label{app:wind-methods}

\begin{figure}[h!]
\centering
\includegraphics[width=0.95\linewidth]{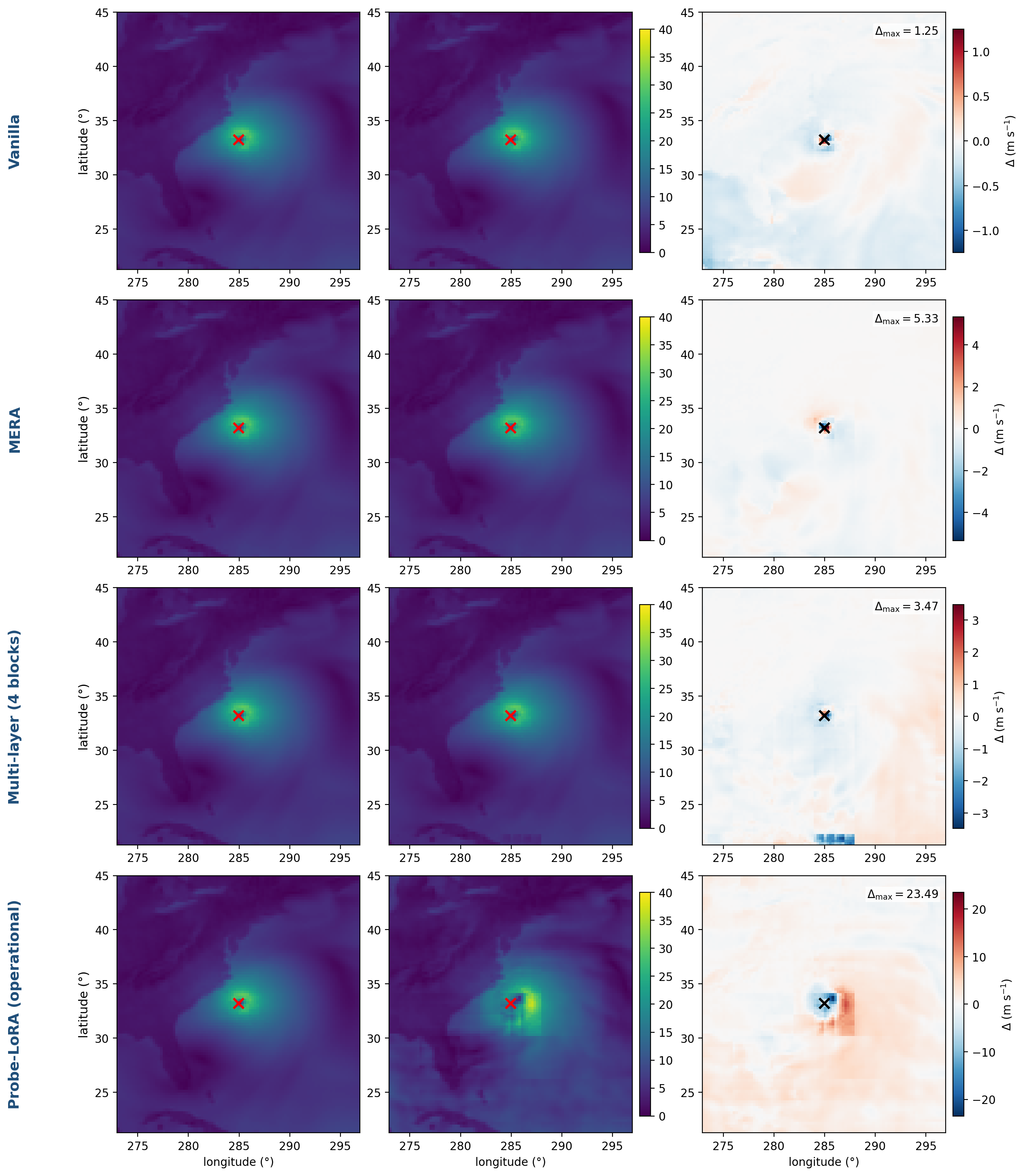}
\caption{\textbf{Cross-method surface-wind response} for Hurricane Florence (NA basin, initialised 2018-09-12 12\,UTC, $T+24\,\mathrm{h}$, vanilla $\lambda^\ast = 10^{3}$, MERA $\lambda^\ast = 10^{4}$, multi-layer: vanilla $\lambda^\ast$ over four blocks, Probe-LoRA: operational adapter, $\Delta_{\max} = 1.3$, $5.3$, $3.5$ and $23.5\,\mathrm{m\,s^{-1}}$). Rows display distinct interventions; columns show unsteered $|\mathbf{w}|$, steered $|\mathbf{w}|$, and the difference. Only Probe-LoRA generates a physically coherent, localized eyewall intensification.}
\label{fig:wind-crossmethod-appendix}
\end{figure}

In Table~\ref{tab:wind-methods} we report the paired-bootstrap skill $\skill = 1 - \mathrm{MAE}_{\text{steered}} / \mathrm{MAE}_{\text{unsteered}}$ across all six tropical-cyclone basins for the four interventions. Table~\ref{tab:wind-smoothness} reports the corresponding pixel-gradient field-smoothness ratios. Table~\ref{tab:wind-smoothness-full} extends the diagnostic to $T+120$\,h, to the 2\,m temperature and to the pattern correlation of the steered field with the HRES analysis inside the storm box: at their selected $\lambda^\ast$ the additive methods lower the wind-speed correlation by at most $0.02$ at $T+24$\,h and leave it unchanged within the bootstrap interval at $T+120$\,h, whereas Probe-LoRA, which sharpens the field by 30--40\,\%, reduces the smoothness by $0.03$ ($0.95 \rightarrow 0.91$) at $T+24$\,h and $0.02$ at $T+120$\,h. In both cases the loss is within the loss of correlation that the lead time results in ($0.95 \rightarrow 0.81$ for the unsteered forecast). Figure~\ref{fig:wind-crossmethod-appendix} shows examples acros all four interventions of the resulting $10\,\mathrm{m}$ wind-speed fields for Hurricane Florence.

\begin{table}[h]
\centering
\scriptsize
\setlength{\tabcolsep}{3pt}
\renewcommand{\arraystretch}{1.08}
\resizebox{\textwidth}{!}{%
\begin{tabular}{llccclcccl}
\toprule
 & & \multicolumn{4}{c}{$T+24$\,h ($n=60$ storm-steps)} & \multicolumn{4}{c}{$T+120$\,h ($n=38$)} \\
\cmidrule(lr){3-6}\cmidrule(lr){7-10}
Intervention & Field & grad.\ ratio box [95\,\% CI] & global & $r$ unst.\ $\rightarrow$ st. & $\Delta r$ [95\,\% CI] (degraded) & grad.\ ratio box [95\,\% CI] & global & $r$ unst.\ $\rightarrow$ st. & $\Delta r$ [95\,\% CI] (degraded) \\
\midrule
Vanilla & $|\mathbf{w}|$ & 1.04 \scriptsize[1.01,\,1.16] & 1.01 & 0.95 $\rightarrow$ 0.91 & $-$0.018 \scriptsize[$-$0.031,\,$-$0.011] (87\,\%) & 1.12 \scriptsize[1.06,\,1.24] & 1.04 & 0.81 $\rightarrow$ 0.72 & $-$0.006 \scriptsize[$-$0.040,\,$+$0.003] (58\,\%) \\
 & \texttt{10u} & 1.03 \scriptsize[1.02,\,1.16] & 1.01 & 0.96 $\rightarrow$ 0.94 & $-$0.007 \scriptsize[$-$0.021,\,$-$0.005] (82\,\%) & 1.11 \scriptsize[1.05,\,1.25] & 1.05 & 0.83 $\rightarrow$ 0.80 & $-$0.007 \scriptsize[$-$0.023,\,$+$0.001] (61\,\%) \\
 & \texttt{10v} & 1.05 \scriptsize[1.01,\,1.15] & 1.01 & 0.96 $\rightarrow$ 0.93 & $-$0.013 \scriptsize[$-$0.017,\,$-$0.010] (88\,\%) & 1.10 \scriptsize[1.08,\,1.23] & 1.05 & 0.83 $\rightarrow$ 0.79 & $-$0.007 \scriptsize[$-$0.032,\,$-$0.004] (71\,\%) \\
 & \texttt{msl} & 1.00 \scriptsize[0.99,\,1.10] & 1.00 & 0.99 $\rightarrow$ 0.97 & $-$0.008 \scriptsize[$-$0.012,\,$-$0.005] (95\,\%) & 1.03 \scriptsize[1.02,\,1.12] & 1.01 & 0.94 $\rightarrow$ 0.88 & $-$0.002 \scriptsize[$-$0.008,\,$+$0.002] (61\,\%) \\
 & \texttt{2t} & 1.05 \scriptsize[1.00,\,1.21] & 1.00 & 0.97 $\rightarrow$ 0.96 & $-$0.005 \scriptsize[$-$0.009,\,$-$0.004] (98\,\%) & 1.02 \scriptsize[1.00,\,1.12] & 1.02 & 0.96 $\rightarrow$ 0.95 & $-$0.004 \scriptsize[$-$0.013,\,$-$0.002] (87\,\%) \\
\addlinespace[3pt]
MERA & $|\mathbf{w}|$ & 1.00 \scriptsize[1.00,\,1.01] & 1.00 & 0.95 $\rightarrow$ 0.93 & $-$0.006 \scriptsize[$-$0.010,\,$-$0.004] (78\,\%) & 1.02 \scriptsize[1.01,\,1.04] & 1.03 & 0.81 $\rightarrow$ 0.79 & $+$0.000 \scriptsize[$-$0.000,\,$+$0.004] (39\,\%) \\
 & \texttt{10u} & 1.00 \scriptsize[1.00,\,1.01] & 1.00 & 0.96 $\rightarrow$ 0.95 & $-$0.003 \scriptsize[$-$0.005,\,$-$0.001] (73\,\%) & 1.02 \scriptsize[1.01,\,1.04] & 1.03 & 0.83 $\rightarrow$ 0.81 & $-$0.001 \scriptsize[$-$0.003,\,$+$0.000] (53\,\%) \\
 & \texttt{10v} & 1.00 \scriptsize[0.99,\,1.01] & 1.00 & 0.96 $\rightarrow$ 0.94 & $-$0.003 \scriptsize[$-$0.007,\,$-$0.002] (92\,\%) & 1.03 \scriptsize[1.01,\,1.04] & 1.03 & 0.83 $\rightarrow$ 0.82 & $-$0.000 \scriptsize[$-$0.003,\,$+$0.000] (58\,\%) \\
 & \texttt{msl} & 1.00 \scriptsize[0.99,\,1.00] & 1.00 & 0.99 $\rightarrow$ 0.98 & $-$0.002 \scriptsize[$-$0.004,\,$-$0.001] (73\,\%) & 1.00 \scriptsize[1.00,\,1.02] & 1.00 & 0.94 $\rightarrow$ 0.93 & $-$0.000 \scriptsize[$-$0.001,\,$+$0.000] (53\,\%) \\
 & \texttt{2t} & 1.00 \scriptsize[0.99,\,1.00] & 1.00 & 0.97 $\rightarrow$ 0.96 & $-$0.001 \scriptsize[$-$0.006,\,$-$0.001] (87\,\%) & 1.00 \scriptsize[1.00,\,1.01] & 1.01 & 0.96 $\rightarrow$ 0.95 & $-$0.001 \scriptsize[$-$0.002,\,$+$0.000] (58\,\%) \\
\addlinespace[3pt]
Multi-layer & $|\mathbf{w}|$ & 1.05 \scriptsize[1.02,\,1.17] & 1.01 & 0.95 $\rightarrow$ 0.91 & $-$0.011 \scriptsize[$-$0.031,\,$-$0.007] (88\,\%) & 1.09 \scriptsize[1.05,\,1.23] & 1.03 & 0.81 $\rightarrow$ 0.74 & $-$0.005 \scriptsize[$-$0.036,\,$+$0.003] (61\,\%) \\
 & \texttt{10u} & 1.03 \scriptsize[1.02,\,1.16] & 1.01 & 0.96 $\rightarrow$ 0.94 & $-$0.006 \scriptsize[$-$0.016,\,$-$0.003] (78\,\%) & 1.09 \scriptsize[1.03,\,1.25] & 1.03 & 0.83 $\rightarrow$ 0.81 & $-$0.003 \scriptsize[$-$0.019,\,$+$0.002] (58\,\%) \\
 & \texttt{10v} & 1.03 \scriptsize[1.02,\,1.15] & 1.01 & 0.96 $\rightarrow$ 0.93 & $-$0.009 \scriptsize[$-$0.014,\,$-$0.007] (90\,\%) & 1.09 \scriptsize[1.06,\,1.21] & 1.03 & 0.83 $\rightarrow$ 0.79 & $-$0.007 \scriptsize[$-$0.021,\,$-$0.003] (71\,\%) \\
 & \texttt{msl} & 1.00 \scriptsize[1.00,\,1.09] & 1.00 & 0.99 $\rightarrow$ 0.97 & $-$0.004 \scriptsize[$-$0.009,\,$-$0.003] (95\,\%) & 1.02 \scriptsize[1.01,\,1.13] & 1.01 & 0.94 $\rightarrow$ 0.89 & $-$0.001 \scriptsize[$-$0.008,\,$+$0.001] (55\,\%) \\
 & \texttt{2t} & 1.05 \scriptsize[1.00,\,1.18] & 1.00 & 0.97 $\rightarrow$ 0.96 & $-$0.004 \scriptsize[$-$0.007,\,$-$0.002] (92\,\%) & 1.03 \scriptsize[1.01,\,1.12] & 1.01 & 0.96 $\rightarrow$ 0.94 & $-$0.004 \scriptsize[$-$0.009,\,$-$0.002] (84\,\%) \\
\addlinespace[3pt]
Probe-LoRA (dec$.0.0$) & $|\mathbf{w}|$ & 1.30 \scriptsize[1.25,\,1.36] & 1.11 & 0.95 $\rightarrow$ 0.91 & $-$0.034 \scriptsize[$-$0.040,\,$-$0.023] (100\,\%) & 1.38 \scriptsize[1.30,\,1.48] & 1.16 & 0.81 $\rightarrow$ 0.74 & $-$0.024 \scriptsize[$-$0.044,\,$-$0.004] (68\,\%) \\
 & \texttt{10u} & 1.33 \scriptsize[1.26,\,1.39] & 1.12 & 0.96 $\rightarrow$ 0.94 & $-$0.019 \scriptsize[$-$0.027,\,$-$0.015] (93\,\%) & 1.40 \scriptsize[1.32,\,1.49] & 1.17 & 0.83 $\rightarrow$ 0.82 & $-$0.011 \scriptsize[$-$0.024,\,$-$0.009] (79\,\%) \\
 & \texttt{10v} & 1.32 \scriptsize[1.27,\,1.38] & 1.12 & 0.96 $\rightarrow$ 0.93 & $-$0.016 \scriptsize[$-$0.022,\,$-$0.013] (93\,\%) & 1.43 \scriptsize[1.34,\,1.51] & 1.16 & 0.83 $\rightarrow$ 0.82 & $-$0.009 \scriptsize[$-$0.023,\,$-$0.004] (76\,\%) \\
 & \texttt{msl} & 1.15 \scriptsize[1.11,\,1.24] & 1.03 & 0.99 $\rightarrow$ 0.97 & $-$0.009 \scriptsize[$-$0.010,\,$-$0.006] (93\,\%) & 1.11 \scriptsize[1.08,\,1.13] & 1.04 & 0.94 $\rightarrow$ 0.93 & $+$0.002 \scriptsize[$-$0.005,\,$+$0.006] (42\,\%) \\
 & \texttt{2t} & 1.14 \scriptsize[1.09,\,1.21] & 1.04 & 0.97 $\rightarrow$ 0.97 & $-$0.003 \scriptsize[$-$0.006,\,$-$0.002] (97\,\%) & 1.11 \scriptsize[1.05,\,1.14] & 1.05 & 0.96 $\rightarrow$ 0.96 & $-$0.005 \scriptsize[$-$0.008,\,$-$0.003] (89\,\%) \\
\addlinespace[3pt]
Probe-LoRA (enc$.0.5$) & $|\mathbf{w}|$ & 1.41 \scriptsize[1.33,\,1.53] & 1.23 & 0.95 $\rightarrow$ 0.92 & $-$0.018 \scriptsize[$-$0.023,\,$-$0.014] (97\,\%) & 1.43 \scriptsize[1.31,\,1.51] & 1.33 & 0.81 $\rightarrow$ 0.82 & $-$0.012 \scriptsize[$-$0.020,\,$-$0.001] (66\,\%) \\
 & \texttt{10u} & 1.43 \scriptsize[1.28,\,1.51] & 1.21 & 0.96 $\rightarrow$ 0.94 & $-$0.016 \scriptsize[$-$0.023,\,$-$0.010] (95\,\%) & 1.43 \scriptsize[1.21,\,1.58] & 1.31 & 0.83 $\rightarrow$ 0.81 & $-$0.009 \scriptsize[$-$0.020,\,$-$0.000] (66\,\%) \\
 & \texttt{10v} & 1.40 \scriptsize[1.34,\,1.47] & 1.22 & 0.96 $\rightarrow$ 0.94 & $-$0.010 \scriptsize[$-$0.015,\,$-$0.008] (92\,\%) & 1.41 \scriptsize[1.34,\,1.52] & 1.33 & 0.83 $\rightarrow$ 0.81 & $-$0.009 \scriptsize[$-$0.018,\,$-$0.001] (68\,\%) \\
 & \texttt{msl} & 1.30 \scriptsize[1.24,\,1.39] & 1.10 & 0.99 $\rightarrow$ 0.97 & $-$0.008 \scriptsize[$-$0.013,\,$-$0.005] (92\,\%) & 1.26 \scriptsize[1.16,\,1.38] & 1.11 & 0.94 $\rightarrow$ 0.94 & $-$0.002 \scriptsize[$-$0.007,\,$+$0.003] (53\,\%) \\
 & \texttt{2t} & 1.42 \scriptsize[1.21,\,1.72] & 1.14 & 0.97 $\rightarrow$ 0.95 & $-$0.013 \scriptsize[$-$0.020,\,$-$0.006] (97\,\%) & 1.31 \scriptsize[1.16,\,1.72] & 1.14 & 0.96 $\rightarrow$ 0.96 & $-$0.008 \scriptsize[$-$0.022,\,$-$0.003] (82\,\%) \\
\bottomrule
\end{tabular}}
\caption{\textbf{Field-smoothness and pattern-fidelity analysis for the wind interventions (Aurora~v1.0, held-out storms).} Values are medians over the test storm-steps (95\,\% storm-bootstrap CIs) across each intervention and surface field. Smoothness is the steered-to-unsteered ratio of mean one-pixel gradient magnitude inside a $15^\circ$ storm-centered box (``box'') and globally (``global'' with $1$ = unchanged gradients). Pattern fidelity is the cosine-weighted pattern correlation $r$ with ERA5 inside the box and its paired shift $\Delta r$ (share of steps with decreased $r$ in parentheses). The sample counts decrease at $T+120$\,h since tracks terminate. Each method uses the tuned hyperparameters shown at dec$.0.0$ and enc$.0.5$ (\ref{app:detailed-probes}); $T+24$\,h box ratios for $|\mathbf{w}|$, \texttt{10u}, \texttt{10v}, and \texttt{msl} correspond to Table~\ref{tab:wind-smoothness}.}
\label{tab:wind-smoothness-full}
\end{table}

\begin{table}[h]
\centering
\caption{Wind intervention skill per basin at each method's headline site. Probe-LoRA is the only intervention that avoids catastrophic degradation.}
\resizebox{\textwidth}{!}{
\begin{tabular}{llrrrrrrr}
\toprule
Lead & Intervention (dec$.0.0$) & EP & NA & NI & SI & SP & WP & Pooled [95\,\% CI] \\
\midrule
\multirow{7}{*}{$T{+}24$\,h}
 & Vanilla & $+0.16$ & $-0.07$ & $-0.08$ & $-0.06$ & $-0.09$ & $+0.10$ & $-0.00$ [$-0.06$, $+0.06$] \\
 & MERA & $-0.00$ & $-0.02$ & $-0.06$ & $-0.07$ & $-0.05$ & $-0.23$ & $-0.08$ [$-0.13$, $-0.04$] \\
 & Multi-layer & $+0.14$ & $-0.04$ & $-0.11$ & $-0.01$ & $-0.02$ & $+0.00$ & $+0.00$ [$-0.06$, $+0.07$] \\
 & Random direction (vanilla protocol, seed 0)$^{\S}$ & $-0.01$ & $-0.01$ & $-0.01$ & $-0.03$ & $+0.00$ & $-0.02$ & $-0.01$ [$-0.02$, $-0.00$] \\
 & Probe-LoRA (r8, $K{=}20$) & $+0.35$ & $+0.21$ & $+0.02$ & $+0.10$ & $+0.27$ & $+0.29$ & $+0.24$ [$+0.13$, $+0.34$] \\
 & $n$ storm-steps & 60 & 64 & 65 & 65 & 70 & 45 & 116 \\
\midrule
\multirow{7}{*}{$T{+}120$\,h}
 & Vanilla & $+0.15$ & $+0.05$ & $+0.06$ & $+0.04$ & $+0.01$ & $+0.04$ & $+0.03$ [$-0.05$, $+0.10$] \\
 & MERA & $+0.00$ & $+0.02$ & $+0.01$ & $+0.01$ & $+0.01$ & $-0.13$ & $-0.01$ [$-0.06$, $+0.01$] \\
 & Multi-layer & $+0.10$ & $+0.03$ & $+0.26$ & $+0.04$ & $+0.03$ & $-0.58$ & $+0.02$ [$-0.06$, $+0.09$] \\
 & Random direction (vanilla protocol, seed 0)$^{\S}$ & $-0.00$ & $+0.00$ & $+0.01$ & $-0.00$ & $+0.00$ & $-0.00$ & $+0.00$ [$-0.00$, $+0.00$] \\
 & Probe-LoRA (r8, $K{=}20$) & $+0.14$ & $+0.14$ & $+0.01$ & $+0.17$ & $+0.20$ & $+0.13$ & $+0.16$ [$+0.11$, $+0.24$] \\
 & $n$ storm-steps & 22 & 35 & 8 & 31 & 27 & 14 & 50 \\
\bottomrule
\end{tabular}}
\label{tab:wind-methods}
\end{table}

\begin{table}[h]
\centering
\begin{tabular}{lrrrr}
\toprule
Intervention (dec$.0.0$)            & $|\mathbf{w}|$ & \texttt{10u} & \texttt{10v} & \texttt{msl} \\
\midrule
Vanilla                             & $1.04$ & $1.03$ & $1.05$ & $1.00$ \\
MERA                                & $1.00$ & $1.00$ & $1.00$ & $1.00$ \\
Multi-layer                         & $1.05$ & $1.03$ & $1.03$ & $1.00$ \\
Probe-LoRA (dec$.0.0$)            & $1.30$ & $1.33$ & $1.32$ & $1.15$ \\
Probe-LoRA (enc$.0.5$) & $1.41$ & $1.43$ & $1.40$ & $1.30$ \\
\bottomrule
\end{tabular}
\caption{Wind field-smoothness Tier-3 gradient ratios at $T+24$\,h ($15^\circ$ storm box, median over the same 60 held-out storm-steps for all methods). Smoothness values $> 1.0$ indicate patch artifacts characteristic of transformer decoders.}
\label{tab:wind-smoothness}
\end{table}

\subsection{Additional results: random-direction control for the TC case}\label{app:wind-random-direction}
As for ENSO (Appendix~\ref{app:random-direction}), the vanilla protocol was repeated at dec$.0.0$ with a random unit vector (seed 0) replacing the probe direction. We use the same grid of $\lambda$ over both signs, the same tune-split selection of $\lambda^\ast$ per basin, and the same $K=20$ test rollouts under the storm-track mask. Similar to Case A, the random direction leaves the forecast storm peak unchanged (mean change $-0.1$\,m\,s$^{-1}$ at $T+24$\,h against $+1.0$\,m\,s$^{-1}$ for the probe direction, $S = -0.01$ [$-0.02$, $-0.00$] at $T+24$\,h and $+0.00$ at $T+120$\,h over all its scored storm-steps and basins as reported in Table~\ref{tab:wind-methods}). The small response to the probe direction, concentrated in EP and WP, is therefore a property of the moving storm peak.

\subsection{Model-version control: the TC peak-wind pipeline on Aurora v1.5}\label{app:wind-v1p5}
The two case studies run on different model versions (Case~A on Aurora~v1.5, Case~B on v1.0, Section~\ref{sec:methods}). Thus, differences in steering efficiency can in principle be attributed to the model architecture. To remove this confound we repeat the Case~B experiments on Aurora~v1.5. Across all backbone blocks we report differences but a similar behavior can be found (see  Table~\ref{tab:wind-v1p5-backbone blocks})
\begin{table}[h!]
\centering
\small
\setlength{\tabcolsep}{3.5pt}
\resizebox{\textwidth}{!}{%
\begin{tabular}{llccccccccc}
\toprule
 & & e$.0.0$ & e$.0.5$ & e$.1.0$ & e$.1.9$ & e$.2.0$ & e$.2.7$ & d$.0.0$ & d$.1.0$ & d$.2.0$ \\
\midrule
\multicolumn{11}{l}{\textit{Aurora~v1.5} (track-following probe, storm-grouped split; the d$.0.0$ column is the probe of Table~\ref{tab:wind-v1p5})} \\
held-out $r^2$ (squared Pearson) & NA & 0.28 & 0.27 & 0.22 & 0.14 & 0.24 & 0.18 & 0.14 & 0.00 & 0.23 \\
 & EP & 0.08 & 0.07 & 0.08 & 0.06 & 0.15 & 0.06 & 0.13 & 0.18 & 0.10 \\
RMSE (m\,s$^{-1}$) & NA & 4.90 & 4.86 & 4.96 & 4.95 & 5.00 & 4.88 & 4.87 & 5.76 & 4.56 \\
 & EP & 4.25 & 4.27 & 4.28 & 4.26 & 4.11 & 4.30 & 4.21 & 4.17 & 4.18 \\
non-zero coefficients & NA & 23,781 & 24,144 & 238 & 234 & 4,202 & 269 & 464 & 0 & 586 \\
 & EP & 45,284 & 34,851 & 13,941 & 267 & 223 & 587 & 247 & 10,180 & 822 \\
\midrule
\multicolumn{11}{l}{\textit{Aurora~v1.0} (the probes of Table~\ref{tab:wind-backbone blocks}, same two basins)} \\
held-out $r^2$ (squared Pearson) & NA & 0.37 & 0.31 & 0.37 & 0.28 & 0.26 & 0.33 & 0.31 & 0.36 & 0.30 \\
 & EP & 0.22 & 0.32 & 0.30 & 0.34 & 0.26 & 0.27 & 0.29 & 0.31 & 0.26 \\
RMSE (m\,s$^{-1}$) & NA & 4.10 & 4.40 & 4.23 & 4.45 & 4.55 & 4.30 & 4.37 & 4.59 & 4.35 \\
 & EP & 4.30 & 4.05 & 4.12 & 4.01 & 4.24 & 4.22 & 4.17 & 4.09 & 4.37 \\
non-zero coefficients & NA & 948 & 276 & 232 & 832 & 577 & 1,231 & 379 & 13,698 & 1,357 \\
 & EP & 259 & 267 & 490 & 469 & 359 & 201 & 228 & 435 & 20,805 \\
\bottomrule
\end{tabular}}
\caption{\textbf{Tropical-cyclone maximum sustained wind: linear-probe read-out per Aurora backbone block on Aurora~v1.5, next to v1.0 (NA and EP, held-out storms).} Sparse elastic-net probes on the track-following peak-wind target (Section~\ref{sec:data-model}) fitted per block on the storm-grouped split; held-out $r^2$ = squared Pearson correlation of prediction and target on the test storms, as in Table~\ref{tab:wind-v1p5}. RMSE of the mean predictor: NA 5.77 (v1.5), 5.81 (v1.0) / EP 4.42 (v1.5), 4.93 (v1.0)\,m\,s$^{-1}$; samples train / test: NA 762/339 (v1.5), 751/324 (v1.0) / EP 705/277 (v1.5), 704/286 (v1.0). Only the probes exist for the v1.5 blocks other than dec$.0.0$; no steering was run on them. The d$.1.0$ NA probe of v1.5 is the null probe (the elastic-net path zeroed every coefficient; RMSE equals the mean predictor). v1.5 blocks were fitted in the cloud container on three node types (H200: enc$.0.5$, dec$.0.0$; H200 node B: enc$.2.0$, enc$.2.7$; RTX~PRO~6000: enc$.0.0$, enc$.1.0$, enc$.1.9$, dec$.1.0$, dec$.2.0$); refits across node types move $R^2$ by up to $0.07$ (Methods), so per-block differences below that are not interpretable.}
\label{tab:wind-v1p5-backbone blocks}
\end{table}

for the two best-read basins, NA and EP: the same block (dec$.0.0$), the same track-following probe target and evaluation window (Section~\ref{sec:exp-data}), the same additive steering hook and the same probe-initialised adapter, with only the model weights and the input version changed (v1.5 ingests a later version of ERA5). Table~\ref{tab:wind-v1p5} lists the held-out numbers next to the v1.0 results.

\begin{table}[h]
\centering
\small
\resizebox{\textwidth}{!}{\begin{tabular}{lrrrr}
\toprule
 & \multicolumn{2}{c}{NA} & \multicolumn{2}{c}{EP} \\
\cmidrule(lr){2-3}\cmidrule(lr){4-5}
 & v1.0 & v1.5 & v1.0 & v1.5 \\
\midrule
\multicolumn{5}{l}{\textit{Linear probe (dec$.0.0$, track-following target)}} \\
held-out $r^2$ (squared Pearson correlation)     & $0.31$ & $0.14$ & $0.29$ & $0.13$ \\
RMSE (m\,s$^{-1}$)                               & 4.37 & 4.87 & 4.17 & 4.21 \\
RMSE of the mean predictor (m\,s$^{-1}$)         & 5.81 & 5.77 & 4.93 & 4.42 \\
samples, train / test                            & 751 / 324 & 762 / 339 & 704 / 286 & 705 / 277 \\
\midrule
\multicolumn{5}{l}{\textit{Vanilla activation steering at $\lambda^\ast$}} \\
$\lambda^\ast$                                   & $+10^{4}$ & $+10^{3}$ & $+10^{3}$ & $+10^{4}$ \\
skill $\skill$ ($n$)                             & $-0.07$ (51) & $-0.18$ (34) & $+0.16$ (58) & $-0.09$ (23) \\
mean change of the storm peak (m\,s$^{-1}$)      & $-0.6$ & $-1.9$ & $+2.7$ & $+9.8$ \\
\midrule
\multicolumn{5}{l}{\textit{Probe-LoRA}} \\
headline adapter: skill $\skill$ ($n$)           & $+0.38$ [$+0.32$, $+0.44$] (64) & $+0.27$ [$-0.01$, $+0.47$] (34) & $+0.33$ [$+0.18$, $+0.45$] (60) & $+0.13$ [$-0.30$, $+0.39$] (23) \\
headline adapter: mean change of the storm peak (m\,s$^{-1}$) & $+4.7$ & $+12.7$ & $+6.2$ & $+15.6$ \\
operational adapter: skill $\skill$              & $+0.21$ [$+0.15$, $+0.30$] & -- & $+0.35$ [$+0.26$, $+0.42$] & -- \\
unsteered MAE vs IBTrACS at the evaluated lead (m\,s$^{-1}$) & 9.5 & 10.4 & 10.3 & 11.9 \\
\bottomrule
\end{tabular}}
\caption{\textbf{Aurora~v1.0 versus v1.5 on the TC peak-wind task (dec$.0.0$, NA and EP, held-out).}
Sparse elastic-net probes target track-following maximum winds (reference: mean-predictor RMSE). Vanilla steering evaluates forecast skill $\skill = 1-\mathrm{MAE}_\text{steered}/\mathrm{MAE}_\text{unsteered}$ against IBTrACS under the storm-track mask at tuned $\lambda^\ast$ ($n$: scored storm-steps). Headline Probe-LoRA adapters (v1.0: rank~2, $K=1$, 30 epochs; v1.5: rank~2, $K=1$, 30 epochs, learning rate $10^{-3}$) are probe-initialized and trained against IBTrACS; the operational v1.0 adapter (rank~8, $K=20$) has no v1.5 counterpart. Evaluated on held-out test splits at $T+24$\,h (v1.0, 95\% storm-bootstrap CIs in brackets) and $T+30$\,h (v1.5).}
\label{tab:wind-v1p5}
\end{table}

First, we find that the probe-initialised adapter raises the forecast storm peak and keeps a positive skill on both versions ($+0.27$ and $+0.13$ on v1.5 against $+0.38$ and $+0.33$ on v1.0), although the v1.5 adapter, trained with the shorter $K=1$ recipe, overshoots the peak ($+12.7$ and $+15.6$\,m\,s$^{-1}$ against $+4.7$ and $+6.2$) and its bootstrap intervals include zero on the smaller v1.5 samples. Second, the linear readout is weaker on v1.5 ($r^2$ of $0.14$ and $0.13$ against $0.31$ and $0.29$) at comparable sample sizes and comparable difficulty of the event sets (mean-predictor RMSE $5.8$ against $5.8$\,m\,s$^{-1}$ in NA, $4.4$ against $4.9$ in EP). Third, additive steering at the tuned $\lambda^\ast$ does not improve the forecast on either version: on v1.5 it degrades the skill in both basins ($-0.18$ and $-0.09$), and in EP, the one basin where it helps on v1.0 ($+0.16$), it raises the v1.5 storm peak by $9.8$\,m\,s$^{-1}$ without reducing the error. Thus, we argue that the version repeat supports that our findings hold independent of the model version.

In addition, we tested whether for both architectures we see the same mismatch between the relevant wind region and the probe identified neurons. To this end we compare the neurons which contribute highly to the maximum sustained wind prediction (strong gradient with respect to the wind prediction) with the neurons identified by the linear probe. Table~\ref{tab:wind-disconnect-backbone blocks} shows the results across all backbone blocks (NA and EP basin) and both architecture and confirms, that for neither architecture we are able to identify the relevant neurons with the probe.

\begin{table}[h]
\centering
\small
\resizebox{\textwidth}{!}{%
\begin{tabular}{llrrrrrrrrrr}
\toprule
 & & \multicolumn{5}{c}{Aurora 1.0} & \multicolumn{5}{c}{Aurora 1.5} \\
\cmidrule(lr){3-7} \cmidrule(lr){8-12}
block & basin & $n_{\neq 0}$ & shared & median rank & in top 1\,\% & mass & $n_{\neq 0}$ & shared & median rank & in top 1\,\% & mass \\
\midrule
e.0.0 & NA & 954 & 0 (0.0069) & 42\,\% & 3.7\,\% & 1.7e-5 (7.2e-6) & 24911 & 9 (4.7) & 25\,\% & 9.7\,\% & 9.0e-4 (1.9e-4) \\
 & EP & 259 & 0 (0.00051) & 41\,\% & 1.2\,\% & 2.3e-6 (2.0e-6) & 48486 & 5 (18) & 35\,\% & 0.9\,\% & 3.0e-4 (3.7e-4) \\
e.0.5 & NA & 276 & 0 (0.00057) & 36\,\% & 7.6\,\% & 1.4e-5 (2.1e-6) & 25198 & 0 (4.8) & 26\,\% & 7.1\,\% & 6.3e-4 (1.9e-4) \\
 & EP & 267 & 0 (0.00054) & 33\,\% & 1.9\,\% & 4.0e-6 (2.0e-6) & 37135 & 2 (10) & 35\,\% & 0.7\,\% & 2.1e-4 (2.8e-4) \\
e.1.0 & NA & 233 & 0 (0.00082) & 43\,\% & 7.7\,\% & 2.1e-5 (3.5e-6) & 238 & 0 (0.00085) & 31\,\% & 7.6\,\% & 1.9e-5 (3.6e-6) \\
 & EP & 491 & 0 (0.0036) & 35\,\% & 1.0\,\% & 8.4e-6 (7.4e-6) & 14347 & 1 (3.1) & 38\,\% & 1.2\,\% & 2.1e-4 (2.2e-4) \\
e.1.9 & NA & 834 & 0 (0.01) & 56\,\% & 3.1\,\% & 3.3e-5 (1.3e-5) & 235 & 0 (0.00083) & 36\,\% & 4.7\,\% & 9.1e-6 (3.5e-6) \\
 & EP & 469 & 0 (0.0033) & 47\,\% & 2.6\,\% & 7.8e-6 (7.1e-6) & 267 & 0 (0.0011) & 38\,\% & 2.2\,\% & 4.5e-6 (4.0e-6) \\
e.2.0 & NA & 577 & 0 (0.01) & 53\,\% & 3.5\,\% & 3.3e-5 (1.7e-5) & 4239 & 4 (0.54) & 23\,\% & 6.0\,\% & 6.3e-4 (1.3e-4) \\
 & EP & 359 & 0 (0.0039) & 48\,\% & 1.4\,\% & 1.2e-5 (1.1e-5) & 223 & 0 (0.0015) & 36\,\% & 1.3\,\% & 6.6e-6 (6.7e-6) \\
e.2.7 & NA & 1284 & 0 (0.05) & 55\,\% & 2.4\,\% & 6.1e-5 (3.9e-5) & 269 & 0 (0.0022) & 36\,\% & 4.1\,\% & 3.9e-5 (8.1e-6) \\
 & EP & 201 & 0 (0.0012) & 35\,\% & 3.0\,\% & 2.7e-5 (6.1e-6) & 588 & 0 (0.01) & 47\,\% & 2.0\,\% & 2.2e-5 (1.8e-5) \\
d.0.0 & NA & 380 & 0 (0.0044) & 47\,\% & 3.2\,\% & 1.8e-5 (1.1e-5) & 465 & 0 (0.0065) & 41\,\% & 2.6\,\% & 3.7e-5 (1.4e-5) \\
 & EP & 228 & 0 (0.0016) & 42\,\% & 4.8\,\% & 1.6e-5 (6.9e-6) & 247 & 0 (0.0018) & 35\,\% & 0.4\,\% & 4.4e-6 (7.4e-6) \\
d.1.0 & NA & 14030 & 3 (3) & 31\,\% & 7.7\,\% & 6.0e-4 (2.1e-4) & \multicolumn{5}{c}{null probe (no non-zero coefficient)} \\
 & EP & 435 & 0 (0.0029) & 33\,\% & 1.4\,\% & 1.7e-6 (6.6e-6) & 10381 & 1 (1.6) & 39\,\% & 0.6\,\% & 9.1e-5 (1.6e-4) \\
d.2.0 & NA & 1361 & 0 (0.014) & 31\,\% & 6.5\,\% & 4.8e-6 (1.0e-5) & 589 & 0 (0.0026) & 42\,\% & 1.9\,\% & 1.4e-7 (4.4e-6) \\
 & EP & 21558 & 7 (3.5) & 45\,\% & 1.1\,\% & 3.4e-4 (1.6e-4) & 823 & 0 (0.0051) & 51\,\% & 0.6\,\% & 7.7e-9 (6.2e-6) \\
\bottomrule
\end{tabular}}
\caption{\textbf{TC peak-wind Gradient-vs-Probe overlap per backbone block (Aurora 1.0 vs.\ 1.5).} For each block and basin, active neurons of the track-following sparse probe ($n_{\neq 0}$) are compared against the T+6\,h track-mask peak-wind gradient $|\partial V^{\mathrm{TC}}_{\max}/\partial\mathbf{h}|$ on two held-out storms (NA: Michael, 2018-10-09; EP: Douglas, 2020-07-26). Shared denotes the overlap between the $n_{\neq 0}$ probe neurons and the top-$n_{\neq 0}$ gradient neurons (random baseline $n_{\neq 0}^2/D$ in parentheses), median rank is the probe neurons' median gradient percentile (50\,\% random), in top 1\,\% is the fraction within the top 1\,\% of gradients, and mass is the share of total gradient magnitude captured by the probe (random baseline $n_{\neq 0}/D$ in parentheses). Inputs are HRES-T0 initialised at 12\,UTC (valid 18\,UTC) for Aurora 1.0 and 18\,UTC (valid 00\,UTC\,+1\,d) for Aurora 1.5 (evaluated in bfloat16).}
\label{tab:wind-disconnect-backbone blocks}
\end{table}

\subsection{Probe-LoRA against a parameter-matched standard LoRA}\label{app:lora-controls}
In this work we construct a Probe-LoRA intervention. In contrast to a standard low-rank adapter the factor $A$ is initialised from the top-$r$ directions of the probe weight vector (Section~\ref{sec:data-model}) and trained with the track-following peak-wind loss against IBTrACS (Section~\ref{sec:exp-data}). To isolate the value of the probe direction we trained the identical adapter with the identical loss, data, rank, learning rate and schedule, but with a random Gaussian $A$ and zero $B$ (the standard LoRA initialisation), for both versions of Probe-LoRA (a rank~2, $K=1$ training, 30 epochs, 20 dates configuration and the rank~8, $K=20$ arg-max loss, 5 epochs, 30 dates configuration). Both controls are parameter-matched to their Probe-LoRA counterpart ($2\,048$ and $8\,192$ trainable parameters at dec$.0.0$). All adapters are evaluated with the storm-track scorer on the held-out storms at $T+24$\,h and $T+120$\,h (Table~\ref{tab:lora-controls}). The results indicate that both version result in similar intervention results with an advantage in convergence rate for Probe-LoRA. 
\begin{table}[h!]
\centering
\small
\setlength{\tabcolsep}{4pt}
\resizebox{\textwidth}{!}{%
\begin{tabular}{lccccccccc}
\toprule
Adapter & lead & EP & NA & NI & SI & SP & WP & pooled $\skill$ [95\,\% CI] & $\overline{\Delta V}$ (m\,s$^{-1}$) \\
\midrule
Probe-LoRA, headline (dec$.0.0$) & $T+24$\,h & $+0.33$ & $+0.38$ & $+0.01$ & $+0.31$ & $+0.11$ & $+0.34$ & $+0.25$ [$+0.19$, $+0.31$] & $+3.1$ \\
 & $T+120$\,h & $+0.08$ & $+0.11$ & $-0.02$ & $+0.11$ & $-0.00$ & $+0.05$ & $+0.07$ [$+0.04$, $+0.10$] & $+0.9$ \\
\addlinespace
Standard LoRA, headline (dec$.0.0$, random init) & $T+24$\,h & $+0.33$ & $+0.39$ & $+0.07$ & $+0.27$ & $+0.10$ & $+0.31$ & $+0.25$ [$+0.20$, $+0.30$] & $+3.1$ \\
 & $T+120$\,h & $+0.06$ & $+0.11$ & $+0.02$ & $+0.10$ & $-0.01$ & $+0.03$ & $+0.06$ [$+0.04$, $+0.09$] & $+0.8$ \\
\addlinespace
Probe-LoRA, operational (dec$.0.0$) & $T+24$\,h & $+0.35$ & $+0.21$ & $+0.02$ & $+0.10$ & $+0.27$ & $+0.29$ & $+0.21$ [$+0.16$, $+0.26$] & $+3.0$ \\
 & $T+120$\,h & $+0.14$ & $+0.14$ & $+0.01$ & $+0.17$ & $+0.20$ & $+0.13$ & $+0.15$ [$+0.12$, $+0.18$] & $+2.0$ \\
\addlinespace
Standard LoRA, operational (dec$.0.0$, random init) & $T+24$\,h & $+0.42$ & $+0.34$ & $+0.04$ & $+0.15$ & $+0.24$ & $+0.44$ & $+0.27$ [$+0.21$, $+0.34$] & $+3.9$ \\
 & $T+120$\,h & $+0.19$ & $+0.37$ & $+0.10$ & $+0.21$ & $+0.18$ & $+0.12$ & $+0.23$ [$+0.18$, $+0.29$] & $+3.1$ \\
\addlinespace
Probe-LoRA, headline (enc$.0.5$) & $T+24$\,h & $+0.36$ & $+0.47$ & $+0.11$ & $+0.25$ & $+0.10$ & $+0.37$ & $+0.28$ [$+0.23$, $+0.34$] & $+3.9$ \\
 & $T+120$\,h & $+0.15$ & $+0.20$ & $-0.00$ & $+0.12$ & $+0.02$ & $+0.11$ & $+0.12$ [$+0.09$, $+0.16$] & $+1.6$ \\
\addlinespace
Probe-LoRA, operational (enc$.0.5$) & $T+24$\,h & $+0.38$ & $+0.48$ & $+0.21$ & $+0.10$ & $+0.23$ & $+0.39$ & $+0.31$ [$+0.26$, $+0.36$] & $+4.1$ \\
 & $T+120$\,h & $+0.33$ & $+0.26$ & $+0.14$ & $+0.07$ & $+0.14$ & $+0.16$ & $+0.20$ [$+0.16$, $+0.25$] & $+2.7$ \\
\addlinespace
Aurora LoRA, headline (dec$.0.0$ block, 98k) & $T+24$\,h & $+0.23$ & $+0.39$ & $+0.03$ & $+0.28$ & $+0.19$ & $+0.31$ & $+0.24$ [$+0.20$, $+0.28$] & $+2.5$ \\
 & $T+120$\,h & $+0.03$ & $+0.07$ & $-0.02$ & $+0.07$ & $+0.01$ & $+0.03$ & $+0.04$ [$+0.03$, $+0.06$] & $+0.6$ \\
\addlinespace
Aurora LoRA, headline (all 48 blocks, 2.85M) & $T+24$\,h & $+0.29$ & $+0.44$ & $+0.09$ & $+0.20$ & $+0.16$ & $+0.42$ & $+0.27$ [$+0.22$, $+0.32$] & $+3.2$ \\
 & $T+120$\,h & $+0.13$ & $+0.23$ & $+0.13$ & $+0.09$ & $+0.10$ & $+0.13$ & $+0.15$ [$+0.12$, $+0.19$] & $+2.0$ \\
\addlinespace
Aurora LoRA, operational (all 48 blocks, 2.85M) & $T+24$\,h & $+0.41$ & $+0.34$ & $+0.02$ & $+0.06$ & $+0.19$ & $+0.35$ & $+0.24$ [$+0.17$, $+0.31$] & $+4.3$ \\
 & $T+120$\,h & $+0.40$ & $+0.46$ & $+0.13$ & $+0.12$ & $+0.21$ & $+0.16$ & $+0.29$ [$+0.23$, $+0.38$] & $+4.5$ \\
\bottomrule
\end{tabular}
}
\caption{\textbf{Probe-initialized, random, and native adapters for TC maximum sustained wind (Aurora~v1.0, held-out storms).}
Forecast skill against IBTrACS under the storm-track mask and mean peak-wind shift ($\overline{\Delta V}$) per basin and pooled (95\% storm-bootstrap CIs). Standard LoRA provides a parameter-matched control with random $A$ and zero $B$ (2,048 weights headline, 8,192 operational at dec$.0.0$). enc$.0.5$ denotes Probe-LoRA at the first encoder block (\ref{app:detailed-probes}). Aurora LoRA evaluates native rank-8 attention-projection updates trained with identical data and loss, applied either locally at dec$.0.0$ (98k weights) or across all 48 backbone blocks (2.85M weights).}
\label{tab:lora-controls}
\end{table}

\begin{figure}[h!]
\centering
\includegraphics[width=0.95\textwidth]{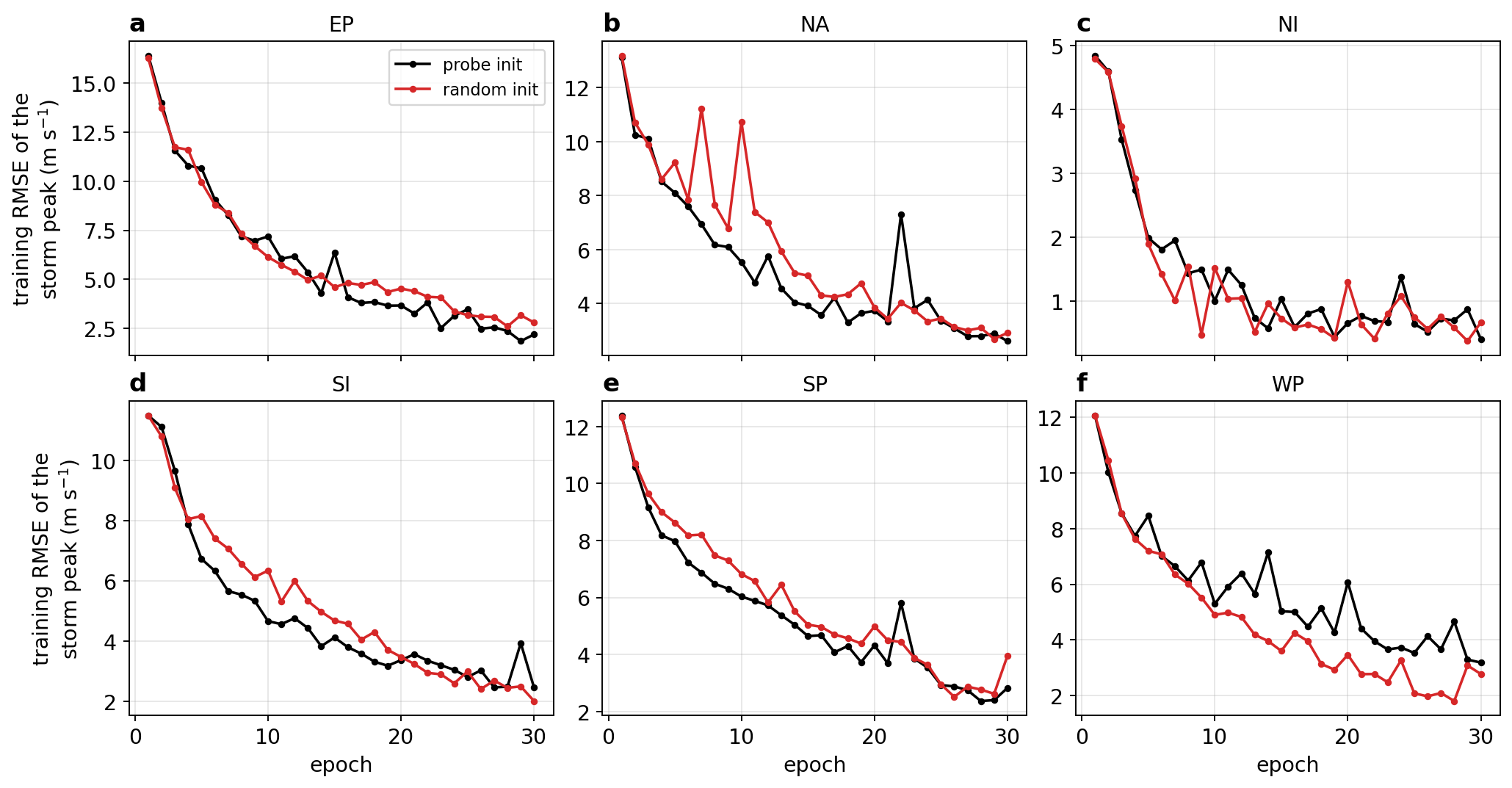}
\caption{\textbf{Training convergence of the probe-initialised and the randomly initialised LoRA.} Training RMSE of the forecast storm peak against IBTrACS at the $K=1$ step, per epoch and basin (rank~2, 20 training dates, learning rate $10^{-3}$). Black: probe initialisation; red: random $A$, zero $B$.}
\label{fig:lora-convergence}
\end{figure}

In the last three rows of Table~\ref{tab:lora-controls} we also compare our LoRA to Aurora's own LoRA, a rank-8 low-rank updates of the attention projections that the model uses for roll-out fine-tuning. We tained the finetuning version, starting from their published initialisation with the same track-following loss, data and schedule as the headline and operational procedures. Restricted to the dec$.0.0$ block (98\,k trainable weights, 48 times the headline Probe-LoRA) the native adapter reaches the headline skill at $T+24$\,h ($+0.24$ [$+0.20$, $+0.28$] against $+0.25$) but less at $T+120$\,h ($+0.04$ against $+0.07$). Released on all 48 backbone blocks ($2.85$\,M weights, about 1\,400 times the headline and 350 times the operational Probe-LoRA). However, the ordering is expected due to the capacity, since a whole-network adapter removes more of the bias at long lead than a rank-2 or rank-8 update of one block, at a cost of three orders of magnitude more trainable weights and without the localisation that makes the single-block adapter understandable. The full low-rank fine-tune provides a ceiling for LoRA-based bias correction using IBTracs data, which the $2$--$8$\,k-parameter interventions at $T+24$\,h recover most of.

\subsection{Fine-tuning the adapter on satellite wind fields}\label{app:sar-finetune}
The SAR comparison of Section~\ref{sec:wind-caseB} showed that Probe-LoRA trained on a scalar peak-wind target corrects the extremum but affects the wind field in comparison to observed fields. To assess potential limits of a scalar target Probe-Lora we assess whether SAR fields as targets improve the predicted field structure. To this end, we initialised from the rank-2 Probe-LoRA of each basin, we continued training with a loss on the wind-speed field $|\mathbf{w}|$ inside the storm box against the SAR observation, using the SAR events of the training storms of all basins jointly (40 hits per epoch, five epochs, learning rate $10^{-5}$), and evaluated the result following the SAR evaluation procedure above. We test on the IBTrACS peak-wind skill at $T+24$\,h on the held-out storms (accepted if $\Delta\skill \geq 0$, tolerated down to $-0.02$) and assessed the SAR anomaly-correlation on the held-out events.

We find only small improvements of Probe-LoRA when fine-tuning with the SAR events. The training loss fell by about one per cent over the five epochs. Accordingly, ll test results change within noise (Table~\ref{tab:sar-finetune}), and the predicted field remain indistinguishable from that of the scalar Probe-LoRA with median anomaly correlation $0.49$ [$0.44$, $0.57$] against $0.50$ [$0.44$, $0.57$], 87\,\% against 88\,\% of hits with a reduced peak error, peak MAE $12.0 \rightarrow 8.8$ against $12.0 \rightarrow 8.7$\,m\,s$^{-1}$ ($n = 121$ hits). Nonetheless, since the SAR objective is limited in training set size due to data scarcity, we conclude that reduction of fine-scale artifacts might be achieved by  a substantially larger SAR training set and larger learning rate.

\begin{table}[h!]
\centering
\begin{tabular}{lcccc}
\toprule
Basin & $n$ dates & $\skill$ headline & $\skill$ SAR-tuned & $\Delta\skill$ [95\,\% CI] \\
\midrule
EP & 88 & $+0.150$ & $+0.155$ & $+0.005$ [$-0.010$, $+0.023$] \\
NA & 85 & $+0.140$ & $+0.147$ & $+0.007$ [$-0.006$, $+0.021$] \\
NI & 87 & $-0.012$ & $-0.002$ & $+0.010$ [$+0.002$, $+0.022$] \\
SI & 88 & $+0.135$ & $+0.125$ & $-0.010$ [$-0.018$, $-0.003$] \\
SP & 87 & $+0.037$ & $+0.040$ & $+0.003$ [$-0.003$, $+0.011$] \\
WP & 86 & $+0.083$ & $+0.078$ & $-0.005$ [$-0.019$, $+0.003$] \\
\bottomrule
\end{tabular}
\caption{\textbf{Results for the SAR-tuned adapter.} Peak-wind skill against IBTrACS at $T+24$\,h ($K=4$ roll-out) on the held-out test dates of each basin for the headline adapter and the same adapter after SAR fine-tuning; $\Delta\skill$ with a 95\,\% paired date-bootstrap interval (2\,000 resamples). All basins are accepted ($\Delta\skill \geq 0$) or tolerated ($\Delta\skill \geq -0.02$).}
\label{tab:sar-finetune}
\end{table}
\begin{table}[h!!]
\centering
\small
\renewcommand{\arraystretch}{1.1}
\setlength{\tabcolsep}{5pt}

\raggedright
\textbf{a) Tropical cyclone peak 10\,m wind forecast skill ($S$)}\\[2pt]
\centering
\resizebox{\textwidth}{!}{\begin{tabular}{l ccccccc}
\toprule
Basin & Unsteered MAE & Bias Offset & MOS & Emp.\ QM & Weibull QM & Probe-LoRA & LoRA $-$ MOS \\
      & (m\,s$^{-1}$) &             &     &          &            & (rank 8)   & (paired $\Delta$) \\
\midrule
EP & 9.9 & 0.11 & 0.31 & 0.36 & 0.32 & 0.29 & $-0.00$ \\
   &     & \scriptsize$[-0.25,\,0.30]$ & \scriptsize$[0.04,\,0.46]$ & \scriptsize$[0.14,\,0.51]$ & \scriptsize$[0.07,\,0.46]$ & \scriptsize$[0.24,\,0.35]$ & \scriptsize$[-0.16,\,0.25]$ \\
\addlinespace[3pt]
NA & 11.8 & 0.31 & 0.42 & 0.43 & 0.40 & 0.19 & $-0.21$ \\
   &      & \scriptsize$[0.02,\,0.46]$ & \scriptsize$[0.30,\,0.51]$ & \scriptsize$[0.36,\,0.51]$ & \scriptsize$[0.32,\,0.47]$ & \scriptsize$[0.14,\,0.28]$ & \scriptsize$[-0.34,\,-0.03]$ \\
\addlinespace[3pt]
NI & 8.8 & 0.17 & 0.32 & 0.42 & 0.35 & $-0.03$ & $-0.30$ \\
   &     & \scriptsize$[-0.17,\,0.27]$ & \scriptsize$[-0.11,\,0.44]$ & \scriptsize$[0.09,\,0.52]$ & \scriptsize$[-0.13,\,0.48]$ & \scriptsize$[-0.05,\,0.05]$ & \scriptsize$[-0.48,\,0.15]$ \\
\addlinespace[3pt]
SI & 6.2 & $-0.09$ & $-0.02$ & 0.00 & $-0.06$ & 0.10 & 0.10 \\
   &     & \scriptsize$[-0.53,\,0.16]$ & \scriptsize$[-0.44,\,0.23]$ & \scriptsize$[-0.40,\,0.25]$ & \scriptsize$[-0.46,\,0.19]$ & \scriptsize$[0.03,\,0.15]$ & \scriptsize$[-0.13,\,0.45]$ \\
\addlinespace[3pt]
SP & 8.7 & 0.14 & 0.24 & 0.25 & 0.22 & 0.22 & $-0.01$ \\
   &     & \scriptsize$[-0.21,\,0.31]$ & \scriptsize$[-0.14,\,0.43]$ & \scriptsize$[-0.12,\,0.42]$ & \scriptsize$[-0.25,\,0.41]$ & \scriptsize$[0.13,\,0.31]$ & \scriptsize$[-0.18,\,0.33]$ \\
\addlinespace[3pt]
WP & 9.5 & 0.30 & 0.37 & 0.39 & 0.32 & 0.16 & $-0.21$ \\
   &     & \scriptsize$[0.15,\,0.39]$ & \scriptsize$[0.27,\,0.45]$ & \scriptsize$[0.29,\,0.46]$ & \scriptsize$[0.21,\,0.41]$ & \scriptsize$[0.13,\,0.20]$ & \scriptsize$[-0.30,\,-0.10]$ \\
\bottomrule
\end{tabular}}

\vspace{0.4cm}

\raggedright
\textbf{b) Physical pressure response and coupling to Probe-LoRA}\\[2pt]
\centering
\resizebox{\textwidth}{!}{\begin{tabular}{l ccc}
\toprule
Basin & Pressure--Wind Slope $\partial P/\partial V$ & Deepened Pressure $P\downarrow$ & WPR Distance Gap (QM $-$ LoRA) \\
      & (hPa per m\,s$^{-1}$)                        & (\%)                             & (m\,s$^{-1}$, positive favors LoRA) \\
\midrule
EP & $-0.39$ & 71 & 10.2 \\
   & \scriptsize$[-0.53,\,-0.22]$ & \scriptsize$[64,\,77]$ & \scriptsize$[7.0,\,13.0]$ \\
\addlinespace[3pt]
NA & $-0.48$ & 79 & 10.1 \\
   & \scriptsize$[-0.65,\,-0.31]$ & \scriptsize$[73,\,84]$ & \scriptsize$[7.7,\,12.5]$ \\
\addlinespace[3pt]
NI & $-0.16$ & 78 & 6.7 \\
   & \scriptsize$[-0.34,\,-0.05]$ & \scriptsize$[68,\,88]$ & \scriptsize$[1.8,\,10.6]$ \\
\addlinespace[3pt]
SI & $-0.27$ & 74 & 9.6 \\
   & \scriptsize$[-0.42,\,-0.12]$ & \scriptsize$[68,\,80]$ & \scriptsize$[6.7,\,13.3]$ \\
\addlinespace[3pt]
SP & $-0.92$ & 86 & 8.6 \\
   & \scriptsize$[-1.06,\,-0.77]$ & \scriptsize$[80,\,91]$ & \scriptsize$[5.0,\,11.5]$ \\
\addlinespace[3pt]
WP & $-0.66$ & 85 & 5.7 \\
   & \scriptsize$[-0.78,\,-0.52]$ & \scriptsize$[80,\,90]$ & \scriptsize$[3.6,\,7.8]$ \\
\bottomrule
\end{tabular}}

\vspace{0.2cm}
\caption{\textbf{Comparison of scalar post-processing baselines and Probe-LoRA.}
Values are point estimates with 95\% confidence intervals from 2,000 storm bootstrap resamples across lead times 6--120\,h on the grouped test split. 
\textbf{a}, Forecast skill ($S = 1 - \mathrm{MAE}_{\mathrm{corr}}/\mathrm{MAE}_{\mathrm{unsteered}}$) against IBTrACS for classical post-processors and operational Probe-LoRA ($K=20$, rank 8), with paired skill differences ($\text{LoRA} - \text{MOS}$). 
\textbf{b}, Internal physical pressure response to Probe-LoRA inside the storm mask: regression slope of minimum MSLP to maximum sustained wind ($\partial P/\partial V$), percentage of wind-intensified steps with falling central pressure ($P\downarrow$), and the Atkinson--Holliday wind--pressure relation (WPR) distance reduction relative to Weibull QM.}
\label{tab:postproc-vs-lora}
\end{table}

\subsection{Classical Post-Processing Baselines and Physical Consistency}
\label{app:postprocessing_baselines}

To evaluate mechanistic interventions against operational bias-correction baselines, we compare our methods against four standard post-processing technique described in \ref{app:methods-extended}: single variable constant bias offset tracking vectors, continuous standard linear Model Output Statistics (MOS) regression tracking, standard distribution Empirical Quantile Mapping (EQM) models~\citep{gudmundsson2012downscaling,cannon2015bias}, alongside specific continuous parametric Weibull Quantile Mapping (WQM) boundary structures~\citep{tye2014weibull}. Each post-processor is fitted per basin and lead on the grouped train split and scored on the grouped test dates at the same six leads as the Probe-LoRA. The uncertainties are 95\,\% storm-bootstrap intervals, and the LoRA--MOS comparison is paired on the same resampled storms.

\paragraph*{Skill Comparison} As reported Table~\ref{tab:postproc-vs-lora}, decoupled independent post-processor methods, particularly linear MOS models alongside empirical QM, result in equivalent or better continuous maximum sustained wind field Mean Absolute Error (MAE) compared to Probe-LoRA. While Probe-LoRA has positive skill in five of six basins ($\mathcal{S} = 0.10$--$0.29$; NI $-0.03$), in the paired comparison MOS is ahead by $0.21$ in NA and WP (intervals excluding zero), indistinguishable from the adapter in EP, NI and SP, and behind in SI ($+0.10$, not significant). Notably, every scalar post-processor fails in the SI basin ($\mathcal{S} \le 0.00$). Among the state-of-the-art post-processing techniques QM achieves the best results overall ($\mathcal{S} = 0.25$--$0.43$ outside SI), with MOS close behind ($\mathcal{S} = 0.24$--$0.42$).

\paragraph*{The Physical Consistency Advantage}
However, all independently verified statistical post-processors fundamentally violate internal thermodynamic consistency. Standard post-processing changes extremum velocity values ($V_{\max}$) independently from other predicted variables. Since Probe-LoRA operates within foundational model activations all changes systematically propagate to all predicted variables. Thus, we can assume a more consistent bias-correction.
In 71--86\% of storm events where Probe-LoRA intensifies maximum sustained wind by $\ge0.5\,\mathrm{m\,s^{-1}}$, central surface pressure concurrently deepens, with regression slopes of pressure change against wind change ranging from $-0.16$ (NI) to $-0.92\,\mathrm{hPa\,(m\,s^{-1})^{-1}}$ (SP), compared to zero by construction for state-of-the-art post-processing baselines. Evaluating $(P_{\min}, V_{\max})$ trajectories against the empirical Atkinson--Holliday relationship highlights this physical coupling: while scalar quantile mapping leaves forecast pressure unadjusted (deviations of $10.6$--$19.0\,\mathrm{m\,s^{-1}}$ from the canonical curve), Probe-LoRA restricts deviations to $4.0$--$8.9\,\mathrm{m\,s^{-1}}$. The paired distance reduction of $5.7$ (WP) to $10.2\,\mathrm{m\,s^{-1}}$ (EP) consistently favors the adapter, with 95\% confidence intervals excluding zero across all basins.

Scalar skill metrics and multivariate pressure fields must therefore be interpreted jointly: while SOTA post-processing is competitive on scalar MAE, the primary advantage of latent adaptation lies in correcting the cyclone as a coupled physical structure rather than an isolated scalar point.

\clearpage
\bibliography{perspective_paper_nature_comm}

@article{bodnar2024aurora,
  title={A foundation model for the Earth system},
  author={Bodnar, Cristian and Bruinsma, Wessel P and Lucic, Ana and Stanley, Megan and Allen, Anna and Brandstetter, Johannes and Garvan, Patrick and Riechert, Maik and Weyn, Jonathan A and Dong, Haiyu and others},
  journal={Nature},
  volume={641},
  number={8065},
  pages={1180--1187},
  year={2025},
  publisher={Nature Publishing Group UK, London}
}

@article{bi2023pangu,
  title={Accurate medium-range global weather forecasting with 3D neural networks},
  author={Bi, Kaifeng and Xie, Lingxi and Zhang, Hengheng and Chen, Xin and Gu, Xiaotao and Tian, Qi},
  journal={Nature},
  volume={619},
  number={7970},
  pages={533--538},
  year={2023},
  publisher={Nature Publishing Group UK, London}
}

@article{lam2023graphcast,
  title={Learning skillful medium-range global weather forecasting},
  author={Lam, Remi and Sanchez-Gonzalez, Alvaro and Willson, Matthew and Wirnsberger, Peter and Fortunato, Meire and Alet, Ferran and Ravuri, Suman and Ewalds, Timo and Eaton-Rosen, Zach and Hu, Weihua and others},
  journal={Science},
  volume={382},
  number={6677},
  pages={1416--1421},
  year={2023},
  publisher={American Association for the Advancement of Science}
}

@article{lang2024aifs,
  title={AIFS--ECMWF's data-driven forecasting system},
  author={Lang, Simon and Alexe, Mihai and Chantry, Matthew and Dramsch, Jesper and Pinault, Florian and Raoult, Baudouin and Clare, Mariana CA and Lessig, Christian and Maier-Gerber, Michael and Magnusson, Linus and others},
  journal={arXiv preprint arXiv:2406.01465},
  year={2024}
}

@article{lang2026aifs,
  title={AIFS-CRPS: ensemble forecasting using a model trained with a loss function based on the continuous ranked probability score},
  author={Lang, Simon and Alexe, Mihai and Clare, Mariana CA and Roberts, Christopher and Adewoyin, Rilwan and Ben Bouall{\`e}gue, Zied and Chantry, Matthew and Dramsch, Jesper and Dueben, Peter D and Hahner, Sara and others},
  journal={npj Artificial Intelligence},
  volume={2},
  number={1},
  pages={18},
  year={2026},
  publisher={Nature Publishing Group UK, London}
}

@article{kasteleyndoes,
  title={Does Aurora Encode Atmospheric Structure? Latent Regime Analysis and Attribution},
  author={Kasteleyn, Emma and Lucic, Ana},
  journal={arXiv preprint arXiv:2606.26361},
  year={2026}
}

@article{camps2026bridging,
  title={Bridging the weather and climate divide with artificial intelligence},
  author={Camps-Valls, Gustau and Carrassi, Alberto and de Melo Vir{\'\i}ssimo, Francisco and Debeire, Kevin and Fern{\'a}ndez-Torres, Miguel-{\'A}ngel and Hess, Philipp and Heuer, Helge and Mankovich, Nathan and Montero, David and Rodrigo-Bonet, Esther and others},
  journal={Nature Communications},
  volume={17},
  number={1},
  pages={8578},
  year={2026},
  publisher={Nature Publishing Group UK, London}
}

@article{zhang2026physics,
  title={Physics-based models outperform AI weather forecasts of record-breaking extremes},
  author={Zhang, Zhongwei and Fischer, Erich and Zscheischler, Jakob and Engelke, Sebastian},
  journal={Science Advances},
  volume={12},
  number={18},
  pages={eaec1433},
  year={2026},
  publisher={American Association for the Advancement of Science}
}

@article{landsberg2026forecasting,
  title={Forecasting the future with yesterday's climate: Temperature bias in AI weather and climate models},
  author={Landsberg, Jacob B and Barnes, Elizabeth A},
  journal={Geophysical Research Letters},
  volume={53},
  number={6},
  pages={e2025GL119740},
  year={2026},
  publisher={Wiley Online Library}
}

@article{mcgovern2024identifying,
  title={Identifying and categorizing bias in AI/ML for earth sciences},
  author={McGovern, Amy and Bostrom, Ann and McGraw, Marie and Chase, Randy J and Gagne, David John and Ebert-Uphoff, Imme and Musgrave, Kate D and Schumacher, Andrea},
  journal={Bulletin of the American Meteorological Society},
  volume={105},
  number={3},
  pages={E567--E583},
  year={2024},
  publisher={American Meteorological Society}
}

@article{hersbach2020era5,
  title={The ERA5 global reanalysis},
  author={Hersbach, Hans and Bell, Bill and Berrisford, Paul and Hirahara, Shoji and Hor{\'a}nyi, Andr{\'a}s and Mu{\~n}oz-Sabater, Joaqu{\'\i}n and Nicolas, Julien and Peubey, Carole and Radu, Raluca and Schepers, Dinand and others},
  journal={Quarterly journal of the royal meteorological society},
  volume={146},
  number={730},
  pages={1999--2049},
  year={2020},
  publisher={Wiley Online Library}
}

@article{knapp2010ibtracs,
  title={The international best track archive for climate stewardship (IBTrACS) unifying tropical cyclone data},
  author={Knapp, Kenneth R and Kruk, Michael C and Levinson, David H and Diamond, Howard J and Neumann, Charles J},
  journal={Bulletin of the American Meteorological Society},
  volume={91},
  number={3},
  pages={363--376},
  year={2010},
  publisher={American Meteorological Society}
}

@article{Gomez2025,
  title={Global forecasting of tropical cyclone intensity using neural weather models},
  author={Gomez, Milton and Poulain--Auz{\'e}au, Louis and Berne, Alexis and Beucler, Tom},
  journal={Artificial Intelligence for the Earth Systems},
  volume={5},
  number={2},
  pages={250073},
  year={2026},
  publisher={American Meteorological Society}
}

@article{Sahu2025,
  title={Evaluating global machine learning models for tropical cyclone dynamics and thermodynamics},
  author={Sahu, Pankaj Lal and Sandeep, Sukumaran and Kodamana, Hariprasad},
  journal={Journal of Geophysical Research: Machine Learning and Computation},
  volume={2},
  number={2},
  pages={e2025JH000594},
  year={2025},
  publisher={Wiley Online Library}
}

@article{weng2026climatological,
  title={Climatological benchmarking of AI-generated tropical cyclones},
  author={Weng, Yanmo and Gori, Avantika},
  journal={Journal of Geophysical Research: Atmospheres},
  volume={131},
  number={2},
  pages={e2025JD044753},
  year={2026},
  publisher={Wiley Online Library}
}

@article{lee2026evaluation,
  title={Evaluation of AI-Based Tropical Cyclone Forecasts in the Western North Pacific: Insights from the 2024 Typhoon Committee ET-AITC Multimodel Dataset},
  author={Lee, Woojeong and Yamaguchi, Munehiko and He, Yu-heng and Lui, Yuk-Sing and Sun, Ziyao and Fan, Xuliang and Nie, Gaozhen and Ikuta, Yasutaka},
  journal={Artificial Intelligence for the Earth Systems},
  volume={5},
  number={4},
  pages={250097},
  year={2026},
  publisher={American Meteorological Society}
}

@incollection{allan2023intergovernmental,
  title={Intergovernmental panel on climate change (IPCC). Summary for policymakers},
  author={Allan, Richard P and Arias, Paola A and Berger, Sophie and Canadell, Josep G and Cassou, Christophe and Chen, Deliang and Cherchi, Annalisa and Connors, Sarah L and Coppola, Erika and Cruz, Faye Abigail and others},
  booktitle={Climate change 2021: The physical science basis. Contribution of working group I to the sixth assessment report of the intergovernmental panel on climate change},
  pages={3--32},
  year={2023},
  publisher={Cambridge University Press}
}

@article{lee2023ipcc,
  title={IPCC, 2023: Climate Change 2023: Synthesis Report: A Report of the Intergovernmental Panel on Climate Change},
  author={Lee, Hoesung and Calvin, Katherine and Dasgupta, Dipak and Krinner, Gerhard and Mukherji, Aditi and Thorne, Peter and Trisos, Christopher and Romero, Jos{\'e} and Aldunce, Paulina and Barrett, Ko and others},
  year={2023},
  publisher={Intergovernmental Panel on Climate Change}
}

@article{rasp2018postprocessing,
  title={Neural networks for postprocessing ensemble weather forecasts},
  author={Rasp, Stephan and Lerch, Sebastian},
  journal={Monthly Weather Review},
  volume={146},
  number={11},
  pages={3885--3900},
  year={2018}
}

@article{gudmundsson2012downscaling,
  title={Downscaling RCM precipitation to the station scale using statistical transformations--a comparison of methods},
  author={Gudmundsson, Lukas and Bremnes, John Bj{\o}rnar and Haugen, Jan Erik and Engen-Skaugen, Torill},
  journal={Hydrology and Earth System Sciences},
  volume={16},
  number={9},
  pages={3383--3390},
  year={2012},
  publisher={Copernicus Publications, G{\"o}ttingen, Germany}
}

@article{tye2014weibull,
  title={A Weibull approach for improving climate model projections of tropical cyclone wind-speed distributions},
  author={Tye, Mari R and Stephenson, David B and Holland, Greg J and Katz, Richard W},
  journal={Journal of Climate},
  volume={27},
  number={16},
  pages={6119--6133},
  year={2014}
}

@article{allen2026aifs,
  title={AIFS-TC: A simple correction competitive with the operational frontier for tropical cyclone intensity forecasting},
  author={Allen, Anna and Bruinsma, Wessel P and Maier-Gerber, Michael and Cook, Harrison and Chantry, Matthew and Turner, Richard E},
  journal={arXiv preprint arXiv:2608.09959},
  year={2026}
}

@article{niu2026enhancing,
  title={Enhancing AI-Based Tropical Cyclone Track and Intensity Forecasting via Systematic Bias Correction},
  author={Niu, Peisong and Zhang, Haifan and Zhao, Yang and Zhou, Tian and Ma, Ziqing and Shen, Wenqiang and Zhao, Junping and Yuan, Huiling and Sun, Liang},
  journal={arXiv preprint arXiv:2603.22314},
  year={2026}
}

@article{trotta2025statistical,
  title={Statistical Postprocessing Yields Accurate Probabilistic Forecasts from Artificial Intelligence Weather Models},
  author={Trotta, Belinda and Johnson, Robert and de Burgh-Day, Catherine and Hudson, Debra and Abellan, Esteban and Canvin, James and Kelly, Andrew and Mentiplay, Daniel and Owen, Benjamin and Whelan, Jennifer},
  journal={Artificial Intelligence for the Earth Systems},
  volume={4},
  number={4},
  pages={250037},
  year={2025},
  publisher={American Meteorological Society}
}

@article{zou2005elasticnet,
  title={Regularization and variable selection via the elastic net},
  author={Zou, Hui and Hastie, Trevor},
  journal={Journal of the Royal Statistical Society Series B: Statistical Methodology},
  volume={67},
  number={2},
  pages={301--320},
  year={2005},
  publisher={Oxford University Press}
}

@misc{alain2017probes,
  title={Understanding intermediate layers using linear classifier probes},
  author={Alain, Guillaume and Bengio, Yoshua},
  journal={arXiv preprint arXiv:1610.01644},
  year={2016}
}

@inproceedings{burns2023discovering,
  title={Discovering latent knowledge in language models without supervision},
  author={Burns, Collin and Ye, Haotian and Klein, Dan and Steinhardt, Jacob},
  journal={arXiv preprint arXiv:2212.03827},
  year={2022}
}

@article{kadavath2022language,
  title={Language models (mostly) know what they know},
  author={Kadavath, Saurav and Conerly, Tom and Askell, Amanda and Henighan, Tom and Drain, Dawn and Perez, Ethan and Schiefer, Nicholas and Hatfield-Dodds, Zac and DasSarma, Nova and Tran-Johnson, Eli and others},
  journal={arXiv preprint arXiv:2207.05221},
  year={2022}
}

@article{marks2023geometry,
  title={The geometry of truth: Emergent linear structure in large language model representations of true/false datasets},
  author={Marks, Samuel and Tegmark, Max},
  journal={arXiv preprint arXiv:2310.06824},
  year={2023}
}

@article{park2023linear,
  title={The linear representation hypothesis and the geometry of large language models},
  author={Park, Kiho and Choe, Yo Joong and Veitch, Victor},
  journal={arXiv preprint arXiv:2311.03658},
  year={2023}
}

@article{hedstromevaluating,
  title={Evaluating Interpretable Methods via Geometric Alignment of Functional Distortions},
  author={Hedstr{\"o}m, Anna and Bommer, Philine Lou and Burns, Thomas F and Lapuschkin, Sebastian and Samek, Wojciech and H{\"o}hne, Marina MC},
  journal={Transactions on Machine Learning Research},
  year={2025}
}

@article{bommer2024finding,
  title={Finding the right XAI method—a guide for the evaluation and ranking of explainable AI methods in climate science},
  author={Bommer, Philine Lou and Kretschmer, Marlene and Hedstr{\"o}m, Anna and Bareeva, Dilyara and H{\"o}hne, Marina M-C},
  journal={Artificial Intelligence for the Earth Systems},
  volume={3},
  number={3},
  pages={e230074},
  year={2024},
  publisher={American Meteorological Society}
}

@article{turner2023activation,
  title={Activation addition: Steering language models without optimization},
  author={Turner, Alexander Matt and Thiergart, Lisa and Leech, Gavin and Udell, David and Mini, Ulisse and MacDiarmid, Monte},
  year={2024}
}

@article{chen2025persona,
  title={Persona vectors: Monitoring and controlling character traits in language models},
  author={Chen, Runjin and Arditi, Andy and Sleight, Henry and Evans, Owain and Lindsey, Jack},
  journal={arXiv preprint arXiv:2507.21509},
  year={2025}
}

@inproceedings{hedstrom2025tmera,
title={To Steer or Not to Steer? Mechanistic Error Reduction with Abstention for Language Models},
author={Anna Hedstr{\"o}m and Salim I. Amoukou and Tom Bewley and Saumitra Mishra and Manuela Veloso},
booktitle={Forty-second International Conference on Machine Learning},
year={2025},
}

@inproceedings{hu2022lora,
title={Lo{RA}: Low-Rank Adaptation of Large Language Models},
author={Edward J Hu and yelong shen and Phillip Wallis and Zeyuan Allen-Zhu and Yuanzhi Li and Shean Wang and Lu Wang and Weizhu Chen},
booktitle={International Conference on Learning Representations},
year={2022},
}

@article{King2025,
author = {King, Fraser and Pettersen, Claire and Posselt, Derek and Ringerud, Sarah and Xie, Yan},
title = {Leveraging Sparse Autoencoders to Reveal Interpretable Features in Geophysical Models},
journal = {Journal of Geophysical Research: Machine Learning and Computation},
volume = {2},
number = {4},
pages = {e2025JH000769},
doi = {https://doi.org/10.1029/2025JH000769},
year = {2025}
}

@inproceedings{liu2021swin,
 author={Liu, Ze and Lin, Yutong and Cao, Yue and Hu, Han and Wei, Yixuan and Zhang, Zheng and Lin, Stephen and Guo, Baining},
  booktitle={2021 IEEE/CVF International Conference on Computer Vision (ICCV)}, 
  title={Swin Transformer: Hierarchical Vision Transformer using Shifted Windows}, 
  year={2021},
  pages={9992-10002},
  doi={10.1109/ICCV48922.2021.00986}}

@inproceedings{
kasteleyn2026physmetrics,
title={PhysMetrics.Weather: An Evaluation Framework for Physical Consistency in {ML} Weather Models},
author={Emma Kasteleyn and Timo Maier and Axel Lauer and Veronika Eyring and Pierre Gentine and Ana Lucic},
booktitle={XAI4Science: Knowledge Discovery and Trust through Interpretable Foundation Models},
year={2026},
}

@article{Fear2025,
  title={Physics steering: causal control of cross-domain concepts in a physics foundation model},
  author={Fear, Rio Alexa and Mukhopadhyay, Payel and McCabe, Michael and Bietti, Alberto and Cranmer, Miles},
  journal={arXiv preprint arXiv:2511.20798},
  year={2025}
}

@article{xue2025lora,
    title={Lo{RA} is All You Need for Safety Alignment of Reasoning {LLM}s},
    author={Yihao Xue and Baharan Mirzasoleiman},
    year={2026},
}

@article{trenberth1997definition,
  title={The definition of el nino},
  author={Trenberth, Kevin E},
  journal={Bulletin of the American Meteorological Society},
  volume={78},
  number={12},
  pages={2771--2778},
  year={1997},
  publisher={American Meteorological Society}
}

@misc{turner2023steering,
    title={Steering Language Models with Activation Engineering},
    author={Alexander Matt Turner and Lisa Thiergart and Gavin Leech and David Udell and Juan J Vazquez and Ulisse Mini and Monte MacDiarmid},
    year={2025},
}

@article{lehmann_finetuning_2026,
author = {Lehmann, Fanny and Ozdemir, Firat and Soja, Benedikt and Hoefler, Torsten and Mishra, Siddhartha and Schemm, Sebastian},
title = {Fine-Tuning a Weather Foundation Model With Lightweight Decoders for Unseen Physical Processes},
journal = {Journal of Geophysical Research: Machine Learning and Computation},
doi = {https://doi.org/10.1029/2025JH000837},
year = {2026}
}

@article{macmillan2025towards,
  title={Towards mechanistic understanding in a data-driven weather model: internal activations reveal interpretable physical features},
  author={MacMillan, Theodore and Ouellette, Nicholas T},
  journal={arXiv preprint arXiv:2512.24440},
  year={2025}
}

@phdthesis{polito2026teleconnections,
  title={Artificial intelligence for climate teleconnections: a graph neural network approach with interpretable attention mechanisms},
  author={De Luca, Marco},
  year={2025},
  school={Politecnico di Torino}
}

@article{widm2026review,
author = {Fridkin, Shimon and Bendersky, Michael},
title = {Interpretable Machine Learning: A Comprehensive Review of Foundations, Methods, and the Path Forward},
journal = {WIREs Data Mining and Knowledge Discovery},
volume = {16},
number = {1},
pages = {e70075},
doi = {https://doi.org/10.1002/widm.70075},
year={2026},
publisher={Wiley Online Library}
}

@misc{porta2026sae,
      title={SAE-Xplainers: Rule-Based Feature Interpretation for Extreme Earth Events}, 
      author={Hugo Porta and Emanuele Dalsasso and Chang Xu and Theo Gnassounou and Devis Tuia},
      year={2026},
      eprint={2608.20117},
      archivePrefix={arXiv},
      primaryClass={cs.LG},
}

@misc{cheon2026beyond,
      title={Beyond Linear Superposition: Discovering Climate Features in AI Weather Models with KAN-SAE}, 
      author={Minjong Cheon},
      year={2026},
      eprint={2605.17493},
      archivePrefix={arXiv},
      primaryClass={cs.LG},
      url={https://arxiv.org/abs/2605.17493},
}

@article{mamalakis2022investigating,
      author = "Antonios Mamalakis and Elizabeth A. Barnes and Imme Ebert-Uphoff",
      title = "Investigating the Fidelity of Explainable Artificial Intelligence Methods for Applications of Convolutional Neural Networks in Geoscience",
      journal = "Artificial Intelligence for the Earth Systems",
      year = "2022",
      publisher = "American Meteorological Society",
      address = "Boston MA, USA",
      volume = "1",
      number = "4",
      doi = "10.1175/AIES-D-22-0012.1",
}

@misc{zou2023representation,
title={Representation Engineering: A Top-Down Approach to AI Transparency}, 
      author={Andy Zou and Long Phan and Sarah Chen and James Campbell and Phillip Guo and Richard Ren and Alexander Pan and Xuwang Yin and Mantas Mazeika and Ann-Kathrin Dombrowski and Shashwat Goel and Nathaniel Li and Michael J. Byun and Zifan Wang and Alex Mallen and Steven Basart and Sanmi Koyejo and Dawn Song and Matt Fredrikson and J. Zico Kolter and Dan Hendrycks},
      year={2025},
      eprint={2310.01405},
      archivePrefix={arXiv},
      primaryClass={cs.LG},
      url={https://arxiv.org/abs/2310.01405},
}

@article{weyn2026aurora,
    author = {Weyn, Jonathan and Ni, Zekun and Misra, Amit and Fein, Will and Dong, Haiyu and Bruinsma, Wessel P. and Turner, Richard E. and Corey, Matt and Thambiratnam, Kit and White, Kevin and Takeda, Kenji},
    title = {Aurora 1.5: Fine-Tuning a Foundation Model for Medium-Range Ensemble Weather Prediction},
    year = {2026},
    month = {July},
    journal={Preprint, Microsoft, https://www. microsoft. com/en-us/research/wp-content/uploads/2026/07/Aurora\_1\_5\_Paper. pdf},
    year={2026}
}

@InProceedings{huh2024platonic,
  title = 	 {Position: The Platonic Representation Hypothesis},
  author =       {Huh, Minyoung and Cheung, Brian and Wang, Tongzhou and Isola, Phillip},
  booktitle = 	 {Proceedings of the 41st International Conference on Machine Learning},
  pages = 	 {20617--20642},
  year = 	 {2024},
  editor = 	 {Salakhutdinov, Ruslan and Kolter, Zico and Heller, Katherine and Weller, Adrian and Oliver, Nuria and Scarlett, Jonathan and Berkenkamp, Felix},
  volume = 	 {235},
  series = 	 {Proceedings of Machine Learning Research},
  month = 	 {21--27 Jul},
  publisher =    {PMLR},
}

@article{bjerknes1969atmospheric,
  title={Atmospheric teleconnections from the equatorial Pacific},
  author={Bjerknes, Jakob},
  journal={Monthly weather review},
  volume={97},
  number={3},
  pages={163--172},
  year={1969}
}

@article{rasmusson1982variations,
  title={Variations in Tropical Sea Surface Temperature and Surface Wind Fields Associated with the Southern Oscillation/El Ni{\~n}o},
  author={Eugene M. Rasmusson and Thomas H. Carpenter},
  journal={Monthly Weather Review},
  year={1982},
  volume={110},
  pages={354-384},
}

@article{horel1981planetary,
  title={Planetary-scale atmospheric phenomena associated with the Southern Oscillation},
  author={Horel, John D and Wallace, John M},
  journal={Monthly Weather Review},
  volume={109},
  number={4},
  pages={813--829},
  year={1981}
}

@article{wallace1981teleconnections,
  title={Teleconnections in the geopotential height field during the Northern Hemisphere winter},
  author={Wallace, John M and Gutzler, David S},
  journal={Monthly weather review},
  volume={109},
  number={4},
  pages={784--812},
  year={1981}
}

@article{ropelewski1987global,
  title={Global and regional scale precipitation patterns associated with the El Ni{\~n}o/Southern Oscillation},
  author={Ropelewski, Chester F and Halpert, Michael S},
  journal={Monthly weather review},
  volume={115},
  number={8},
  pages={1606--1626},
  year={1987}
}

@article{trenberth1998progress,
author = {Trenberth, Kevin E. and Branstator, Grant W. and Karoly, David and Kumar, Arun and Lau, Ngar-Cheung and Ropelewski, Chester},
title = {Progress during TOGA in understanding and modeling global teleconnections associated with tropical sea surface temperatures},
journal = {Journal of Geophysical Research: Oceans},
volume = {103},
number = {C7},
pages = {14291-14324},
doi = {https://doi.org/10.1029/97JC01444}, year = {1998},
}

@article{alexander2002atmospheric,
  title={The atmospheric bridge: The influence of ENSO teleconnections on air--sea interaction over the global oceans},
  author={Alexander, Michael A and Blad{\'e}, Ileana and Newman, Matthew and Lanzante, John R and Lau, Ngar-Cheung and Scott, James D},
  journal={Journal of climate},
  volume={15},
  number={16},
  pages={2205--2231},
  year={2002}
}

@article{cai2021changing,
  author  = {Cai, Wenju and Santoso, Agus and Collins, Matthew and Dewitte, Boris and Hao, Zhen and Jin, Fei-Fei and Kug, Jong-Seong and Lengaigne, Matthieu and McPhaden, Michael J. and Stuecker, Malte F. and others},
  title   = {Changing {El Ni{\~n}o}--{Southern Oscillation} in a warming climate},
  journal = {Nature Reviews Earth \& Environment},
  volume  = {2},
  number  = {9},
  pages   = {628--644},
  year    = {2021},
  doi     = {10.1038/s43017-021-00199-z}
}

@article{ceppi2021pattern,
author = {Ceppi, Paulo and Fueglistaler, Stephan},
title = {The El Niño–Southern Oscillation Pattern Effect},
journal = {Geophysical Research Letters},
volume = {48},
number = {21},
pages = {e2021GL095261},
doi = {https://doi.org/10.1029/2021GL095261},
year= {2021},
}

@article{lee2019enso,
author = {Lee, R. W. and Woolnough, S. J. and Charlton-Perez, A. J. and Vitart, F.},
title = {ENSO Modulation of MJO Teleconnections to the North Atlantic and Europe},
journal = {Geophysical Research Letters},
volume = {46},
number = {22},
pages = {13535-13545},
  doi = {10.1029/2019GL084683},
  year = {2019},
  doi = {https://doi.org/10.1029/2019GL084683},
}

@article{yeh2018enso,
author = {Yeh, Sang-Wook and Cai, Wenju and Min, Seung-Ki and McPhaden, Michael J. and Dommenget, Dietmar and Dewitte, Boris and Collins, Matthew and Ashok, Karumuri and An, Soon-Il and Yim, Bo-Young and Kug, Jong-Seong},
title = {ENSO Atmospheric Teleconnections and Their Response to Greenhouse Gas Forcing},
journal = {Reviews of Geophysics},
volume = {56},
number = {1},
pages = {185-206},
doi = {https://doi.org/10.1002/2017RG000568},
year = {2018},
}

@article{spuler2026disentangling,
      author = "Fiona R. Spuler and Marlene Kretschmer and Magdalena Alonso Balmaseda and Masilin Gudoshava and Theodore G. Shepherd",
      title = "Disentangling Regional Impacts of Joint Teleconnections Using Causal Representation Learning",
      journal = "Journal of Climate",
      year = "2026",
      publisher = "American Meteorological Society",
      address = "Boston MA, USA",
      volume = "39",
      number = "17",
      doi = "10.1175/JCLI-D-25-0700.1",
      pages="5173 - 5192",
}

@article{vannitsem2021postprocessing,
      author = "Stéphane Vannitsem and John Bjørnar Bremnes and Jonathan Demaeyer and Gavin R. Evans and Jonathan Flowerdew and Stephan Hemri and Sebastian Lerch and Nigel Roberts and Susanne Theis and Aitor Atencia and Zied Ben Bouallègue and Jonas Bhend and Markus Dabernig and Lesley De Cruz and Leila Hieta and Olivier Mestre and Lionel Moret and Iris Odak Plenković and Maurice Schmeits and Maxime Taillardat and Joris Van den Bergh and Bert Van Schaeybroeck and Kirien Whan and Jussi Ylhaisi",
      title = "Statistical Postprocessing for Weather Forecasts: Review, Challenges, and Avenues in a Big Data World",
      journal = "Bulletin of the American Meteorological Society",
      year = "2021",
      publisher = "American Meteorological Society",
      address = "Boston MA, USA",
      volume = "102",
      number = "3",
      doi = "10.1175/BAMS-D-19-0308.1",
      pages="E681 - E699",
}

@article{glahn1972mos,
      author = "Harry R.  Glahn and Dale A.  Lowry",
      title = "The Use of Model Output Statistics (MOS) in Objective Weather Forecasting",
      journal = "Journal of Applied Meteorology and Climatology",
      year = "1972",
      publisher = "American Meteorological Society",
      address = "Boston MA, USA",
      volume = "11",
      number = "8",
      doi = "10.1175/1520-0450(1972)011<1203:TUOMOS>2.0.CO;2",
      pages=      "1203 - 1211",
}

@article{cannon2015bias,
  title={Bias correction of GCM precipitation by quantile mapping: how well do methods preserve changes in quantiles and extremes?},
  author={Cannon, Alex J and Sobie, Stephen R and Murdock, Trevor Q},
  journal={Journal of Climate},
  volume={28},
  number={17},
  pages={6938--6959},
  year={2015},
  doi = {10.1175/JCLI-D-14-00754.1},
  publisher={American Meteorological Society}
}

@article{spuler2025learning,
AUTHOR = {Spuler, F. R. and Kretschmer, M. and Balmaseda, M. A. and Kovalchuk, Y. and Shepherd, T. G.},
TITLE = {Learning predictable and informative dynamical drivers of extreme precipitation using variational autoencoders},
JOURNAL = {EGUsphere},
VOLUME = {2025},
YEAR = {2025},
PAGES = {1--31},
DOI = {10.5194/egusphere-2024-4115}
}

@article{geiger2025causal,
author = {Geiger, Atticus and Ibeling, Duligur and Zur, Amir and Chaudhary, Maheep and Chauhan, Sonakshi and Huang, Jing and Arora, Aryaman and Wu, Zhengxuan and Goodman, Noah and Potts, Christopher and Icard, Thomas}, title = {Causal abstraction: a theoretical foundation for mechanistic interpretability}, year = {2026}, issue_date = {January 2025}, publisher = {JMLR.org}, volume = {26}, number = {1}, issn = {1532-4435},
journal = {J. Mach. Learn. Res.}, month = sep, articleno = {83}, numpages = {64},
}

@article{bereska2024mechanistic,
title={Mechanistic Interpretability for {AI} Safety - A Review},
author={Leonard Bereska and Stratis Gavves},
journal={Transactions on Machine Learning Research},
issn={2835-8856},
year={2024},
}

@article{avenas2025global,
  title={The Global Kilometric Tropical Cyclone Wind Database (CyclObs) Enabling High-Resolution Data-Driven Studies},
  author={Avenas, Arthur and Tsukada, Taiga and C{\'e}va{\"e}r, Th{\'e}o and Knaff, John and Chapron, Bertrand and Mouche, Alexis},
  year={2025},
  journal={ESS Open Archive},
  publisher={ESS Open Archive}
}

@article{mouche2026fostering,
title = {Fostering tropical cyclone research and applications with Synthetic Aperture Radar},
journal = {Remote Sensing of Environment},
volume = {333},
pages = {115139},
year = {2026},
issn = {0034-4257},
doi = {https://doi.org/10.1016/j.rse.2025.115139},
author = {Alexis Mouche and Arthur Avenas and Paul Chang and Bertrand Chapron and Théo Cévaër and Clément Combot and Joseph Courtney and Quentin Febvre and Ralph C. Foster and Antoine Grouazel and Masahiro Hayashi and Takeshi Horinouchi and Yasutaka Ikuta and Isoguchi Osamu and Christopher R. Jackson and Zorana Jelenak and John A. Knaff and Sébastien Langlade and Jean-Renaud Miadana and Frédéric Nouguier and Masato Ohki and Clément Pouplin and Tyler W. Ruff and Charles R. Sampson and Joseph Sapp and Shimada Udai and Takeo Tadono and Taiga Tsukada and Léo Vinour},
}

@article{atkinson1977tropical,
  title={Tropical cyclone minimum sea level pressure/maximum sustained wind relationship for the western North Pacific},
  author={Atkinson, Gary D and Holliday, Charles R},
  journal={Monthly Weather Review},
  volume={105},
  number={4},
  pages={421--427},
  year={1977}
}

@article{hakim2024dynamical,
  title={Dynamical tests of a deep learning weather prediction model},
  author={Hakim, Gregory J and Masanam, Sanjit},
  journal={Artificial Intelligence for the Earth Systems},
  volume={3},
  number={3},
  year={2024},
  publisher={American Meteorological Society}
}

@article{zhou2025ai,
  title={AI-Enabled conditional nonlinear optimal perturbation enhances ensemble prediction of extreme El Ni{\~n}o events},
  author={Lu-Min Zhou and Rong-Hua Zhang and Ling-Jiang Tao},
  journal={npj Climate and Atmospheric Science},
  year={2025},
  volume={9},
  publisher={Nature Publishing Group UK, London}
}

@article{Lockwood2024,
author = {Lockwood, Joseph W. and Gori, Avantika and Gentine, Pierre},
title = {A Generative Super-Resolution Model for Enhancing Tropical Cyclone Wind Field Intensity and Resolution},
journal = {Journal of Geophysical Research: Machine Learning and Computation},
volume = {1},
number = {4},
pages = {e2024JH000375},
doi = {https://doi.org/10.1029/2024JH000375},
year = {2024}
}

@misc{mathai2026mechanistic,
      title={Mechanistic Interpretability of Atmospheric Rivers in GraphCast}, 
      author={Madelyn Mathai and Timothy B. Higgins and Kevin M. Grise and Chirag Agarwal and Antonios Mamalakis},
      year={2026},
      eprint={2610.07583},
      archivePrefix={arXiv},
      primaryClass={cs.LG},
      url={https://arxiv.org/abs/2610.07583}, 
}

@article{Castro2020skt,
title = {The impact of measurement uncertainty and spatial variability on the accuracy of skin and subsurface regression-based sea surface temperature algorithms},
journal = {Remote Sensing of Environment},
volume = {114},
number = {11},
pages = {2666-2678},
year = {2010},
issn = {0034-4257},
doi = {https://doi.org/10.1016/j.rse.2010.06.003},
url = {https://www.sciencedirect.com/science/article/pii/S0034425710001938},
author = {Sandra L. Castro and Gary A. Wick and Peter J. Minnett and Andrew T. Jessup and William J. Emery},
}

@article{bommer2025deep,
  title={Deep learning meets teleconnections: Improving S2S predictions for European winter weather},
  author={Bommer, Philine L and Kretschmer, Marlene and Spuler, Fiona R and Bykov, Kirill and H{\"o}hne, Marina MC},
  journal={Machine Learning: Earth},
  volume={1},
  number={1},
  pages={015002},
  year={2025},
  publisher={IOP Publishing}
}

@article{wessel2026probabilistic,
  title={Probabilistic AI models outperform numerical weather prediction models on record breaking heat extremes},
  author={Wessel, Jakob Benjamin and Spuler, Fiona and Ferro, Christopher AT and Kretschmer, Marlene and Sippel, Sebastian},
  journal={arXiv preprint arXiv:2610.20519},
  year={2026}
}

@article{thompson2026using,
  title={Using analogue methods to identify trends in circulation patterns of midlatitude heatwaves},
  author={Thompson, Vikki and Philip, Sjoukje and Kew, Sarah and Pinto, Izidine and Vautard, Robert},
  journal={Weather and Climate Extremes},
  pages={100898},
  year={2026},
  publisher={Elsevier}
}

@article{fel2026shaping,
  title={Shaping \& monitoring models through their internal representations},
  author={Fel, Thomas and Kowal, Matthew and Feiszli, Matt and Grant, Satchel and Lee, Andrew and Earls, Chris and Dinc, Fatih and Shyam, Vasudev and Bhalla, Usha and Bergen, Leon and others},
  journal={arXiv preprint arXiv:2611.07071},
  year={2026}
}

%
%
%
%
%

\end{document}